\pdfoutput=1
\RequirePackage{fix-cm}
\documentclass[10pt,twocolumn,letterpaper]{article}

\PassOptionsToPackage{table}{xcolor}

\usepackage[pagenumbers]{cvpr} %

\usepackage[T1]{fontenc}

\makeatletter
\@ifpackageloaded{lineno}{%
  \@ifpackagelater{lineno}{2026/02/11}{%
    \IfFormatAtLeastTF{2025-06-01}{%
      \RemoveFromHook{build/column/before}[lineno]%
      \AddToHook{build/column/after}{%
        \setbox\@outputbox\vbox{%
          \boxmaxdepth\@maxdepth
          \protected@write\@auxout{}{%
            \string\def\string\@LN@column{\if@firstcolumn1\else2\fi}}%
          \box\@outputbox}}%
    }{}%
  }{}%
}{}
\makeatother

\usepackage{cuted} %

\usepackage{currfile} %

\usepackage{caption} %
\newif\iflowdpi\lowdpifalse
\newif\ifqualcalls\qualcallstrue
\DeclareRobustCommand{\qualcallsnote}[1]{\ifqualcalls#1\fi}%
\usepackage{tcolorbox}\tcbuselibrary{breakable}

\usepackage{booktabs}
\usepackage{tabularx}%
\usepackage{multirow}
\usepackage{graphicx}
\expandafter\def\csname ver@fixltx2e.sty\endcsname{2016/12/29}
\usepackage{dblfloatfix}%
\usepackage{algorithm}%
\usepackage[noend]{algpseudocode}%
\algrenewcommand\algorithmicrequire{\textbf{Input:}}
\usepackage{tikz}
\usetikzlibrary{arrows.meta,calc}
\usepackage{pgfplots}
\pgfplotsset{compat=1.18}

\definecolor{tzJello}{HTML}{00A86B}%
\definecolor{tzBase}{HTML}{7F898F}%
\definecolor{tzTTS}{HTML}{FF8A00}%
\definecolor{tzEAM}{HTML}{C2338A}%
\definecolor{tzRFTTTS}{HTML}{6E2A8C}%
\definecolor{tzAdapter}{HTML}{7C3AED}%
\definecolor{tzInk}{HTML}{17252D}%
\definecolor{tzMuted}{HTML}{6A7479}%
\definecolor{tzAxis}{HTML}{7F898F}%
\definecolor{tzGrid}{HTML}{ECEFF1}%
\definecolor{tzBlock}{HTML}{DAE0E3}%
\definecolor{tzBlockInk}{HTML}{17252D}%
\definecolor{tzWire}{HTML}{7F898F}%
\newcommand{\tzFont}{\fontfamily{qhv}\selectfont}

\newcommand{\tzDir}{figures/teaser}
\newsavebox\tzLeftBox\newsavebox\tzVideoBox\newlength\tzPlotHeight\newlength\tzSchedHeight%
\newlength\tzLabW%
\newcommand{\tzPlotLabelW}{63pt}\newcommand{\tzPlotLabelH}{24pt}%
\newcommand{\tzBaseName}{PixelUMM}\newcommand{\tzOursName}{+\,JELLO}

\newcommand{\tzRowLabelFont}{\scriptsize}

\newcommand{\tzImage}[4]{%
  \pgfmathsetlengthmacro\tzImgSide{\tzUnit*(#3)}%
  \begin{scope}
    \clip[rounded corners=1pt] (#1,#2) rectangle ++(#3,#3);
    \node[anchor=north west, inner sep=0pt] at (#1,#2)
      {\includegraphics[width=\tzImgSide, height=\tzImgSide]{#4}};
  \end{scope}}

\newcommand{\method}{JELLO}

\definecolor{rowstripe}{gray}{0.93}
\newcommand{\stripe}{\rowcolor{rowstripe}}
\newcommand{\nostripe}{\cellcolor{white}}
\newcommand{\stripestart}{\noalign{\global\rownum=0\relax}\showrowcolors}
\newcolumntype{N}{>{\nostripe}l}

\graphicspath{{figures/diagrams/}{figures/plots/}}
\newsavebox{\ellopanelbox}
\newcommand{\ellopanel}[3]{%
  \sbox{\ellopanelbox}{\includegraphics{#1}}%
  \begin{subfigure}[b]{\wd\ellopanelbox}%
    \usebox{\ellopanelbox}%
    \caption{#2}\label{#3}%
  \end{subfigure}}
\newlength{\ellowidth}

\definecolor{cvprblue}{rgb}{0.21,0.49,0.74}
\usepackage[pagebackref,breaklinks,colorlinks,allcolors=cvprblue]{hyperref}

\title{JELLO: Learning to Loop Diffusion Transformers for Reward Alignment}

\author{Leo Zhu\hspace{1.5em}Abhinav Shrivastava\hspace{1.5em}Anirud Aggarwal\\[4pt]
{\normalsize Vamana AI}}

\begin{document}
\maketitle

\begin{abstract}
    Diffusion transformers (DiTs) generate images and videos by spending test-time compute on iterative denoising, yet execute each transformer block only once per denoising step.
    Recent work loops DiT blocks to increase effective depth without adding parameters, but relies on hand-crafted loop schedules at inference or requires training from scratch with fixed loops.
    Learning to loop a pretrained DiT poses a joint optimization problem: deciding which blocks to repeat, when, and how often, while adapting weights not trained to loop.
    We introduce \textcolor{tzJello}{\textbf{\method{} (Jointly Evolving Loops via Lamarckian Optimization)}}, which couples evolutionary search over loop schedules with lightweight adapter training, with offspring inheriting their parents' adapted weights.
    We use \method{} to align pretrained DiTs with human preference proxies, improving visual quality and reducing artifacts and compositional errors.
    Across five latent- and pixel-space backbones, \method{} improves preference scores and prompt following; on Scale-RAE DiT-9.8B, it outscores Loop Guidance on DPG-Bench (83.85 vs.\ 82.55) with 75\% less inference compute.
    \method{} likewise outscores every test-time scaling (TTS) sampler on DPG-Bench with up to 5${\times}$ less compute on four of five backbones.
    Learned schedules also compose with reward fine-tuning and test-time scaling, and transfer zero-shot to video generation on PixelUMM, establishing looping as a learnable axis of computation even in DiTs never trained to loop.
    \par\noindent Project website: \href{https://jello-diffusion.github.io/}{\texttt{jello-diffusion.github.io}}.
\end{abstract}

\section{Introduction}
\label{sec:intro}

\def\tzVersion{1}%
\def\tzLayout{novideo}%
\def\tzMetric{dpg_4img}\def\tzArrow{both}%
\def\tzSamples{ladybug,astronaut,tokyocar,lady,lion}%
\def\tzVideo{origami}%
\def\tzVideoFrames{1,2,4,5,6}%
\def\tzPanelA{Fewer artifacts and sharper details ($512{\times}512$\,px)}%
\def\tzPanelB{Zero-shot transfer from images to video ($176{\times}320$\,px, 4\,s at 24\,fps)}%
\def\tzPanelC{Higher DPG-Bench score at lower compute}%
\def\tzVideoHeading{}%
\def\tzSchedLayout{cols}%
\def\tzSchedStretch{1.5}%
\def\tzSchedAdapters{1}%
\def\tzSchedModel{}%
\def\tzFigOneHeight{170pt}%
\def\tzFigHeight{192pt}%
\def\tzLeftWidth{0.56\textwidth}%
\def\tzRightWidth{0.432\textwidth}%
\ifdefined\tzLayoutOverride\let\tzLayout\tzLayoutOverride\fi%
\ifdefined\tzSchedAdaptersOverride\let\tzSchedAdapters\tzSchedAdaptersOverride\fi
\ifdefined\tzSchedLayoutOverride\let\tzSchedLayout\tzSchedLayoutOverride\fi\ifdefined\tzFigOneHeightOverride\let\tzFigOneHeight\tzFigOneHeightOverride\fi
\ifdefined\tzVersionOverride\let\tzVersion\tzVersionOverride\fi%
\def\tzYlabel{DPG-Bench}
\def\tzMetricLong{DPG-Bench}
\def\tzXmin{220.0}\def\tzXmax{2050.0}
\def\tzYmin{84.2703}\def\tzYmax{87.4353}
\def\tzXticks{300,500,1000,2000}
\def\tzYticks{84.5,85,85.5,86,86.5,87}
\def\tzBaseX{1070.30}\def\tzBaseY{86.3600}
\def\tzQualY{87.3000}\def\tzQualLabel{+0.94\\DPG-Bench\\score}
\def\tzQualAnchor{north west}\def\tzQualDx{1pt}\def\tzQualDy{-2pt}
\def\tzQualX{1094.10}\def\tzQualArrowDx{6pt}\def\tzQualGuideWidth{0.2pt}
\def\tzComputeGap{3pt}\def\tzComputeDx{4pt}\def\tzComputeDy{0pt}
\let\tzQualFromX\relax
\def\tzMatchX{263.00}\def\tzMatchY{86.3800}
\def\tzComputeLabel{4.1${\times}$ less compute}
\def\tzComputeAnchor{south}
\def\tzLabJELLO{371.94,86.5300}\def\tzAnchorJELLO{south east}\def\tzDxJELLO{69pt}\def\tzDyJELLO{22pt}\def\tzTextJELLO{JELLO (Ours)}\def\tzAlignJELLO{left}\def\tzLeadJELLO{}
\def\tzLabBase{310.00,85.0570}\def\tzAnchorBase{north west}\def\tzDxBase{15pt}\def\tzDyBase{16pt}\def\tzTextBase{PixelUMM}\def\tzAlignBase{left}\def\tzLeadBase{}
\def\tzLabTTS{951.60,85.9300}\def\tzAnchorTTS{north west}\def\tzDxTTS{14pt}\def\tzDyTTS{7pt}\def\tzTextTTS{PixelUMM\\+ TTS}\def\tzAlignTTS{right}\def\tzLeadTTS{\fontsize{7}{6.5}\selectfont}
\def\tzLabRFT{262.00,85.5841}\def\tzAnchorRFT{north west}\def\tzDxRFT{9pt}\def\tzDyRFT{7pt}\def\tzTextRFT{RFT}\def\tzAlignRFT{left}\def\tzLeadRFT{}
\def\tzLabRFTTTS{500.00,85.8700}\def\tzAnchorRFTTTS{south west}\def\tzDxRFTTTS{12pt}\def\tzDyRFTTTS{-9pt}\def\tzTextRFTTTS{RFT  \\+ TTS}\def\tzAlignRFTTTS{right}\def\tzLeadRFTTTS{\fontsize{7}{6.5}\selectfont}
\def\tzLayoutVideo{video}\def\tzRows{rows}\def\tzCols{cols}\def\tzColsRev{colsrev}
\def\tzCapTitle{\textbf{JELLO learns to loop PixelUMM's DiT blocks.}}
\def\tzCapMethod{At each denoising step, JELLO repeats the forward pass of a DiT block \tzCapN{} based on a learned schedule.}
\def\tzCapN{{\color{tzJello}${\times}N$ times}}
\def\tzCapBlocks{{\color{tzMuted}pretrained DiT block weights}}
\def\tzCapAdapter{{\color{tzAdapter}lightweight adapter}}
\if1\tzVersion
\def\tzVideoSideLabels{1}
\begin{figure}[t]
  \centering
  \begingroup\tzFont
  \def\tzSchedFile{\tzDir/schedule\ifx\tzSchedLayout\tzRows _rows\fi\ifx\tzSchedLayout\tzCols _cols\fi\ifx\tzSchedLayout\tzColsRev _colsrev\fi}%
  \ifx\tzFigOneHeight\empty
    \setlength\tzSchedHeight{0pt}\sbox\tzLeftBox{\input{\tzSchedFile}}%
    \setlength\tzSchedHeight{\tzSchedStretch\dimexpr\ht\tzLeftBox+\dp\tzLeftBox\relax}%
  \else\setlength\tzSchedHeight{\tzFigOneHeight}\fi
  \input{\tzSchedFile}\endgroup
    \caption{\tzCapTitle\ \tzCapMethod\ Each of PixelUMM's 36 \tzCapBlocks{} is merged with a \tzCapAdapter{} learned by \method{} alongside the loop schedule.
    Each column represents one denoising step in pixel space.}
  \label{fig:teaser}
\end{figure}
\begin{figure*}[t]
  \centering
  \sbox\tzLeftBox{\begin{minipage}[b]{\tzLeftWidth}
    \begin{subfigure}{\linewidth}{\tzFont\begin{tikzpicture}[x=1pt, y=-1pt]
  \pgfmathsetmacro\lab{9}\pgfmathsetmacro\gap{2}
  \xdef\tzN{0}\foreach \s in \tzSamples {\pgfmathtruncatemacro\tmp{\tzN+1}\xdef\tzN{\tmp}}
  \pgfmathsetmacro\side{(\linewidth/1pt-\lab-(\tzN-1)*\gap)/\tzN}
  \def\tzUnit{1pt}
  \node[rotate=90, inner sep=0pt, font=\tzRowLabelFont\bfseries, text=tzMuted] at (\lab/2-1,\side/2) {\tzBaseName};
  \node[rotate=90, inner sep=0pt, font=\tzRowLabelFont\bfseries, text=tzJello] at (\lab/2-1,\side*1.5+\gap) {\tzOursName};
  \foreach \s [count=\i from 0] in \tzSamples {
    \pgfmathsetmacro\x{\lab+\i*(\side+\gap)}
    \tzImage{\x}{0}{\side}{\tzDir/images/samples/\s_noloop}
    \tzImage{\x}{\side+\gap}{\side}{\tzDir/images/samples/\s_jello}
  }
\end{tikzpicture}%
}\caption{\tzPanelA}\label{fig:teaser-results:images}\end{subfigure}\par\vspace{4pt}
    \begin{subfigure}{\linewidth}{\tzFont\input{\tzDir/video}}\caption{\tzPanelB}\label{fig:teaser-results:video}\end{subfigure}
  \end{minipage}}%
  \sbox\tzVideoBox{\begin{minipage}[b]{\tzRightWidth}\begin{subfigure}{\linewidth}\rule{0pt}{0pt}\caption{\tzPanelC}\end{subfigure}\end{minipage}}%
  \addtocounter{subfigure}{-1}%
  \setlength\tzPlotHeight{\dimexpr\ht\tzLeftBox+\dp\tzLeftBox-\ht\tzVideoBox-\dp\tzVideoBox\relax}%
  \usebox\tzLeftBox\hfill
  \begin{minipage}[b]{\tzRightWidth}
    \begin{subfigure}{\linewidth}{\input{\tzDir/data/\tzMetric/meta}%
\def\tzD{\tzDir/data/\tzMetric}%
\def\tzArrowCompute{compute}\def\tzArrowQuality{quality}\def\tzArrowBoth{both}%
\begingroup\normalfont%
\begin{tikzpicture}
  \begin{axis}[
      scale only axis, width=\linewidth-\tzPlotLabelW, height=\tzPlotHeight-\tzPlotLabelH,
      xmode=log, log basis x=10,
      xmin=\tzXmin, xmax=\tzXmax, ymin=\tzYmin, ymax=\tzYmax,
      xtick/.expanded={\tzXticks}, ytick/.expanded={\tzYticks},
      log ticks with fixed point, minor xtick={}, /pgf/number format/1000 sep={},
      axis lines=left, axis line style={tzAxis, line width=0.5pt, -{Stealth[length=3pt, width=2.6pt]}},
      tick style={tzAxis, line width=0.4pt}, tick align=outside, major tick length=2pt,
      grid=major, major grid style={tzGrid, line width=0.4pt},
      ticklabel style={font=\footnotesize, text=tzInk}, /pgf/number format/assume math mode=true,%
      label style={font=\footnotesize, text=tzInk},
      xlabel={Compute per image (TMACs, log scale)~$\downarrow$}, ylabel={\tzYlabel~$\uparrow$},
      xlabel style={yshift=2pt}, ylabel style={yshift=-3pt},
      clip=true, clip mode=individual,%
      every axis plot/.append style={forget plot},
      fam all/.style={only marks, mark=*, mark size=1pt, color=#1, opacity=0.35},
      fam front/.style={#1, line width=3pt, opacity=0.5, line cap=round, line join=round},
      fam pts/.style={only marks, mark=*, mark size=1.7pt, mark options={fill=#1, draw=white, line width=0.4pt}},
    ]
    \coordinate (ybreak) at (rel axis cs:0,0.05);
    \newif\iftzShowCompute\newif\iftzShowQuality
    \ifx\tzArrow\tzArrowCompute\tzShowComputetrue\fi\ifx\tzArrow\tzArrowQuality\tzShowQualitytrue\fi
    \ifx\tzArrow\tzArrowBoth\tzShowComputetrue\tzShowQualitytrue\fi
    \iftzShowCompute\ifx\tzMatchX\relax\else
      \providecommand\tzComputeGap{0pt}\providecommand\tzComputeDx{-2pt}\providecommand\tzComputeDy{0pt}%
      \draw[tzInk, line width=0.6pt, -{Stealth[length=3.5pt, width=3pt]}, shorten <=2.5pt, shorten >=\tzComputeGap]
        (axis cs:\tzBaseX,\tzBaseY) -- (axis cs:\tzMatchX,\tzBaseY)
        node[midway, anchor=\tzComputeAnchor, font=\fontsize{6.5}{7}\selectfont\bfseries, inner sep=1pt, xshift=\tzComputeDx, yshift=\tzComputeDy] {\tzComputeLabel};
      \draw[black, line width=0.3pt] (axis cs:\tzMatchX,\tzBaseY) -- (axis cs:\tzMatchX,\tzMatchY);
    \fi\fi
    \iftzShowQuality
      \ifx\tzQualFromX\relax\else
        \draw[black, line width=0.3pt] (axis cs:\tzQualFromX,\tzQualY) -- (axis cs:\tzBaseX,\tzQualY);
      \fi
      \providecommand\tzQualX{\tzBaseX}\providecommand\tzQualArrowDx{0pt}\providecommand\tzQualGuideWidth{0.3pt}%
      \draw[black, line width=\tzQualGuideWidth] (axis cs:\tzBaseX,\tzBaseY) -- ([xshift=\tzQualArrowDx]axis cs:\tzQualX,\tzBaseY);
      \draw[black, line width=\tzQualGuideWidth] (axis cs:\tzQualX,\tzQualY) -- ([xshift=\tzQualArrowDx]axis cs:\tzQualX,\tzQualY);
      \draw[tzInk, line width=0.6pt, -{Stealth[length=3.5pt, width=3pt]}]
        ([xshift=\tzQualArrowDx]axis cs:\tzQualX,\tzBaseY) -- ([xshift=\tzQualArrowDx]axis cs:\tzQualX,\tzQualY)
        node[anchor=\tzQualAnchor, align=left, font=\fontsize{6.5}{7}\selectfont\bfseries, inner sep=1pt, xshift=\tzQualDx, yshift=\tzQualDy] {\tzQualLabel};
    \fi
    \addplot[fam all=tzTTS] table {\tzD/TTS_all.dat};
    \addplot[fam front=tzTTS] table {\tzD/TTS_line.dat};
    \addplot[fam pts=tzTTS] table {\tzD/TTS_front.dat};
    \addplot[fam all=tzRFTTTS] table {\tzD/RFTTTS_all.dat};
    \addplot[fam front=tzRFTTTS] table {\tzD/RFTTTS_line.dat};
    \addplot[fam pts=tzRFTTTS] table {\tzD/RFTTTS_front.dat};
    \addplot[fam all=tzEAM] table {\tzD/RFT_all.dat};
    \addplot[fam front=tzEAM] table {\tzD/RFT_line.dat};
    \addplot[fam pts=tzEAM] table {\tzD/RFT_front.dat};
    \addplot[fam all=tzBase] table {\tzD/Base_all.dat};
    \addplot[fam front=tzBase] table {\tzD/Base_line.dat};
    \addplot[fam pts=tzBase] table {\tzD/Base_front.dat};
    \addplot[fam all=tzJello] table {\tzD/JELLO_all.dat};
    \addplot[tzJello, line width=1.6pt, line cap=round, line join=round] table {\tzD/JELLO_line.dat};
    \addplot[fam pts=tzJello, mark size=2pt] table {\tzD/JELLO_front.dat};
    \node[anchor=\tzAnchorJELLO, font=\footnotesize\bfseries, text=tzJello, inner sep=2.5pt, align=\tzAlignJELLO, xshift=\tzDxJELLO, yshift=\tzDyJELLO] at (axis cs:\tzLabJELLO) {\tzTextJELLO};
    \node[anchor=\tzAnchorTTS, font=\scriptsize\tzLeadTTS, text=tzTTS!75!black, inner sep=4pt, align=\tzAlignTTS, xshift=\tzDxTTS, yshift=\tzDyTTS] at (axis cs:\tzLabTTS) {\tzTextTTS};
    \node[anchor=\tzAnchorBase, font=\scriptsize\tzLeadBase, text=tzMuted, inner sep=2.5pt, align=\tzAlignBase, xshift=\tzDxBase, yshift=\tzDyBase] at (axis cs:\tzLabBase) {\tzTextBase};
    \node[anchor=\tzAnchorRFT, font=\scriptsize\tzLeadRFT, text=tzEAM, inner sep=3pt, align=\tzAlignRFT, xshift=\tzDxRFT, yshift=\tzDyRFT] at (axis cs:\tzLabRFT) {\tzTextRFT};
    \node[anchor=\tzAnchorRFTTTS, font=\scriptsize\tzLeadRFTTTS, text=tzRFTTTS, inner sep=3pt, align=\tzAlignRFTTTS, xshift=\tzDxRFTTTS, yshift=\tzDyRFTTTS] at (axis cs:\tzLabRFTTTS) {\tzTextRFTTTS};
  \end{axis}
  \fill[white] ($(ybreak)+(-2pt,-2.6pt)$) rectangle ++(4pt,5.2pt);
  \draw[tzAxis, line width=0.5pt, line join=round]
    ($(ybreak)+(0,-2.6pt)$) -- ++(-1.6pt,1.3pt) -- ++(3.2pt,2.6pt) -- ++(-1.6pt,1.3pt);
\end{tikzpicture}\endgroup%
}\caption{\tzPanelC}\label{fig:teaser-results:plot}\end{subfigure}
  \end{minipage}
    \caption{\textbf{\method{}'s learned loop schedules improve generation quality and compute efficiency on PixelUMM.}
    \subref{fig:teaser-results:images}, \subref{fig:teaser-results:video} show \method{}'s qualitative improvement over pretrained PixelUMM;
    \subref{fig:teaser-results:video} displays zero-shot transfer to video using a loop schedule \method{} learned on images.
    \subref{fig:teaser-results:plot} \method{}, alone and composed with EAM and TTS, lies above every TTS baseline (Best-of-$N$, PSP, GLASS\,+\,FKS)
    and reward-alignment baseline (EAM, adapters-only tuning; denoted RFT) on \tzYlabel{} from 263 TMACs up.
    Full prompts and seeds in \cref{sec:supp:fig-prompts}.
    }
  \label{fig:teaser-results}
\end{figure*}
\else
\def\tzVideoSideLabels{0}
\begin{figure*}[t]
  \centering
  \begingroup\tzFont
  \sbox\tzLeftBox{\begin{minipage}[b]{\tzLeftWidth}\begin{tikzpicture}[x=1pt, y=-1pt]
  \pgfmathsetmacro\lab{9}\pgfmathsetmacro\gap{2}
  \xdef\tzN{0}\foreach \s in \tzSamples {\pgfmathtruncatemacro\tmp{\tzN+1}\xdef\tzN{\tmp}}
  \pgfmathsetmacro\side{(\linewidth/1pt-\lab-(\tzN-1)*\gap)/\tzN}
  \def\tzUnit{1pt}
  \node[rotate=90, inner sep=0pt, font=\tzRowLabelFont\bfseries, text=tzMuted] at (\lab/2-1,\side/2) {\tzBaseName};
  \node[rotate=90, inner sep=0pt, font=\tzRowLabelFont\bfseries, text=tzJello] at (\lab/2-1,\side*1.5+\gap) {\tzOursName};
  \foreach \s [count=\i from 0] in \tzSamples {
    \pgfmathsetmacro\x{\lab+\i*(\side+\gap)}
    \tzImage{\x}{0}{\side}{\tzDir/images/samples/\s_noloop}
    \tzImage{\x}{\side+\gap}{\side}{\tzDir/images/samples/\s_jello}
  }
\end{tikzpicture}%
\end{minipage}}%
  \ifx\tzFigHeight\empty\setlength\tzSchedHeight{0pt}\else
    \setlength\tzSchedHeight{\dimexpr\tzFigHeight-\ht\tzLeftBox-\dp\tzLeftBox-4pt\relax}\fi
  \sbox\tzLeftBox{\begin{minipage}[b]{\tzLeftWidth}
    \begin{tikzpicture}[x=1pt, y=-1pt]
  \pgfmathsetmacro\lab{9}\pgfmathsetmacro\gap{2}
  \xdef\tzN{0}\foreach \s in \tzSamples {\pgfmathtruncatemacro\tmp{\tzN+1}\xdef\tzN{\tmp}}
  \pgfmathsetmacro\side{(\linewidth/1pt-\lab-(\tzN-1)*\gap)/\tzN}
  \def\tzUnit{1pt}
  \node[rotate=90, inner sep=0pt, font=\tzRowLabelFont\bfseries, text=tzMuted] at (\lab/2-1,\side/2) {\tzBaseName};
  \node[rotate=90, inner sep=0pt, font=\tzRowLabelFont\bfseries, text=tzJello] at (\lab/2-1,\side*1.5+\gap) {\tzOursName};
  \foreach \s [count=\i from 0] in \tzSamples {
    \pgfmathsetmacro\x{\lab+\i*(\side+\gap)}
    \tzImage{\x}{0}{\side}{\tzDir/images/samples/\s_noloop}
    \tzImage{\x}{\side+\gap}{\side}{\tzDir/images/samples/\s_jello}
  }
\end{tikzpicture}%
\par\vspace{4pt}
    \input{\tzDir/schedule}
  \end{minipage}}%
  \ifx\tzLayout\tzLayoutVideo
    \sbox\tzVideoBox{\begin{minipage}[b]{\tzRightWidth}\vspace{4pt}\input{\tzDir/video}\end{minipage}}%
  \else
    \sbox\tzVideoBox{}%
  \fi
  \setlength\tzPlotHeight{\dimexpr\ht\tzLeftBox+\dp\tzLeftBox-\ht\tzVideoBox-\dp\tzVideoBox\relax}%
  \usebox\tzLeftBox\hfill
  \begin{minipage}[b]{\tzRightWidth}
    \input{\tzDir/data/\tzMetric/meta}%
\def\tzD{\tzDir/data/\tzMetric}%
\def\tzArrowCompute{compute}\def\tzArrowQuality{quality}\def\tzArrowBoth{both}%
\begingroup\normalfont%
\begin{tikzpicture}
  \begin{axis}[
      scale only axis, width=\linewidth-\tzPlotLabelW, height=\tzPlotHeight-\tzPlotLabelH,
      xmode=log, log basis x=10,
      xmin=\tzXmin, xmax=\tzXmax, ymin=\tzYmin, ymax=\tzYmax,
      xtick/.expanded={\tzXticks}, ytick/.expanded={\tzYticks},
      log ticks with fixed point, minor xtick={}, /pgf/number format/1000 sep={},
      axis lines=left, axis line style={tzAxis, line width=0.5pt, -{Stealth[length=3pt, width=2.6pt]}},
      tick style={tzAxis, line width=0.4pt}, tick align=outside, major tick length=2pt,
      grid=major, major grid style={tzGrid, line width=0.4pt},
      ticklabel style={font=\footnotesize, text=tzInk}, /pgf/number format/assume math mode=true,%
      label style={font=\footnotesize, text=tzInk},
      xlabel={Compute per image (TMACs, log scale)~$\downarrow$}, ylabel={\tzYlabel~$\uparrow$},
      xlabel style={yshift=2pt}, ylabel style={yshift=-3pt},
      clip=true, clip mode=individual,%
      every axis plot/.append style={forget plot},
      fam all/.style={only marks, mark=*, mark size=1pt, color=#1, opacity=0.35},
      fam front/.style={#1, line width=3pt, opacity=0.5, line cap=round, line join=round},
      fam pts/.style={only marks, mark=*, mark size=1.7pt, mark options={fill=#1, draw=white, line width=0.4pt}},
    ]
    \coordinate (ybreak) at (rel axis cs:0,0.05);
    \newif\iftzShowCompute\newif\iftzShowQuality
    \ifx\tzArrow\tzArrowCompute\tzShowComputetrue\fi\ifx\tzArrow\tzArrowQuality\tzShowQualitytrue\fi
    \ifx\tzArrow\tzArrowBoth\tzShowComputetrue\tzShowQualitytrue\fi
    \iftzShowCompute\ifx\tzMatchX\relax\else
      \providecommand\tzComputeGap{0pt}\providecommand\tzComputeDx{-2pt}\providecommand\tzComputeDy{0pt}%
      \draw[tzInk, line width=0.6pt, -{Stealth[length=3.5pt, width=3pt]}, shorten <=2.5pt, shorten >=\tzComputeGap]
        (axis cs:\tzBaseX,\tzBaseY) -- (axis cs:\tzMatchX,\tzBaseY)
        node[midway, anchor=\tzComputeAnchor, font=\fontsize{6.5}{7}\selectfont\bfseries, inner sep=1pt, xshift=\tzComputeDx, yshift=\tzComputeDy] {\tzComputeLabel};
      \draw[black, line width=0.3pt] (axis cs:\tzMatchX,\tzBaseY) -- (axis cs:\tzMatchX,\tzMatchY);
    \fi\fi
    \iftzShowQuality
      \ifx\tzQualFromX\relax\else
        \draw[black, line width=0.3pt] (axis cs:\tzQualFromX,\tzQualY) -- (axis cs:\tzBaseX,\tzQualY);
      \fi
      \providecommand\tzQualX{\tzBaseX}\providecommand\tzQualArrowDx{0pt}\providecommand\tzQualGuideWidth{0.3pt}%
      \draw[black, line width=\tzQualGuideWidth] (axis cs:\tzBaseX,\tzBaseY) -- ([xshift=\tzQualArrowDx]axis cs:\tzQualX,\tzBaseY);
      \draw[black, line width=\tzQualGuideWidth] (axis cs:\tzQualX,\tzQualY) -- ([xshift=\tzQualArrowDx]axis cs:\tzQualX,\tzQualY);
      \draw[tzInk, line width=0.6pt, -{Stealth[length=3.5pt, width=3pt]}]
        ([xshift=\tzQualArrowDx]axis cs:\tzQualX,\tzBaseY) -- ([xshift=\tzQualArrowDx]axis cs:\tzQualX,\tzQualY)
        node[anchor=\tzQualAnchor, align=left, font=\fontsize{6.5}{7}\selectfont\bfseries, inner sep=1pt, xshift=\tzQualDx, yshift=\tzQualDy] {\tzQualLabel};
    \fi
    \addplot[fam all=tzTTS] table {\tzD/TTS_all.dat};
    \addplot[fam front=tzTTS] table {\tzD/TTS_line.dat};
    \addplot[fam pts=tzTTS] table {\tzD/TTS_front.dat};
    \addplot[fam all=tzRFTTTS] table {\tzD/RFTTTS_all.dat};
    \addplot[fam front=tzRFTTTS] table {\tzD/RFTTTS_line.dat};
    \addplot[fam pts=tzRFTTTS] table {\tzD/RFTTTS_front.dat};
    \addplot[fam all=tzEAM] table {\tzD/RFT_all.dat};
    \addplot[fam front=tzEAM] table {\tzD/RFT_line.dat};
    \addplot[fam pts=tzEAM] table {\tzD/RFT_front.dat};
    \addplot[fam all=tzBase] table {\tzD/Base_all.dat};
    \addplot[fam front=tzBase] table {\tzD/Base_line.dat};
    \addplot[fam pts=tzBase] table {\tzD/Base_front.dat};
    \addplot[fam all=tzJello] table {\tzD/JELLO_all.dat};
    \addplot[tzJello, line width=1.6pt, line cap=round, line join=round] table {\tzD/JELLO_line.dat};
    \addplot[fam pts=tzJello, mark size=2pt] table {\tzD/JELLO_front.dat};
    \node[anchor=\tzAnchorJELLO, font=\footnotesize\bfseries, text=tzJello, inner sep=2.5pt, align=\tzAlignJELLO, xshift=\tzDxJELLO, yshift=\tzDyJELLO] at (axis cs:\tzLabJELLO) {\tzTextJELLO};
    \node[anchor=\tzAnchorTTS, font=\scriptsize\tzLeadTTS, text=tzTTS!75!black, inner sep=4pt, align=\tzAlignTTS, xshift=\tzDxTTS, yshift=\tzDyTTS] at (axis cs:\tzLabTTS) {\tzTextTTS};
    \node[anchor=\tzAnchorBase, font=\scriptsize\tzLeadBase, text=tzMuted, inner sep=2.5pt, align=\tzAlignBase, xshift=\tzDxBase, yshift=\tzDyBase] at (axis cs:\tzLabBase) {\tzTextBase};
    \node[anchor=\tzAnchorRFT, font=\scriptsize\tzLeadRFT, text=tzEAM, inner sep=3pt, align=\tzAlignRFT, xshift=\tzDxRFT, yshift=\tzDyRFT] at (axis cs:\tzLabRFT) {\tzTextRFT};
    \node[anchor=\tzAnchorRFTTTS, font=\scriptsize\tzLeadRFTTTS, text=tzRFTTTS, inner sep=3pt, align=\tzAlignRFTTTS, xshift=\tzDxRFTTTS, yshift=\tzDyRFTTTS] at (axis cs:\tzLabRFTTTS) {\tzTextRFTTTS};
  \end{axis}
  \fill[white] ($(ybreak)+(-2pt,-2.6pt)$) rectangle ++(4pt,5.2pt);
  \draw[tzAxis, line width=0.5pt, line join=round]
    ($(ybreak)+(0,-2.6pt)$) -- ++(-1.6pt,1.3pt) -- ++(3.2pt,2.6pt) -- ++(-1.6pt,1.3pt);
\end{tikzpicture}\endgroup%
%
    \ifdim\ht\tzVideoBox>0pt\par\usebox\tzVideoBox\fi
  \end{minipage}
  \endgroup
  \caption{\textbf{JELLO learns where to loop a DiT.}
    At each denoising step, JELLO evaluates learned runs of consecutive DiT blocks \tzCapN{} in sequence instead of once (bottom left), each block with a \tzCapAdapter{};
    an evolutionary search picks this schedule using a reward.
    On PixelUMM, the same seed results in higher quality images (top left), and JELLO beats the best TTS and reward alignment methods with less compute (\ifx\tzLayout\tzLayoutVideo top \fi right, scored by \tzMetricLong).
    \ifx\tzLayout\tzLayoutVideo The schedule learned on images also transfers to video (bottom right).\fi}
  \label{fig:teaser}\label{fig:teaser-results}
\end{figure*}
\fi

Some of the most significant advances in generative modeling have come from increasing computation at inference time.
Diffusion models surpassed earlier single-step image generators through iterative denoising, while chain-of-thought reasoning improved language models over direct-answer generation~\cite{wei2022cot}.
Diffusion transformers (DiTs)~\cite{peebles2023dit,chen2024pixartalpha,esser2024sd3,scalerae,pixelumm,brooks2024sora,wan2025} follow this iterative approach, repeatedly passing their representations through a stack of transformer blocks across denoising steps.
Yet within each step, they execute every transformer block only once.

This execution pattern leaves another axis of computation largely untapped: the depth of each denoising step.
Looping transformer blocks increases effective depth without
adding parameters~\cite{dehghani2019universal,yang2024looped,
geiping2025recurrent}, and intermediate layers of pretrained
transformers tolerate repeated execution~\cite{kapl2026growing}. DiTs have been looped during
pretraining~\cite{bai2024fixed,goyal2026elt,wang2026loopreg, derakhshani2026lift,chng2026loopeddit} or with hand-crafted
schedules at inference~\cite{yan2026loopguidance}.
However, a pretrained model's weights may not be well suited to repeated forward passes of the same block at inference, and its benefit depends on which blocks repeat, at which steps, and how often.
Therefore, learning effective looping in pretrained DiTs presents a substantial challenge, calling for joint optimization of two interdependent components: the loop schedule and the model weights.

\begin{figure}[t]
  \centering
  \includegraphics{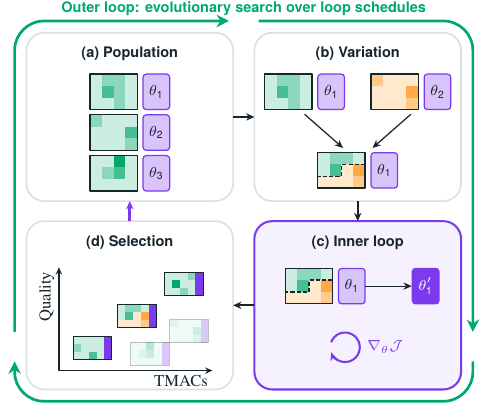}
  \caption{\textbf{\method{} overview.}
    (a)~Each candidate in the population is a loop schedule paired with its adapter weights~$\theta$.
    (b)~Variation builds a child schedule by crossover and mutation, inheriting the weights of one parent.
    (c)~The inner loop takes $K$ AdamW updates on the reward objective~$\mathcal{J}$ (\cref{eq:inner}) under its loop schedule, giving~$\theta'$.
    (d)~Selection keeps candidates by quality-compute Pareto rank.
    Survivors return to~(a) with their \emph{adapted} weights~$\theta'$ (purple arrow) via Lamarckian inheritance.}
  \label{fig:overview}
\end{figure}

We introduce \method{} (Jointly Evolving Loops via Lamarckian
Optimization), a framework for adapting model weights
while jointly learning loop schedules in pretrained DiTs.
Rather than prescribing a fixed looping strategy, \method{}
searches over the denoising process, finding Pareto-efficient
placements of loops across steps, blocks, and their repetition counts
(\cref{fig:teaser}).
Because the space of possible schedules is large and discrete,
we use evolutionary optimization to discover effective
configurations under the competing objectives of compute and quality.
Each candidate also undergoes lightweight gradient-based
fine-tuning to adapt its weights to the learned loop schedule.
These adapted weights are inherited by offspring through
Lamarckian evolution (\cref{fig:overview}).
Through this, \method{} learns where, when, and how often to loop transformer blocks, while
adapting pretrained weights to the resulting schedule.

To study whether learned looping can improve generation quality,
we consider reward alignment.
Pretrained DiTs can produce samples that fall short of human preferences,
exhibiting anatomical distortions, unnatural textures, or
incorrect object counts.
Learned proxies of human preference~\cite{xu2023imagereward,
kirstain2023pickscore,ma2025hpsv3} provide an objective for
learning loop schedules that address these shortcomings.
Existing methods approach this either by fine-tuning model weights~\cite{clark2024draft,prabhudesai2023alignprop,
black2024ddpo,fan2023dpok,wallace2024diffusiondpo,
domingoenrich2025adjoint,eam}, or through increasing inference compute to explore and select reward-aligned candidate samples~\cite{ma2025inference,singhal2025fks, psp,glass}.
Both approaches improve reward alignment but leave block-level compute allocation unexplored.
Learned loop schedules offer a complementary axis for reward alignment.

Across five diffusion backbones, \method{} achieves strong reward alignment results.
On Scale-RAE DiT-9.8B, \method{} scores 1.30 points higher on DPG-Bench
than Loop Guidance~\cite{yan2026loopguidance}
at 4.1${\times}$ lower compute (\cref{tab:scale-rae-main}).
Applying \method{} after Efficient Adjoint Matching (EAM)~\cite{eam}
improves DPG-Bench over EAM alone on all five backbones while
reducing inference compute; on RAEv2, the score rises from
82.96 to 84.60 with 4\% less compute (\cref{sec:exp:eam}).
Without any sample search, \method{} exceeds every
four-candidate test-time scaling (TTS) sampler (Best-of-$N$, PSP,
and GLASS\,+\,FKS) on DPG-Bench on four of five backbones
at 4--5$\times$ less inference compute.
\method{}'s loops also compose with these samplers:
with four-candidate Best-of-$N$ on MiniT2I, DPG-Bench rises by 2.07 points with 4\%
less compute (\cref{sec:exp:tts}).
Finally, candidates learned on images transfer
zero-shot to video generation on PixelUMM, yielding a
3.65-point increase in VBench imaging quality and gains
in overall VBench score (\cref{sec:exp:video}).

In summary, we contribute (i) \method{}, which jointly learns
loop schedules and adapter weights for pretrained DiTs through
Lamarckian evolutionary search; (ii) learned
looping as a reward-alignment method that outperforms prior
loop-based methods on DPG-Bench and preference rewards at a fraction of their compute; and
(iii) evidence that learned loops compose with reward
fine-tuning and TTS, and transfer from image to video generation.

\section{Related Work}
\label{sec:related}

\paragraph{Looped transformers.}
Seminal work Universal Transformers~\cite{dehghani2019universal} applied a single
transformer block recurrently over depth, leading subsequent work
to characterize the expressivity and trainability of looped
architectures~\cite{giannou2023looped,yang2024looped,saunshi2025latent}.
In language modeling, recurrent-depth architectures have demonstrated
gains from additional inference-time executions of looped blocks
~\cite{geiping2025recurrent,zhu2025ouro,mcleish2025retrofitted}.
More recently, looping has moved beyond a fixed number of executions:
Relaxed Recursive Transformers give each iteration its own LoRA~\cite{bae2025relaxed},
Mixture-of-Recursions learns token-dependent depth~\cite{bae2025mor},
\citet{frey2026adaptiveloops} learn a halting mechanism so later layers loop more,
and \citet{li2025skiporloop} search over
which layers of a pretrained LLM to skip or repeat.

Applying looping to pretrained transformers poses a different
challenge: their weights were not optimized for repeated execution.
Nevertheless, pretrained transformers tolerate some layer
repetition, reordering, and removal
~\cite{sun2025painters,gromov2025unreasonable,
kapl2026growing,kim2024solar}.
This flexibility has limits: naive looping can degrade performance,
though residual damping can stabilize repeated execution without
training~\cite{chen2026trainingfreeloop}.
Block selection also matters.
In FLUX, a few layers have outsized effects on generation
~\cite{avrahami2025stableflow}, and blocks serve distinct
positional and content-dependent roles~\cite{wei2025freeflux}.
More broadly, many DiT layers can be pruned with little loss
after brief fine-tuning~\cite{fang2025tinyfusion}.
These findings suggest that effective looping requires
careful selection of which blocks to repeat.
\begin{figure*}[t]
  \centering
  \begin{tikzpicture}[x=1in,y=1in,
      hdr/.style={inner sep=0.5pt,anchor=base,font=\footnotesize\bfseries},
      rowlab/.style={rotate=90,anchor=south,inner sep=0.5pt,font=\scriptsize\bfseries},
      calls/.style={anchor=north west,inner sep=1.2pt,rounded corners=1pt,fill=black,fill opacity=0.6,
        text opacity=1,text=white,font=\scriptsize\sffamily\bfseries}]
    \def\qin{0.00}%
    \def\qout{0.05}%
    \def\qrowgap{0.00}%
    \def\qlab{0.14}%
    \def\qlabgap{0.03}%
    \def\qrule{0.8pt}%
    \pgfmathsetmacro{\qcell}{(6.875 - \qlab - 3*\qin - 2*\qout)/6}%
    \pgfmathsetmacro{\qrow}{\qcell + \qrowgap}
    \iflowdpi\def\qimgdir{figures/qualitative/lowdpi}\else\def\qimgdir{figures/qualitative}\fi
    \foreach \c in {0,...,5}{
      \pgfmathsetmacro{\x}{\qlab + \c*\qcell + \c*\qin + floor(\c/2)*(\qout-\qin)}
      \expandafter\xdef\csname qx\c\endcsname{\x}}
    \foreach \c/\name in {0/{Base model},2/{Base with PSP ($n{=}4$)},4/{EAM}}{
      \pgfmathsetmacro{\xl}{\csname qx\c\endcsname}
      \pgfmathsetmacro{\xr}{\xl + 2*\qcell + \qin}
      \node[hdr] at (\xl+\qcell/2,0.05) {\name};
      \node[hdr] at (\xr-\qcell/2,0.05) {+\,\method{}};}
    \foreach \c in {2,4}{
      \pgfmathsetmacro{\x}{\csname qx\c\endcsname - \qout/2}
      \draw[line width=\qrule] (\x,0.135) -- (\x,{-3*\qrow-\qcell});}
    \foreach \r/\bb/\dir/\calls in {
        0/{Scale-RAE DiT-9.8B}/scale_rae_9_8b/{480,452,1920,2022,480,449},
        1/{RAEv2}/raev2/{300,291,1200,1272,300,255},
        2/{MiniT2I}/minit2i/{374,361,1496,1500,374,345},
        3/{PixelUMM}/pixelumm/{1152,1124,4608,4762,720,637}}{
      \pgfmathsetmacro{\ytop}{-\r*\qrow}
      \pgfmathsetmacro{\ybot}{\ytop-\qcell}
      \node[rowlab] at (\qlab-\qlabgap,{(\ytop+\ybot)/2}) {\bb};
      \foreach \c/\img in {0/base_noloop,1/base_jello,2/psp_noloop,3/psp_jello,4/eam_noloop,5/eam_jello}{
        \pgfmathsetmacro{\x}{\csname qx\c\endcsname}
        \node[inner sep=0,outer sep=0,anchor=south west] at (\x,\ybot)
          {\includegraphics[width=\qcell in,height=\qcell in]{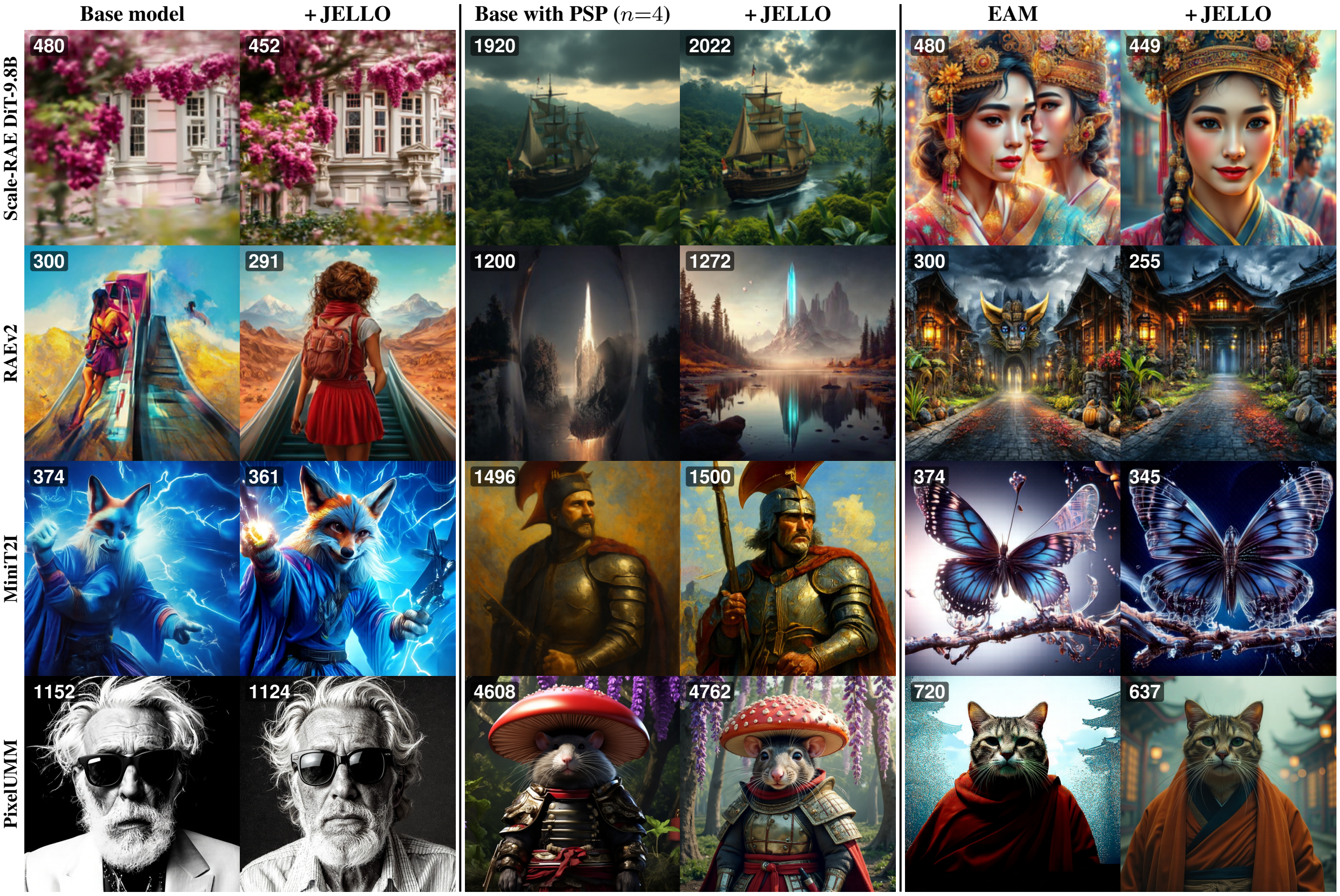}};
        \ifqualcalls
          \pgfmathtruncatemacro{\qn}{{\calls}[\c]}
          \node[calls] at (\x+0.025,\ybot+\qcell-0.025) {\qn};
        \fi}}
  \end{tikzpicture}
  \caption{\textbf{Qualitative results by backbone.} Each two-image pair shares a prompt and seed (located in \cref{sec:supp:qual}).
    Each column compares a no-loop baseline with its \method{}-adapted counterpart.
    \method{} improves structural coherence, reducing extra faces and malformed objects,
    while enhancing color vibrancy, lighting, and fine detail.
    For example, \method{} reduces grain in PixelUMM + EAM and removes extra faces in Scale-RAE + EAM and RAEv2 + EAM.
    In MiniT2I and RAEv2, \method{} improves composition significantly, and demonstrates reduced blurring throughout.
    \qualcallsnote{Top-left corner denotes DiT block calls per image (summed over $n{=}4$ particles for PSP).}}
  \label{fig:qualitative}
\end{figure*}

\paragraph{Looped DiTs.}
Research on looping diffusion models has followed two main approaches.
The first adds loops during model training. This includes implicit fixed-point
layers~\cite{bai2024fixed}, elastic looped transformers
~\cite{goyal2026elt}, LoopREG~\cite{wang2026loopreg}, and
LiFT~\cite{derakhshani2026lift}. Related work extends recurrence to masked diffusion
language models: LoopMDM~\cite{lee2026loopmdm} trains with looped
early-middle layers and adapts the loop count during sampling.
At text-to-image scale, the contemporaneous work Looped DiT~\cite{chng2026loopeddit} trains
MiniT2I~\cite{minit2i} to repeat its middle blocks using deep
supervision. These approaches demonstrate that looping can be
incorporated into diffusion architectures, but train the generator to loop
and repeat the same blocks at every step, rather than discovering
effective schedules for existing pretrained DiTs.
\begin{algorithm}[t]
  \caption{\method{}; details in \namecrefs{sec:method:search}~\labelcref{sec:method:search} and~\labelcref{sec:supp:method}}
  \label{alg:jello}
  \footnotesize
  \noindent\textbf{Input:} pretrained DiT; population size $P$; generations $G$; adaptation steps $K$;
  crossover/mutation rates $p_c,p_m$; rewards $r,R$; cost $C$ (\cref{eq:cost})
  \begin{algorithmic}[1]
  \State Initialize $P$ loop schedules $\mathbf{S}_1,\ldots,\mathbf{S}_P$ (\cref{sec:supp:init})
  \State $\Pi\gets\{(\mathbf{S}_i,\theta_i)\}_{i=1}^{P}$, with zero-initialized adapters ($\Delta W=0$)
    \For{$j=1,\dots,G$}
      \State Sample fresh noise seeds $Z_j$; $\;\mathcal{Q}\gets\emptyset$
      \While{$|\mathcal{Q}|<P$} \Comment{variation}
        \State $a,b\gets$ \Call{Tournament}{$\Pi$}
        \State $(\mathbf{S}',\mathbf{S}'')\gets$ \Call{Crossover}{$\mathbf{S}_a,\mathbf{S}_b$} w.p. $p_c$, else $(\mathbf{S}_a,\mathbf{S}_b)$
        \ForAll{$\hat{\mathbf{S}}\in(\mathbf{S}',\mathbf{S}'')$}
          \State Mutate $\hat{\mathbf{S}}$ w.p. $p_m$; add $(\hat{\mathbf{S}},\theta_a)$ to $\mathcal{Q}$ if new \Comment{inherit $\theta_a$}
        \EndFor
      \EndWhile
      \ForAll{$(\mathbf{S},\theta)\in\mathcal{Q}$} \Comment{adaptation}
        \State Update $\theta$ with $K$ AdamW steps on $\mathcal{J}(\theta;\mathbf{S})$ (\cref{eq:inner})
      \EndFor
      \State Score all $(\mathbf{S},\theta)\in\Pi\cup\mathcal{Q}$: $R$ on $Z_j$, $C(\mathbf{S})$ \Comment{selection}
      \State $\Pi\gets$ \Call{NSGA-II-Select}{$\Pi\cup\mathcal{Q},P$}
    \EndFor
    \State \Return Pareto front of $\Pi$
  \end{algorithmic}
\end{algorithm}

The second approach introduces train-free looping in frozen
generators. Dense Token Loop and Loop Guidance
~\cite{yan2026loopguidance} repeat a hand-crafted range of blocks
in an RAE-based model. While this avoids retraining the backbone,
the loop schedule is prescribed rather than
learned, and the backbone weights are not adapted to looping.
 \method{} instead learns loop schedules across denoising
steps and transformer blocks, while jointly adapting pretrained
weights through lightweight fine-tuning.

\paragraph{Search over diffusion computation.}
A substantial body of work searches for more efficient diffusion
architectures and execution schedules by eliminating redundant
computation. ECAD~\cite{ecad} evolves per-step, per-block caching
schedules for frozen diffusion models using NSGA-II~\cite{deb2002nsga2}.
Other methods search timestep-dependent architectures
~\cite{li2023autodiffusion,yang2024ddsm}, skip or cache transformer
blocks~\cite{shen2024mddit,ma2024l2c,he2026blockmasking,
chen2024deltadit,shen2025lazydit,wang2026elastic}, cache U-Net features
across steps~\cite{ma2024deepcache}, or adapt model
width, token count, and patch size
~\cite{zhao2025dydit,zhao2026dydit,you2025diffcr,
anagnostidis2025flexidit}. These approaches
treat computation as a resource to conserve.
Looping asks the complementary question of where
to allocate additional compute through looped block executions.
To answer this question, we build on ECAD's optimization framework~\citep{ecad},
employing Lamarckian architecture search and population-based training~\cite{elsken2019lemonade,jaderberg2017pbt}, in which offspring inherit their parents' trained weights.

\paragraph{Reward alignment.}
Caching and skipping searches can only remove computation, even when
candidates are reward-scored as in ECAD, so they at best preserve the pretrained
model's quality and carry no signal for where \emph{additional} computation helps.
A reward model supplies that signal. It scores samples directly,
so a loop schedule can be selected for producing better images rather than only cheaper ones,
and can raise quality above that of the pretrained model.
We therefore learn loop schedules for reward alignment.
Existing reward-alignment methods modify diffusion model
weights or the sampling process. Reward fine-tuning backpropagates
through differentiable reward models~\cite{xu2023imagereward,
clark2024draft,prabhudesai2023alignprop}, learns from pairwise
human preference data~\cite{wallace2024diffusiondpo},
uses reinforcement learning~\cite{black2024ddpo,fan2023dpok},
or formulates alignment as stochastic optimal control,
as in Adjoint Matching and Efficient
Adjoint Matching (EAM)~\cite{domingoenrich2025adjoint,eam}.
These methods adapt model weights but fix the block execution schedule.
Rather than modify model parameters, TTS methods modify the sampling process or select from multiple generated candidates using reward models at test time.
Best-of-$N$ and noise search~\cite{ma2025inference},
particle pruning~\cite{psp}, Feynman--Kac steering
~\cite{singhal2025fks}, and GLASS~\cite{glass} all spend compute
on selecting among candidates; we compose them with \method{}.

\paragraph{Few-step diffusion models.}
Consistency models~\cite{song2023consistency} and MeanFlow
~\cite{meanflow} learn generative dynamics that enable sampling in
just a few denoising steps, substantially reducing inference cost.
\method{} is effective on few-step diffusion models as well, and we evaluate it on 4-step MeanFlow MiniT2I
as a low-inference-compute reference.

\section{Method}
\label{sec:method}
\begin{figure*}[t]
  \centering
  \includegraphics{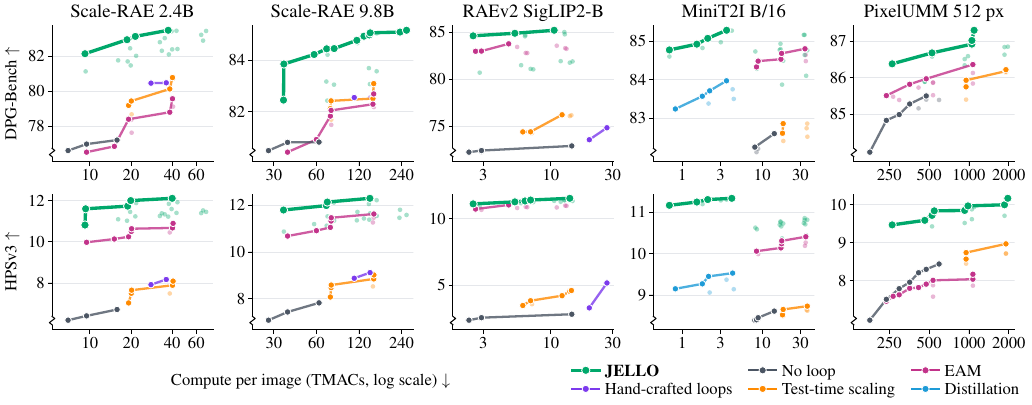}
  \caption{\textbf{Quality-compute trade-off on different backbones.}
    DPG-Bench (top) is a held-out metric, while HPSv3 (bottom) is search reward $R$.
    Each line is one method family's Pareto frontier; faded dots are dominated.
    \method{} includes composition with EAM, Loop Guidance and TTS; EAM includes composition with TTS (Tab.~\ref{tab:tts-combo-eam}).
    On MiniT2I, Distillation is MeanFlow, alone and with TTS; \method{}'s frontier includes its application on MeanFlow.
    \Cref{fig:pareto-base,fig:pareto-tts,fig:pareto-meanflow} (\cref{sec:supp:pareto}) segregate by family and include GenEval\,2.}
  \label{fig:backbones}
\end{figure*}

Learning effective loop schedules presents two challenges.
First, the search space is large and discrete: for a model
with $B$ transformer blocks, there are $(L_{\max}+1)^{BT}$
possible loop schedules even for a fixed step count $T$.
Second, pretrained models are not necessarily suited to
looping or aligned with human preferences,
limiting the effectiveness of search with frozen weights.
\method{} addresses both challenges by coupling evolutionary
search over the schedule space $\mathcal{S}$ with gradient-based reward adaptation through
Lamarckian evolution (\cref{fig:overview}).

\subsection{Loop schedules}
\label{sec:method:schedules}

For a DiT with $B$ residual blocks, we write block $b$ as
$f_b(h)=h+\Delta_b(h)$, where $h$ is its input hidden state and
$\Delta_b(h)$ is the residual update computed by the block.
A schedule is a matrix $\mathbf{S}\in\{0,\ldots,L_{\max}\}^{T\times B}$ over $T$ steps; entry $\ell_{t,b}$
counts the additional executions of block $b$ at
step $t$. Thus, a block is executed $1+\ell_{t,b}$ times;
$\ell_{t,b}=0$ recovers its original single-pass execution.
To stabilize repeated execution, we scale each residual update by
the inverse of the total number of executions, from $h^{(0)}{=}h$:
\begin{equation}
  h^{(r+1)}
  =
  h^{(r)}
  + \frac{s_{t,b}}{1+\ell_{t,b}}\Delta_b(h^{(r)}),
  \quad r=0,\ldots,\ell_{t,b}.
  \label{eq:damped-loop}
\end{equation}
Prior work~\cite{wang2026loopmup,yan2026loopguidance} fixes $s_{t,b}{=}1$; we learn one real $s_{t,b}\in[0,2]$ per looped segment and step, initialized to~1 (\cref{sec:supp:loop-interp}).
Test-time compute is counted in transformer-block evaluations; a schedule $\mathbf{S}$ costs
\begin{equation}
  C(\mathbf{S})
  =
  \sum_{t,b}(1+\ell_{t,b})
  =
  BT+\|\mathbf{S}\|_1.
  \label{eq:cost}
\end{equation}

\subsection{Evolutionary search over loop schedules}
\label{sec:method:search}
\method{} evolves a population of $P$ candidates, each pairing
a loop schedule $\mathbf{S}$ with its own adapter parameters
$\theta$ (\cref{alg:jello,fig:overview}).
We initialize the population with sparse schedules that loop
a few contiguous segments of blocks (\cref{sec:supp:init}).
Each generation proceeds in three stages.
\par\noindent\textbf{Variation:}
tournament-selected parents yield $P$ offspring via crossover
and mutation (\cref{sec:supp:variation}).
\par\noindent\textbf{Adaptation:}
$K$ gradient steps per offspring (\cref{sec:method:inner}).
\par\noindent\textbf{Selection:}
we evaluate parents and offspring on two objectives:
selection reward $R$ and computational cost $C(\mathbf{S})$.
Each generation scores parents and offspring on fresh noise seeds.
NSGA-II~\cite{deb2002nsga2} selects $P$ survivors by
Pareto rank, under $\epsilon$-dominance in cost ($\epsilon{=}B/2$ block calls), and crowding distance
(\cref{sec:supp:selection}).

\subsection{Reward adaptation}
\label{sec:method:inner}
\begin{table*}[t]
\centering
\footnotesize
\setlength{\tabcolsep}{2.5pt}
\caption{\textbf{Text-to-image results} on Scale-RAE and RAEv2 SigLIP2-B (Euler, CFG off).
Training: None is the pretrained model, NoRA trains reward adapters, Curriculum initializes them with EAM,
EAM\,+\,learned loops searches \emph{without} adapter training.
\method{} rows are \textbf{bold} in all tables; best and second-best per training group are \textbf{bold} and \underline{underlined}.
More results are in \cref{tab:tts-combo,tab:geneval1,tab:raev2-tts-budget}.}
\label{tab:scale-rae-main}
\begin{tabular}{lllrrcccccc}
\toprule
 & & & & & & & & & \multicolumn{2}{c}{GenEval\,2 $\uparrow$} \\
\cmidrule(lr){10-11}
 & Training & Method & Block calls $\downarrow$ & TMACs $\downarrow$ & DPG $\uparrow$ & ImageReward $\uparrow$ & HPSv3 $\uparrow$ & PickScore $\uparrow$ & AM & GM \\
\midrule
\stripe\nostripe & \nostripe & No loop, $T{=}15$ & 480 & 9.46 & 76.97 & 0.409 & 6.40 & 20.65 & 0.545 & 0.133 \\
\nostripe & \nostripe & No loop, $T{=}25$ & 800 & 15.8 & 77.20 & 0.447 & 6.71 & 20.70 & 0.545 & \underline{0.136} \\
\stripe\nostripe & \nostripe & Dense Token Loop \cite{yan2026loopguidance} & 1424 & 28.0 & \underline{80.45} & \underline{0.664} & \underline{7.92} & \textbf{20.90} & \underline{0.604} & \textbf{0.142} \\
\nostripe & \nostripe\multirow{-4}{*}{None} & Loop Guidance, $g{=}2.8$ \cite{yan2026loopguidance} & 1840 & 36.2 & \textbf{80.47} & \textbf{0.673} & \textbf{8.17} & \underline{20.84} & \textbf{0.622} & 0.133 \\
\cmidrule(lr){2-11}
\stripe\nostripe & \nostripe & Adapters only, $T{=}15$ & 480 & 9.46 & 79.50 & 0.920 & 9.91 & 21.12 & 0.574 & \textbf{0.146} \\
\nostripe & \nostripe & \textbf{\method{}, $T{=}11$} & 468 & 9.21 & \textbf{82.13} & \underline{1.000} & \underline{10.82} & \textbf{21.40} & \underline{0.601} & \underline{0.137} \\
\stripe\nostripe & \nostripe\multirow{-3}{*}{NoRA} & \textbf{\method{}\,+\,Loop Guidance, $g{=}6$} & 820 & 16.1 & \underline{81.75} & \textbf{1.024} & \textbf{11.10} & \underline{21.28} & \textbf{0.627} & 0.136 \\
\cmidrule(lr){2-11}
\stripe\nostripe & \nostripe & EAM, $T{=}15$ & 480 & 9.46 & \underline{76.51} & \underline{1.055} & \underline{9.98} & \underline{21.03} & \underline{0.546} & \textbf{0.127} \\
\nostripe\multirow{-9}{*}{\rotatebox{90}{\shortstack{Scale-RAE\\DiT-2.4B}}} & \nostripe\multirow{-2}{*}{Curriculum} & \textbf{EAM\,+\,\method{}, $T{=}11$} & 473 & 9.31 & \textbf{81.12} & \textbf{1.216} & \textbf{11.61} & \textbf{21.48} & \textbf{0.579} & \underline{0.119} \\
\midrule
\stripe\nostripe & \nostripe & No loop, $T{=}15$ & 480 & 37.5 & 80.81 & 0.546 & 7.44 & 21.00 & 0.584 & \underline{0.156} \\
\nostripe & \nostripe & No loop, $T{=}25$ & 800 & 62.6 & \underline{80.82} & 0.597 & 7.83 & 21.07 & 0.592 & 0.151 \\
\stripe\nostripe & \nostripe & Dense Token Loop \cite{yan2026loopguidance} & 1424 & 111.1 & \textbf{82.55} & \underline{0.755} & \underline{8.88} & \textbf{21.33} & \underline{0.641} & \textbf{0.161} \\
\nostripe & \nostripe\multirow{-4}{*}{None} & Loop Guidance, $g{=}6$ \cite{yan2026loopguidance} & 1840 & 143.7 & \textbf{82.55} & \textbf{0.788} & \textbf{9.12} & \underline{21.24} & \textbf{0.648} & 0.147 \\
\cmidrule(lr){2-11}
\stripe\nostripe & \nostripe & Adapters only, $T{=}15$ & 480 & 37.5 & 81.57 & \underline{1.028} & \underline{10.99} & \underline{21.53} & 0.615 & 0.164 \\
\nostripe & \nostripe & \textbf{\method{}, $T{=}11$} & 452 & 35.3 & \underline{83.85} & 0.990 & 10.87 & 21.50 & \underline{0.630} & \textbf{0.169} \\
\stripe\nostripe & \nostripe\multirow{-3}{*}{NoRA} & \textbf{\method{}\,+\,Loop Guidance, $g{=}6$} & 740 & 57.8 & \textbf{84.22} & \textbf{1.050} & \textbf{11.19} & \textbf{21.55} & \textbf{0.660} & \underline{0.167} \\
\cmidrule(lr){2-11}
\stripe\nostripe & \nostripe & EAM, $T{=}15$ & 480 & 37.5 & \underline{80.43} & \underline{1.068} & \underline{10.68} & \underline{21.34} & \underline{0.595} & \underline{0.156} \\
\nostripe\multirow{-9}{*}{\rotatebox{90}{\shortstack{Scale-RAE\\DiT-9.8B}}} & \nostripe\multirow{-2}{*}{Curriculum} & \textbf{EAM\,+\,\method{}, $T{=}11$} & 449 & 35.1 & \textbf{82.45} & \textbf{1.211} & \textbf{11.79} & \textbf{21.74} & \textbf{0.618} & \textbf{0.157} \\
\midrule
\stripe\nostripe & \nostripe & No loop, $T{=}10$ & 300 & 2.91 & 72.25 & $-$0.267 & 2.45 & \underline{19.62} & 0.386 & 0.078 \\
\nostripe & \nostripe & No loop, $T{=}50$ & 1500 & 14.5 & 72.91 & $-$0.237 & 2.80 & 19.52 & 0.398 & 0.079 \\
\stripe\nostripe & \nostripe & Dense Token Loop \cite{yan2026loopguidance} & 2100 & 19.8 & \underline{73.57} & \underline{$-$0.173} & \underline{3.28} & 19.60 & \underline{0.412} & \underline{0.087} \\
\nostripe & \nostripe\multirow{-4}{*}{None} & Loop Guidance, $g{=}9$ \cite{yan2026loopguidance} & 2850 & 27.1 & \textbf{74.84} & \textbf{0.085} & \textbf{5.16} & \textbf{19.85} & \textbf{0.464} & \textbf{0.102} \\
\cmidrule(lr){2-11}
\stripe\nostripe & \nostripe & Adapters only, $T{=}10$ & 300 & 2.91 & \underline{79.70} & \underline{0.961} & \underline{10.07} & \underline{20.75} & \textbf{0.542} & \textbf{0.122} \\
\nostripe & \nostripe\multirow{-2}{*}{NoRA} & \textbf{\method{}, $T{=}8$} & 291 & 2.82 & \textbf{80.69} & \textbf{0.984} & \textbf{10.97} & \textbf{20.91} & \underline{0.521} & \underline{0.104} \\
\cmidrule(lr){2-11}
\stripe\nostripe & \nostripe & EAM, $T{=}9$ & 270 & 2.62 & 82.96 & \underline{1.415} & 10.74 & 20.62 & 0.554 & 0.146 \\
\nostripe & \nostripe & \textbf{EAM\,+\,learned loops, $T{=}12$} & 486 & 4.72 & \underline{83.75} & \textbf{1.434} & \underline{11.05} & \underline{20.65} & \underline{0.572} & \underline{0.150} \\
\stripe\nostripe\multirow{-9}{*}{\rotatebox{90}{\shortstack{RAEv2\\SigLIP2-B}}} & \nostripe\multirow{-3}{*}{Curriculum} & \textbf{EAM\,+\,\method{}, $T{=}8$} & 255 & 2.51 & \textbf{84.60} & 1.395 & \textbf{11.13} & \textbf{20.81} & \textbf{0.575} & \textbf{0.152} \\
\bottomrule
\end{tabular}
\end{table*}
\paragraph{NoRA adapters.}
We use NoRA adapters~\cite{nora} on every attention and MLP
projection, restricting adaptation to the pretrained weights'
dominant singular subspaces.
We selected NoRA over LoRA, PiSSA, and TaRA based on
preliminary ablations (\cref{sec:supp:adapter-ablation}).

\paragraph{Reward objective.}
For a fixed schedule $\mathbf{S}$, $K$ AdamW updates maximize the expected reward:
\begin{equation}
  \mathcal{J}(\theta;\mathbf{S})
  =
  \mathbb{E}_{c,z}
  \left[
    r\!\left(x_\theta(z,c;\mathbf{S}),c\right)
  \right],
  \label{eq:inner}
\end{equation}
where $\theta$ comprises the NoRA parameters, the loop strengths~$s_{t,b}$, and, on Scale-RAE, the AdaLN offsets,
$x_\theta(z,c;\mathbf{S})$ is the image generated
from noise $z$ and prompt $c$, and $r$ is a differentiable
reward function. We backpropagate through the sampling
trajectory, as in direct reward fine-tuning~\cite{clark2024draft,prabhudesai2023alignprop}.

\paragraph{Inheritance.}
Survivors keep their adapted weights and pass them to
their offspring, so gradient-based improvements accumulate across
generations. This is known as Lamarckian evolution~\cite{elsken2019lemonade}.
\Cref{sec:supp:inheritance} ablates this by starting offspring
from the pretrained weights.

\paragraph{Reward models.}
We use ImageReward~\cite{xu2023imagereward} as the adaptation reward $r$ and HPSv3~\cite{ma2025hpsv3} as the selection reward $R$.
HPSv3 provides a stronger human-preference signal, but its
Qwen2-VL backbone makes differentiating through it
substantially more expensive.

\subsection{Inference}
\label{sec:method:deploy}

At inference, we simply select a schedule-adapter pair from the
Pareto frontier at the desired inference cost $C(\mathbf{S})$.
Inference needs no reward model, search or sample selection; its only extra cost is the schedule's looped block calls.
In our experiments, we re-score the final Pareto frontier of each
search using HPSv3 on held-out prompts and seeds, selecting the
highest-scoring candidate and breaking ties in favor of fewer block calls
(\cref{sec:supp:hparams}).
\section{Experiments}
\label{sec:exp}

\subsection{Experimental setup}
\label{sec:exp:setup}

\paragraph{Backbones.}
We evaluate on five text-to-image backbones (\cref{sec:supp:primer,sec:supp:backbones}).
For comparison with prior work on train-free looping~\cite{yan2026loopguidance},
we use three RAE-based models~\cite{zheng2025rae}:
Scale-RAE DiT-2.4B and DiT-9.8B~\cite{scalerae},
and RAEv2 SigLIP2-B~\cite{raev2,diffusionbench}.
We follow the evaluation protocol of~\cite{yan2026loopguidance},
using Euler sampling without classifier-free guidance.
We additionally evaluate on two pixel-space models,
MiniT2I B/16~\cite{minit2i} and PixelUMM~\cite{pixelumm}
(both at 512\,px, with zero-shot resolution transfer for
PixelUMM candidates learned at 256\,px).
PixelUMM also generates video, and we demonstrate zero-shot image-to-video transfer.
\begin{table*}[t]
\centering
\footnotesize
\setlength{\tabcolsep}{2.5pt}
\caption{\textbf{Text-to-image results on the pixel-space backbones} MiniT2I B/16 and PixelUMM (512\,px).
Training strategies and markup as in Tab.~\ref{tab:scale-rae-main}; Distillation is 4-step MeanFlow. 
On PixelUMM, \method{} is learned at 256\,px and evaluated at 512\,px zero-shot.
}
\label{tab:pixel-main}
\begin{tabular}{lllrrcccccc}
\toprule
 & & & & & & & & & \multicolumn{2}{c}{GenEval\,2 $\uparrow$} \\
\cmidrule(lr){10-11}
 & Training & Method & Block calls $\downarrow$ & TMACs $\downarrow$ & DPG $\uparrow$ & ImageReward $\uparrow$ & HPSv3 $\uparrow$ & PickScore $\uparrow$ & AM & GM \\
\midrule
\stripe\nostripe & \nostripe & No loop, $T{=}22$ & 374 & 8.88 & \underline{82.21} & \underline{0.764} & \underline{8.45} & \underline{21.02} & \textbf{0.716} & \textbf{0.246} \\
\nostripe & \nostripe\multirow{-2}{*}{None} & No loop, $T{=}35$ & 595 & 14.12 & \textbf{82.60} & \textbf{0.778} & \textbf{8.61} & \textbf{21.04} & \underline{0.714} & \underline{0.236} \\
\cmidrule(lr){2-11}
\stripe\nostripe & \nostripe & Adapters only, $T{=}22$ & 374 & 8.88 & \underline{83.67} & \underline{0.886} & \underline{9.53} & \underline{21.05} & \textbf{0.714} & \textbf{0.256} \\
\nostripe & \nostripe\multirow{-2}{*}{NoRA} & \textbf{\method{}, $T{=}20$} & 361 & 8.56 & \textbf{84.28} & \textbf{0.982} & \textbf{10.59} & \textbf{21.13} & \underline{0.710} & \underline{0.251} \\
\cmidrule(lr){2-11}
\stripe\nostripe & \nostripe & EAM, $T{=}22$ & 374 & 8.88 & \underline{84.48} & \underline{1.129} & \underline{9.99} & \underline{21.20} & \textbf{0.720} & \textbf{0.252} \\
\nostripe & \nostripe\multirow{-2}{*}{Curriculum} & \textbf{EAM\,+\,\method{}, $T{=}20$} & 345 & 8.19 & \textbf{84.73} & \textbf{1.162} & \textbf{10.63} & \textbf{21.33} & \underline{0.717} & \underline{0.242} \\
\cmidrule(lr){2-11}
\stripe\nostripe & \nostripe & 4-step MeanFlow & 68 & 0.82 & \underline{83.24} & \underline{0.787} & \underline{9.15} & \underline{21.05} & \underline{0.701} & \underline{0.226} \\
\nostripe\multirow{-8}{*}{\rotatebox{90}{\shortstack{MiniT2I\\B/16}}} & \nostripe\multirow{-2}{*}{Distillation} & \textbf{MeanFlow\,+\,\method{}, $T{=}3$} & 57 & 0.69 & \textbf{84.60} & \textbf{1.030} & \textbf{11.17} & \textbf{21.25} & \textbf{0.709} & \textbf{0.246} \\
\midrule
\stripe\nostripe & \nostripe & No loop, $T{=}28$ & 1008 & 416.1 & \underline{85.16} & \underline{0.554} & \underline{8.21} & \underline{20.81} & \underline{0.686} & \underline{0.228} \\
\nostripe & \nostripe\multirow{-2}{*}{None} & No loop, $T{=}32$ & 1152 & 475.6 & \textbf{85.50} & \textbf{0.560} & \textbf{8.29} & \textbf{20.82} & \textbf{0.687} & \textbf{0.232} \\
\cmidrule(lr){2-11}
\stripe\nostripe & \nostripe & Adapters only, $T{=}32$ & 1152 & 475.6 & \underline{85.04} & \underline{0.455} & \underline{7.85} & \underline{20.59} & \underline{0.666} & \underline{0.185} \\
\nostripe & \nostripe\multirow{-2}{*}{NoRA} & \textbf{\method{}, $T{=}28$} & 1124 & 464.0 & \textbf{85.89} & \textbf{0.680} & \textbf{9.59} & \textbf{21.01} & \textbf{0.703} & \textbf{0.236} \\
\cmidrule(lr){2-11}
\stripe\nostripe & \nostripe & EAM, $T{=}18$ & 648 & 267.5 & \underline{85.48} & \underline{0.557} & \underline{7.59} & \underline{20.54} & \underline{0.692} & \underline{0.218} \\
\nostripe\multirow{-6}{*}{\rotatebox{90}{\shortstack{PixelUMM\\(512\,px)}}} & \nostripe\multirow{-2}{*}{Curriculum} & \textbf{EAM\,+\,\method{}, $T{=}16$} & 637 & 263.0 & \textbf{86.38} & \textbf{0.756} & \textbf{9.47} & \textbf{21.09} & \textbf{0.704} & \textbf{0.243} \\
\bottomrule
\end{tabular}
\end{table*}

\paragraph{Search and baselines.}
For each backbone, \method{} searches loop schedules
$\mathbf{S}$ under a compute budget while training
NoRA adapters on a small set of ImageReward prompts~\cite{xu2023imagereward}
(per-backbone settings in \cref{tab:supp:hparams}).
The baselines fall into three groups (\cref{sec:supp:hparams,sec:supp:baselines}).
\emph{Without training}, we run the pretrained model without loops,
at \method{}'s block calls and at longer trajectories,
and, on the RAE backbones, the hand-crafted Dense Token Loop and Loop Guidance~\cite{yan2026loopguidance}.
\emph{With training}, we fine-tune on the same ImageReward prompts without loops,
either with NoRA adapters (adapters only) or with Efficient Adjoint Matching (EAM)~\cite{eam};
on MiniT2I we also include a four-step MeanFlow-distilled model~\cite{meanflow}.
\emph{At test time}, we run three TTS samplers,
Best-of-$N$~\cite{ma2025inference}, PSP~\cite{psp},
and GLASS with Feynman--Kac steering~\cite{glass,singhal2025fks},
on the no-loop model and on \method{}.

\paragraph{Metrics and compute.}
We use HPSv3~\cite{ma2025hpsv3} for schedule selection
and ImageReward~\cite{xu2023imagereward} for adapter training.
We evaluate preference alignment with PickScore~\cite{kirstain2023pickscore},
prompt following with DPG-Bench~\cite{hu2024ella},
composition with GenEval\,2~\cite{geneval2}
(Soft-TIFA arithmetic and geometric means; GenEval in \cref{sec:supp:geneval}),
and video quality with VBench~\cite{huang2024vbench} (protocol in \cref{sec:supp:eval}).
We report compute in block calls (\cref{eq:cost}) and TMACs (percentages use TMACs; latency in \cref{sec:supp:latency}), including TTS verifier calls (\cref{sec:supp:background}).

\subsection{Quality-compute trade-offs on RAE backbones}
\label{sec:exp:rae}

\method{} improves DPG-Bench and PickScore over hand-crafted
looping methods on all three RAE backbones
(\cref{fig:backbones,tab:scale-rae-main}).
On Scale-RAE DiT-2.4B and DiT-9.8B, \method{} achieves
DPG scores of 82.13 and 83.85, respectively, compared with
80.47 and 82.55 for Loop Guidance, with 75\% less compute.
On RAEv2, DPG increases from
74.84 to 80.69 while compute decreases from 27.1 to
2.82 TMACs.
These improvements are not explained simply by additional
denoising steps. On DiT-9.8B, no-loop sampling at the block budget of \method{} ($T{=}15$)
reaches 80.81 on DPG, and 25 steps
(62.6 TMACs) reach only 80.82, whereas \method{} achieves 83.85 at
35.3 TMACs.

Loop Guidance can also complement learned loops:
on Scale-RAE, applying it to \method{} with $1.5{\le}g{\le}6$ improves ImageReward,
HPSv3 and GenEval\,2 arithmetic mean
at the cost of an additional unlooped pass.
We observe no such gains on RAEv2
(\cref{tab:lg-sweep-full} in \cref{sec:supp:lg}).

\subsection{Learned loops in pixel-space models}
\label{sec:exp:pixel}

\method{} also improves generation quality in pixel-space
models (\cref{tab:pixel-main}).
On MiniT2I, against a 22-step no-loop baseline with 3.7\% more compute (8.88 versus 8.56 TMACs),
it raises DPG from 82.21 to 84.28 and HPSv3 from 8.45 to 10.59.
On PixelUMM, it improves DPG from 85.50 to 85.89 and
GenEval\,2 arithmetic mean from 0.687 to 0.703,
using 2.4\% less compute than a 32-step no-loop baseline.
More no-loop steps do not close this gap: 40 steps reach 85.39 (\cref{tab:supp:steps}).
Examples appear in \cref{fig:teaser-results,sec:supp:samples}.
Learned loops also improve a four-step MeanFlow-distilled
MiniT2I model. A three-step loop schedule raises DPG from
83.24 to 84.60 and HPSv3 from 9.15 to 11.17,
while using 16\% fewer MACs.

\subsection{Contribution of learned loops}
\label{sec:exp:ablation}

We isolate the contribution of looping from adapters by comparing
\method{} against reward fine-tuning with NoRA adapters
on fixed no-loop trajectories
(\cref{tab:scale-rae-main,tab:pixel-main}).
For the adapters-only control, we use the shortest no-loop
trajectory whose block-call budget meets or exceeds that of
\method{}. We report the checkpoint with the highest
held-out HPSv3 across two training seeds
(\cref{sec:supp:adapters}).
NoRA fine-tuning without loops improves DPG on four of the
five backbones, but lowers it by 0.46 on PixelUMM vs.\ the 32-step baseline.
At slightly lower compute, \method{} beats this control on DPG on all five backbones.

The learned schedules share one pattern (\cref{sec:supp:schedules}):
on all five backbones, the search places its longest looped
spans through the middle blocks, in the first few denoising steps,
when the image's global layout forms.

\subsection{Comparison with Efficient Adjoint Matching}
\label{sec:exp:eam}

We next investigate whether learned loops provide additional
benefits beyond gradient-based reward adaptation with EAM.
EAM fine-tunes pretrained backbones on ImageReward using
no-loop trajectories~\cite{eam} (\cref{sec:supp:eam}).
Standalone \method{} improves DPG over EAM at matched block calls on both Scale-RAE backbones
and comes within 0.2 points of it on MiniT2I (84.28 vs.\ 84.48) and PixelUMM (85.89 vs.\ 85.97),
with 3.6\% and 2.4\% less compute, respectively (\cref{tab:pixel-main,tab:supp:steps}).
The exception is RAEv2 (82.96 vs.\ 80.69 at similar compute; \cref{tab:scale-rae-main}).

\paragraph{Loop search after EAM.}
To isolate the contribution of looping from additional
gradient-based adaptation, we initialize loop search from
EAM-trained weights and compare two variants.
In the first, we freeze the EAM-adapted weights and optimize
only the loop schedules. In the second, we jointly optimize
the schedules and adapter weights, as in \method{}.
On RAEv2, searching over schedules with frozen EAM weights
(EAM\,+\,learned loops) achieves a DPG score of 83.75, compared with 82.96 for EAM
alone. Thus, loop search improves generation quality even
without further gradient-based adaptation, although
EAM\,+\,learned loops uses more compute (4.72 versus
2.62 TMACs). Jointly optimizing schedules and adapter weights
further raises DPG to 84.60 and GenEval\,2 arithmetic mean
from 0.554 to 0.575, while reducing compute to 2.51 TMACs.
At equal or fewer block calls, EAM\,+\,\method{} beats EAM on DPG, HPSv3 and PickScore on all five backbones.

\subsection{TTS}
\label{sec:exp:tts}

We compare each TTS sampler on the pretrained no-loop
backbone and on \method{}, keeping the sampler, particle count,
and ImageReward verifier identical. Across all five backbones, combining \method{} with TTS improves DPG and PickScore over the corresponding
no-loop sampler for Best-of-$N$, PSP, and GLASS with
Feynman--Kac steering, at both two and four particles
(\cref{tab:tts-combo}; \cref{sec:supp:tts}).

For example, with four-particle Best-of-$N$, replacing the
no-loop generator with \method{} raises DPG by 2.07 on MiniT2I, 0.45 on PixelUMM and 5.69 on RAEv2.
GenEval\,2 arithmetic mean also improves or ties for every sampler
and particle count on the RAE backbones and PixelUMM.
On MiniT2I, it decreases slightly, by 0.001--0.012.

\begin{table}[t]
\centering
\footnotesize
\setlength{\tabcolsep}{2.8pt}%
\caption{\textbf{Text-to-video} on PixelUMM (VBench; $176{\times}320$\,px, 4\,s, 24\,fps).
\method{} is trained on images only.
Score details in Tab.~\ref{tab:pixelumm_vbench_full}.}
\label{tab:pixelumm_vbench}
\begin{tabular}{lrrccc}
\toprule
Method & \shortstack{Block\\calls $\downarrow$} & TMACs $\downarrow$ & \shortstack{Quality\\score} & \shortstack{Semantic\\score} & \shortstack{Total\\score} \\
\midrule
\stripe No loop, $T{=}32$ & 1152 & 2880 & \underline{82.56} & 79.39 & \underline{81.92} \\
\midrule
\stripe \textbf{\method{}, $T{=}28$} & 1124 & 2809 & \textbf{82.94} & \underline{79.68} & \textbf{82.29} \\
\midrule
\stripe EAM, $T{=}18$ & 648 & 1619 & 78.19 & 63.60 & 75.27 \\
\textbf{EAM\,+\,\method{}, $T{=}16$} & 637 & 1592 & 82.34 & \textbf{80.23} & \underline{81.92} \\
\bottomrule
\end{tabular}
\end{table}

\subsection{Zero-shot transfer from images to video}
\label{sec:exp:video}

We transfer PixelUMM schedules and adapters learned on images
to video generation without further training
(\cref{tab:pixelumm_vbench}; full results in
\cref{tab:pixelumm_vbench_full}, \cref{sec:supp:video}).
Compared with a 32-step no-loop baseline (1152 block calls, 2.5\% more than \method{}), \method{}
improves subject consistency by 1.46 points, aesthetic quality
by 1.74, and imaging quality by 3.65, while reducing dynamic
degree by 7.78. Overall VBench increases from 81.92 to 82.29.
Conversely, EAM alone substantially degrades video performance,
reducing the overall VBench score from 81.92 to 75.27.
Applying \method{} after EAM recovers nearly all of this loss,
reaching 81.92 while reducing inference compute from
1619 to 1592 TMACs, 45\% less than the 32-step pretrained PixelUMM.

\section{Limitations and Conclusion}
\label{sec:conclusion}

\paragraph{Limitations.}
Like other reward-alignment methods, \method{} is susceptible
to reward hacking. In one preliminary search configuration,
we observed higher training reward but lower
DPG-Bench scores, with over-sharpened images, duplicated
objects, and spurious scenery. On pixel-space backbones,
we also observe grain and patch-level artifacts. In MiniT2I,
the correspondence between the model's patch grid and
HPSv3's patch grid leads to periodic bands,
which can be mitigated by randomly cropping images before
reward evaluation (\cref{sec:supp:reward-hacking}).
Although \method{} recovers the VBench score lost through
EAM fine-tuning, the resulting videos retain some of EAM's
graininess.
\method{} requires a differentiable reward and incurs
a one-time optimization cost for each backbone-reward
pair, with no further adaptation required at inference.
Our evaluation is limited to RAE-latent and pixel-space
backbones.

\paragraph{Future work.}
Our findings raise a broader question: how should diffusion models allocate inference compute across denoising steps, seed-based search, and depth within each step? \method{} explores this question by learning loop schedules on top of each pretrained model. Future work could learn loop schedules during pretraining, or adapt schedules to individual prompts. Another important direction is to investigate whether the benefits of learned looping persist in larger VAE-latent DiTs.

\paragraph{Conclusion.}
We introduced \method{}, a framework that jointly learns
where, when, and how often to loop transformer blocks
in pretrained DiTs while adapting their weights.
Across five diffusion backbones, we demonstrate that
learned looping provides a compute-efficient approach
to reward alignment, complementary to both reward
fine-tuning and TTS.
The learned schedules and adapters require no additional
search or reward evaluation at inference and transfer
zero-shot from image to video generation.
Even when absent from pretraining, looping emerges 
as a distinct, learnable axis of computation in diffusion transformers.

\section*{Acknowledgments}
We thank Matthew Gwilliam and Arun Reddy for proofreading the manuscript and providing insightful feedback.

{
    \small
    \bibliographystyle{ieeenat_fullname}
    \bibliography{main}
}

\clearpage
\appendix
\raggedbottom

\section{Background and models}
\label{sec:supp:background-models}

\subsection{Diffusion and flow matching}
\label{sec:supp:primer}

Diffusion models~\cite{song2019score,ho2020ddpm,song2021sde}
generate samples by reversing a gradual noising process.
Here, we summarize flow matching~\cite{lipman2023flow,liu2023rectified,
albergo2023interpolants}, the formulation used by all five
backbones in this work.

\paragraph{Training.}
Given a clean sample $x_0$, Gaussian noise
$\varepsilon\sim\mathcal{N}(0,I)$, and a noise level
$\sigma\in[0,1]$, flow matching defines the linear interpolant
\begin{equation}
  x_\sigma=(1-\sigma)\,x_0+\sigma\,\varepsilon,
  \label{eq:supp:interp}
\end{equation}
connecting data ($\sigma=0$) to noise ($\sigma=1$).
A network $v_\phi(x_\sigma,\sigma,c)$, conditioned on the
prompt $c$, is trained to predict the velocity
$\mathrm{d}x_\sigma/\mathrm{d}\sigma=\varepsilon-x_0$
by minimizing
$\mathbb{E}_{x_0,\varepsilon,\sigma}
\lVert v_\phi(x_\sigma,\sigma,c)-(\varepsilon-x_0)\rVert^2$.
Alternative prediction parameterizations (\eg $x_0$ or
$\varepsilon$) can be converted to velocities for sampling.

\paragraph{Sampling.}
Generation integrates the ODE
$\mathrm{d}x/\mathrm{d}\sigma=v_\phi(x,\sigma,c)$
from Gaussian noise at $\sigma=1$ to data at $\sigma=0$.
Given a decreasing grid
$1=\sigma_1>\dots>\sigma_{T+1}=0$,
Euler sampling performs $T$ updates:
\begin{equation}
  x_{\sigma_{t+1}} = x_{\sigma_t}
  + (\sigma_{t+1}-\sigma_t)\,
  v_\phi(x_{\sigma_t},\sigma_t,c),
  \qquad t=1,\dots,T.
  \label{eq:supp:euler}
\end{equation}
The grid is often obtained by shifting uniformly spaced
values $u$ via $\sigma=su/(1+(s-1)u)$, where $s>1$
concentrates steps at higher noise levels~\cite{esser2024sd3}.
Without guidance, each step requires one network evaluation,
executing all $B$ transformer blocks once.
\method{} relaxes this execution pattern by allowing blocks
to be repeated (\cref{sec:method:schedules}).

\paragraph{Classifier-free guidance.}
Classifier-free guidance (CFG)~\cite{ho2022cfg} combines
conditional and unconditional velocity predictions,
\begin{equation}
  v_{\mathrm{CFG}} =
  v_\phi(x,\sigma,\varnothing)
  + w\bigl(v_\phi(x,\sigma,c)
  - v_\phi(x,\sigma,\varnothing)\bigr),
\end{equation}
where $w>1$ strengthens conditioning at the cost of a second
network evaluation per step.
Following~\cite{yan2026loopguidance}, we sample the RAE
backbones without guidance ($w=1$) and use the default
guidance scales for the pixel-space backbones
(\cref{tab:supp:backbones}).

\paragraph{Diffusion transformers and representation autoencoders.}
Diffusion transformers (DiTs)~\cite{peebles2023dit} embed
input patches as tokens and process them through a stack
of residual transformer blocks conditioned on the noise
level and prompt.
Latent diffusion~\cite{rombach2022ldm} operates in the
latent space of an autoencoder.
Representation autoencoders (RAEs)~\cite{zheng2025rae}
use a frozen pretrained representation encoder (here,
SigLIP2) and a trained decoder, allowing diffusion to
operate on semantic features rather than conventional
VAE latents.
In contrast, pixel-space models such as MiniT2I and
PixelUMM denoise image patches directly.
\paragraph{Reward fine-tuning.}
Because the Euler sampler of \cref{eq:supp:euler} is differentiable, the gradient of a differentiable reward of the final image can be backpropagated through the sampling trajectory into the network's weights~\cite{clark2024draft,prabhudesai2023alignprop}.
\method{}'s inner loop (\cref{sec:method:inner}) uses this direct reward backpropagation, with gradient checkpointing over the transformer blocks.
EAM~\cite{eam} instead fine-tunes with a stochastic-optimal-control objective based on adjoint matching~\cite{domingoenrich2025adjoint} (\cref{sec:supp:eam}).

\subsection{Backbones}
\label{sec:supp:backbones}
\begin{table*}[t]
\centering
\footnotesize
\setlength{\tabcolsep}{4pt}
\caption{\textbf{Backbones.} Settings shared by every row of a backbone. Block calls count one classifier-free guidance branch. PixelUMM's schedules and adapters are learned at 256\,px and evaluated at 512\,px.}
\label{tab:supp:backbones}
\rowcolors{1}{rowstripe}{}
\begin{tabular}{lccccc}
\hiderowcolors
\toprule
 & Scale-RAE DiT-2.4B & Scale-RAE DiT-9.8B & RAEv2 SigLIP2-B & MiniT2I B/16 & PixelUMM \\
\midrule
\stripestart
Space & RAE (SigLIP2) & RAE (SigLIP2) & RAE (SigLIP2-B) & pixel & pixel \\
Text conditioning & Qwen 1.5B LLM & Qwen 7B LLM & Qwen3-0.6B & Flan-T5-Large & Qwen3-8B (unified) \\
Blocks $B$ & 32 & 32 & 30 & 17 & 36 \\
Resolution (px) & 224 & 224 & 256 & 512 & 256 / 512 \\
Guidance & none & none & none & CFG 2.5 & CFG 3.5 \\
Time shift $s$ & 8.49 & 8.49 & 6.93 & none & 3.0 \\
Precision & fp32 & fp32 & bf16 & bf16 & bf16 \\
Weights & \multicolumn{2}{c}{\texttt{nyu-visionx/Scale-RAE-*}} & \texttt{diffusion-bench} & \texttt{MiniT2I/MiniT2I} & \texttt{nvidia/PixelUMM} \\
\bottomrule
\end{tabular}
\end{table*}

\Cref{tab:supp:backbones} lists the five backbones and how we run them.

\paragraph{Scale-RAE prompt template.}
Scale-RAE conditions on a Qwen language model front end, which is prompted in chat form to emit the image-generation tokens.
We wrap every prompt as ``\texttt{Generate an image of \{prompt\}}''.
The official inference code prefixes ``\texttt{Can you generate}'' instead, but with that prefix the 9.8B front end produced no image tokens for 4--29 of 60 GenEval and 27--33 of 60 DPG prompts, depending on the punctuation, whereas our template produced image tokens for every prompt.
All Scale-RAE rows in this paper, including the no-loop, Dense Token Loop and Loop Guidance baselines, use the same template, so comparisons within a table are unaffected; absolute scores are not directly comparable with those reported in~\cite{yan2026loopguidance}.

\paragraph{Sampler schedule.}
On Scale-RAE we use the upstream sampler's own time grid (uniform grid with the resolution-dependent shift), and apply a loop schedule by the index of the network call, so that step $t$ of a schedule always acts on the $t$-th evaluation of the sampler.
Throughout the paper, $T$ counts network evaluations; upstream Scale-RAE code counts the points of its time grid, one more than the evaluations.

\subsection{Generator and compute accounting}
\label{sec:supp:background}
We consider a flow-matching~\cite{lipman2023flow,liu2023rectified} generator whose velocity network $v_\phi$ is a stack of $B$ transformer blocks $f_1,\dots,f_B$ with pretrained weights $\phi$.
Each block is residual, $f_b(h) = h + \Delta_b(h)$, where $h$ is the hidden state of the image tokens and $\Delta_b$ also depends on the text and time conditioning, which we leave implicit.
A sampler integrates the flow ODE from noise to an image with $T$ network evaluations at times $\sigma_1 > \dots > \sigma_T$, and evaluation $t$ applies the blocks once each, in order.

\paragraph{Cost.}
We count cost in \emph{block calls}, the number of block evaluations needed for one image.
The base model with $T$ steps costs $BT$ block calls, per classifier-free guidance~\cite{ho2022cfg} branch when guidance is on.
Since blocks have the same shape within a backbone, block calls are proportional to the MACs of the block stack.
We report TMACs per image for the full denoiser, including the embeddings and final layer.
We merge adapters into the pretrained weights before inference, so they add no inference MACs.
The reported totals exclude prompt encoding and one final image decode per output.

\paragraph{Test-time scaling (TTS).}
We count every particle's block calls, including those from trajectories that are later discarded or resampled.
TMACs also include 68.89\,GMACs for each of the $V$ ImageReward verifier calls.
For RAE backbones, each verifier call uses a decoded image, so we count $V-1$ additional decoder passes at about 110.9\,GMACs each after allowing for the one final decode.
Pixel-space backbones require no decoder passes.
\Cref{sec:supp:tts-setup} gives $V$ for each sampler.

\section{\texorpdfstring{\method{} in detail}{JELLO in detail}}
\label{sec:supp:method}
This section details the schedule representation, variation operators,
reward adaptation, and survivor selection in \cref{sec:method,alg:jello}.
We then report the search settings and cost, analyze selected schedules,
and track the quality--compute frontier across generations.

\subsection{Search loop}
\label{sec:supp:algorithm}
Each generation, we select two parents independently by tournament.
Each tournament samples three population members without replacement
and selects the one with the best Pareto rank, breaking ties by
crowding distance.
With probability $p_c$, we cross their schedules; otherwise, the
parent schedules become the two proposals.
We mutate each proposal independently with probability $p_m$,
rejecting proposals that duplicate a current population member or
an already accepted offspring.
We repeat until we have $P$ unique offspring, adapt each, and select
$P$ survivors from the combined pool
(\cref{sec:supp:adaptation,sec:supp:selection}).

\subsection{Schedules and loop strength}
\label{sec:supp:loop-interp}
At each sampling step, a schedule specifies up to eight disjoint
contiguous block ranges.
Each range assigns its blocks a shared integer count of extra
traversals, capped at eight; all other blocks execute once.
We allow at most $B$ extra block calls per step, where $B$ is the
backbone depth, and enforce the backbone-specific total-call cap
in \cref{tab:supp:hparams}.

To transfer schedules between different step counts, we assign
step $i$ the normalized progress
$\tau_i=i/(T-1)$ for $i=0,\ldots,T-1$ and $T>1$
(with $\tau_0=0$ for $T=1$).
Each step on the new grid copies the complete loop program from
the nearest old step in $\tau$, breaking ties in favor of the
earlier step.

Each looped range at step $t$ has a trainable scalar $s_{t,b}$,
initialized to $1$, clamped to $[0,2]$ in the forward pass, and
optimized at a learning rate of $10^{-3}$.
Interpreting the residual stack as a forward-Euler discretization
of an ODE in depth, setting $s_{t,b}=1$ in
\cref{eq:damped-loop} divides a block update into
$\ell_{t,b}+1$ smaller updates with the same total step size.
This damping limits changes to the hidden-state distribution;
naive repetition instead applies the full residual at every
traversal and can degrade frozen models
\cite{chen2026trainingfreeloop}.

Dense Token Loop uses the same damped update and corresponds to
a fixed segment with constant $\ell_{t,b}$ over a fixed sampling
interval, expressible in our schedule representation, although on Scale-RAE
it exceeds the per-step cap of our search
\cite{yan2026loopguidance}.
Loop Guidance additionally extrapolates between looped and
unlooped predictions, $v+g(v_{\text{loop}}-v)$.
This requires a second forward pass and composes with our
schedules (\cref{sec:supp:lg}).

\subsection{Variation operators}
\label{sec:supp:variation}
\begin{figure}[t]
  \centering
  \ellopanel{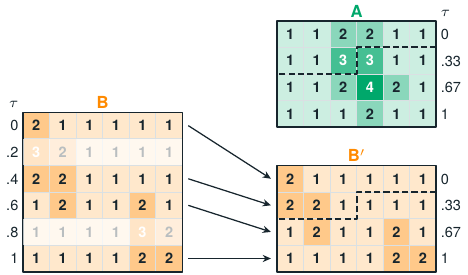}{Resample B to $T_A$ steps, dropping faded rows, then cut}{fig:crossover:resample}

  \vspace{0.6em}
  \ellopanel{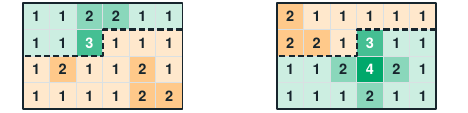}{Schedules are spliced, $A$ first then $B$ first, producing two children}{fig:crossover:children}
  \caption{\textbf{Crossover.} Cells show the number of block executions $1{+}\ell_{t,b}$.
    $B$ is resampled onto $A$ by nearest normalized time~\subref{fig:crossover:resample}, then both are cut (dashed line) and swapped to produce children~\subref{fig:crossover:children}.}
  \label{fig:crossover}
\end{figure}

\begin{figure}[t]
  \centering
  \ellopanel{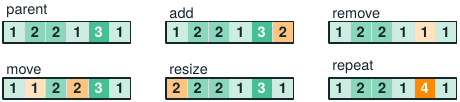}{Loop operators on row $t_s$}{fig:mutation:operators}

  \vspace{0.6em}
  \ellopanel{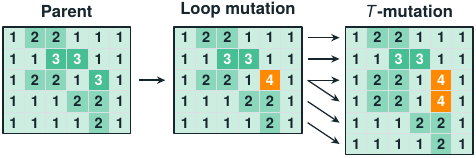}{Loop mutation, then $T$-mutation}{fig:mutation:pipeline}
  \caption{\textbf{Mutation.} Cells show executions $1{+}\ell_{t,b}$.
    \subref{fig:mutation:operators}~Loop operators applied to one row $t_s$; changed cells are orange.
    \subref{fig:mutation:pipeline}~Repeat raises $\ell_{t_3,b_5}$ from 2 to 3; a $T$-mutation ($5{\to}6$ steps) then copies row $t_3$ by nearest-$\tau$ resampling.}
  \label{fig:mutation}
\end{figure}

With probability $p_c=0.7$, we randomly choose one parent's
step count $T$ as the common grid and resample the other schedule
onto it.
We flatten both schedules in step-major, block-minor order and
split them at a single cut.
The first child combines $a$'s prefix with $b$'s suffix;
the second combines the complementary segments
(\cref{fig:crossover}).

With probability $p_m=0.3$ per child, we attempt one local edit
at a sampling step (\cref{fig:mutation}).
The operators are \emph{add/remove} a looped range,
\emph{move} a range by one block,
\emph{resize} one endpoint by one block, and
\emph{repeat} by changing the extra-traversal count by one
(deleting the range if it reaches zero).
We try edits in randomized order and accept a change that
survives repair.

After the local edit, we perturb $T$ with probability $0.25$.
The perturbation has magnitude one with probability $0.8$ and
two otherwise, with either sign equally likely.
We clip $T$ to its allowed range and resample the schedule if
it changes.

Repair clips ranges and traversal counts to their bounds,
skips overlapping ranges, and trims counts or drops ranges
to satisfy per-step limits.
If the unlooped trajectory alone exceeds the total cap, we
reduce $T$ and resample.
If the schedule still exceeds the cap, we remove the most
expensive loops first, breaking cost ties in favor of removing
loops at later steps.

\begin{table*}[t]
\centering
\footnotesize
\setlength{\tabcolsep}{4pt}
\caption{\textbf{Backbone-specific settings for the \method{} searches.}
$T$ is the number of denoising steps, the block-call cap is the maximum cost of a candidate schedule, and $\epsilon$ is the cost resolution used for selection, in block calls. The inner learning rate is for the adapter weights. GPU-hours are measured on separate efficiency runs using FlashAttention-2 for HPSv3 scoring during search; MiniT2I's include the warm-start parent search. Shared settings and compute accounting are described in \cref{sec:supp:hparams}.}
\label{tab:supp:hparams}
\rowcolors{1}{rowstripe}{}
\begin{tabular}{lccccc}
\hiderowcolors
\toprule
 & Scale-RAE DiT-2.4B & Scale-RAE DiT-9.8B & RAEv2 SigLIP2-B & MiniT2I B/16 & PixelUMM \\
\midrule
\stripestart
Steps $T$ & 9--44 & 9--44 & 8--32 & 20--90 & 8--32 \\
Block-call cap & 1600 & 1600 & 960 & 1700 & 1152 \\
Population & 64 & 32 & 64 & 64 & 64 \\
$\epsilon$-dominance (block calls) & 16 & 16 & 15 & 8.5 & 18 \\
Training / held-out prompts & 80 / 20 & 40 / 20 & 80 / 20 & 80 / 20 & 80 / 20 \\
Inner learning rate & $5{\times}10^{-5}$ & $5{\times}10^{-5}$ & $10^{-4}$ & $10^{-4}$ & $5{\times}10^{-5}$ \\
Adapted AdaLN offsets & yes & yes & no & no & no \\
AdamW state inherited & yes & yes & yes & yes & no \\
HPSv3 random crop & -- & -- & -- & 16\,px & -- \\
Approx.\ GPU-hours & 75 & 57 & 34 & 87 & 155 \\
\bottomrule
\end{tabular}
\end{table*}

\subsection{Initialization}
\label{sec:supp:init}
We initialize one schedule without loops and seed the remaining
population using heuristics from preliminary frozen-weight
searches on Scale-RAE DiT-2.4B.
These favor sparse loops in middle-to-late blocks and early
denoising, consistent with the early looping window in
\cite{yan2026loopguidance}.

Each seed uses one of two block patterns:
a long span repeated once, starting in the second quarter of
the stack and ending within its final 30\%, or one or two
individual blocks in the final quarter.
The long-span pattern may also include a single-block loop.
Single-block loops receive one extra traversal, or two with
probability $0.2$, subject to the call budget.

We apply each pattern over an early denoising window:
the first step alone, or the first $10\%$, $25\%$, or $50\%$
of normalized step progress.
About one eighth of seed slots instead allow looping throughout
denoising to explore later steps.
We cycle through patterns and windows across evenly spaced
step counts, filling remaining slots with random draws from
the same rules.

\subsection{Selection}
\label{sec:supp:selection}
We maximize mean HPSv3, using one generated image per training
prompt, and minimize the block-call count $C(\mathbf{S})$.
Under our $\epsilon$-dominance rule, a higher-reward candidate
dominates a lower-reward candidate if its cost is no more than
$\epsilon$ calls higher.
At equal reward, the cheaper candidate dominates.
We set $\epsilon=B/2$ (\cref{tab:supp:hparams}).

NSGA-II~\cite{deb2002nsga2} forms Pareto fronts under this rule.
We admit complete fronts in rank order; if the next front exceeds
the remaining slots, we select its most widely spaced candidates
by crowding distance in reward and cost.

Each generation, we draw fresh noise seeds and re-score the
current population without further adaptation.
Offspring are evaluated on the same seeds as their parents,
reducing overfitting to particular noise realizations and
ensuring comparable evaluations within each generation.

\subsection{Reward adaptation and inheritance}
\label{sec:supp:adaptation}
We freeze the pretrained backbone and train NoRA factors on
the attention and MLP projections (outer rank 192, trainable
inner rank 48), loop strengths, and AdaLN offsets on Scale-RAE.

For each offspring, we perform four AdamW updates, each using
four generated images.
We backpropagate ImageReward through the decoder and all
denoising steps to the trainable parameters, using activation
checkpointing to reduce memory at the cost of recomputation.
The loss adds $10^{-4}\sum_s(s-1)^2$ over trainable loop
strengths to the negative mean reward.
We clip the gradient norm at $1$ and use no weight decay.

Both offspring in a pair inherit the learned weights from
parent $a$.
Loop strengths are copied where the corresponding loop
parameters match; new strengths are initialized to $1$.
Where enabled, AdamW state is restored by parameter name,
so newly introduced parameters start with fresh optimizer
state.
PixelUMM inherits the learned weights but uses a fresh
optimizer for each offspring (\cref{tab:supp:hparams}).

\subsection{Hyperparameters and search cost}
\label{sec:supp:hparams}
\Cref{tab:supp:hparams} gives the settings that vary by backbone.
We run the search through generation 50.
After the last generation, we re-score every member of the final Pareto front with HPSv3 on the held-out prompts of \cref{tab:supp:hparams} with held-out noise seeds, and deploy the member with the highest held-out score (ties go to fewer block calls).
MiniT2I is the exception: the held-out pick of its first search printed banding artifacts that HPSv3 rewards, so we re-picked it from a resumed search after screening candidates for banding (\cref{sec:supp:reward-hacking}).

\paragraph{Search cost.}
For each backbone, we report the cost of a 50-generation efficiency run on eight NVIDIA RTX PRO 6000 Blackwell Server Edition GPUs, with FlashAttention-2 enabled for HPSv3 scoring during search.
Some runs used to produce the reported models used a slower HPSv3 attention backend. The efficiency runs can also differ from the reported model runs in their adaptation settings.
The estimates multiply run time by eight and include evaluation performed within each run. For PixelUMM, we sum the two stages of the resumed run, excluding downtime during the restart.

\subsection{Learned schedules}
\label{sec:supp:schedules}
\begin{figure*}[p]
  \centering
  \includegraphics[width=\textwidth]{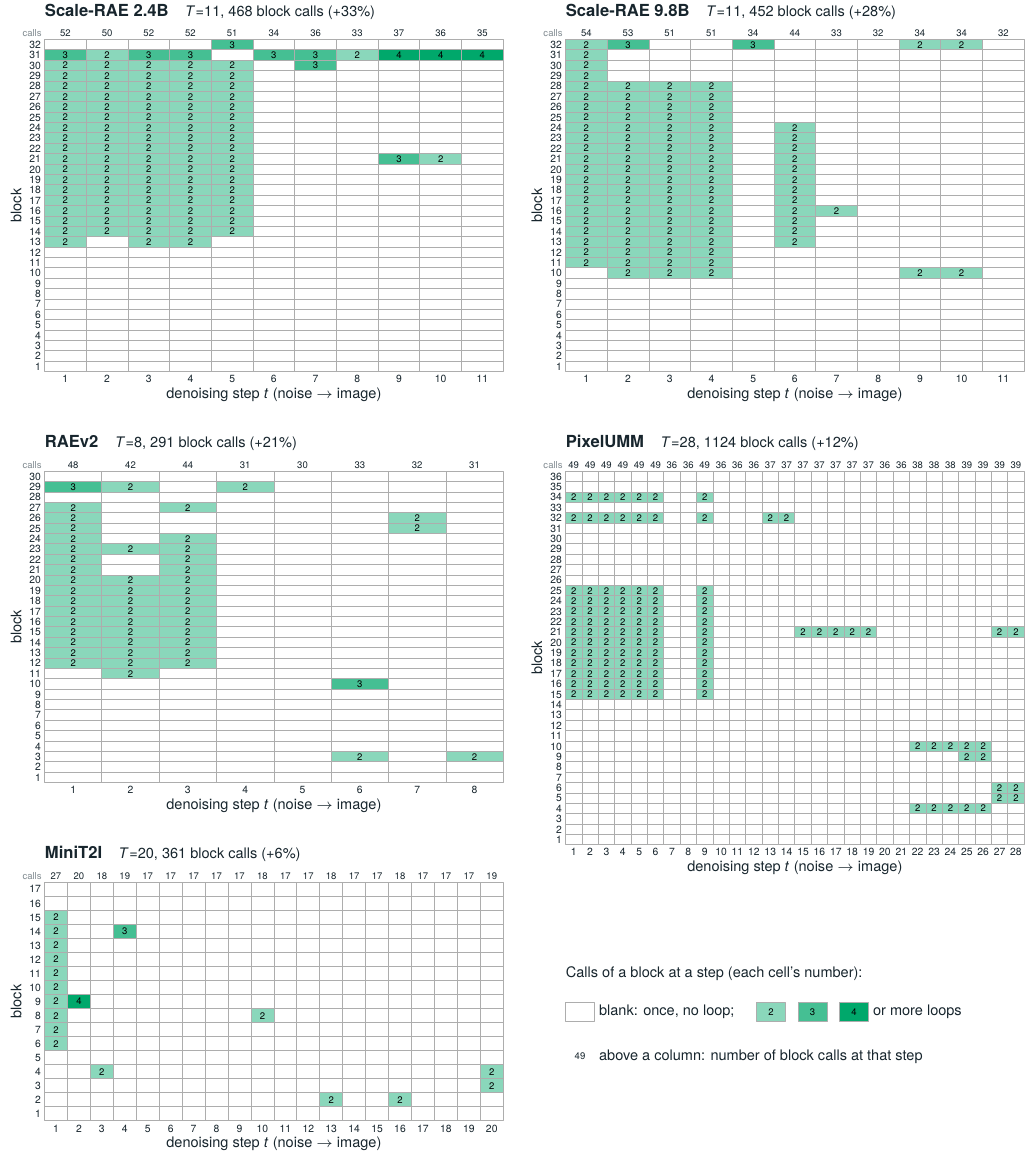}
  \caption{\textbf{Learned loop schedules} of the \method{} rows in the main tables (NoRA training).
    Columns are the network evaluations from noise (left) to image (right), rows are the transformer blocks from input (bottom) to output (top), and a shaded cell gives how many times that block is evaluated at that step (blank: once); the numbers above the columns are the block calls of each step.
    Repeats are layer-major (\cref{eq:damped-loop}): each block finishes its repeats before the next block starts.
    Beside each name: the step count $T$ as in the tables, the total block calls per image, and the increase over the same steps without loops.
    PixelUMM is the 256\,px-trained schedule used for the 512\,px rows.}
  \label{fig:genome-schedules}
\end{figure*}

\begin{figure*}[p]
  \centering
  \includegraphics[width=0.93\textwidth]{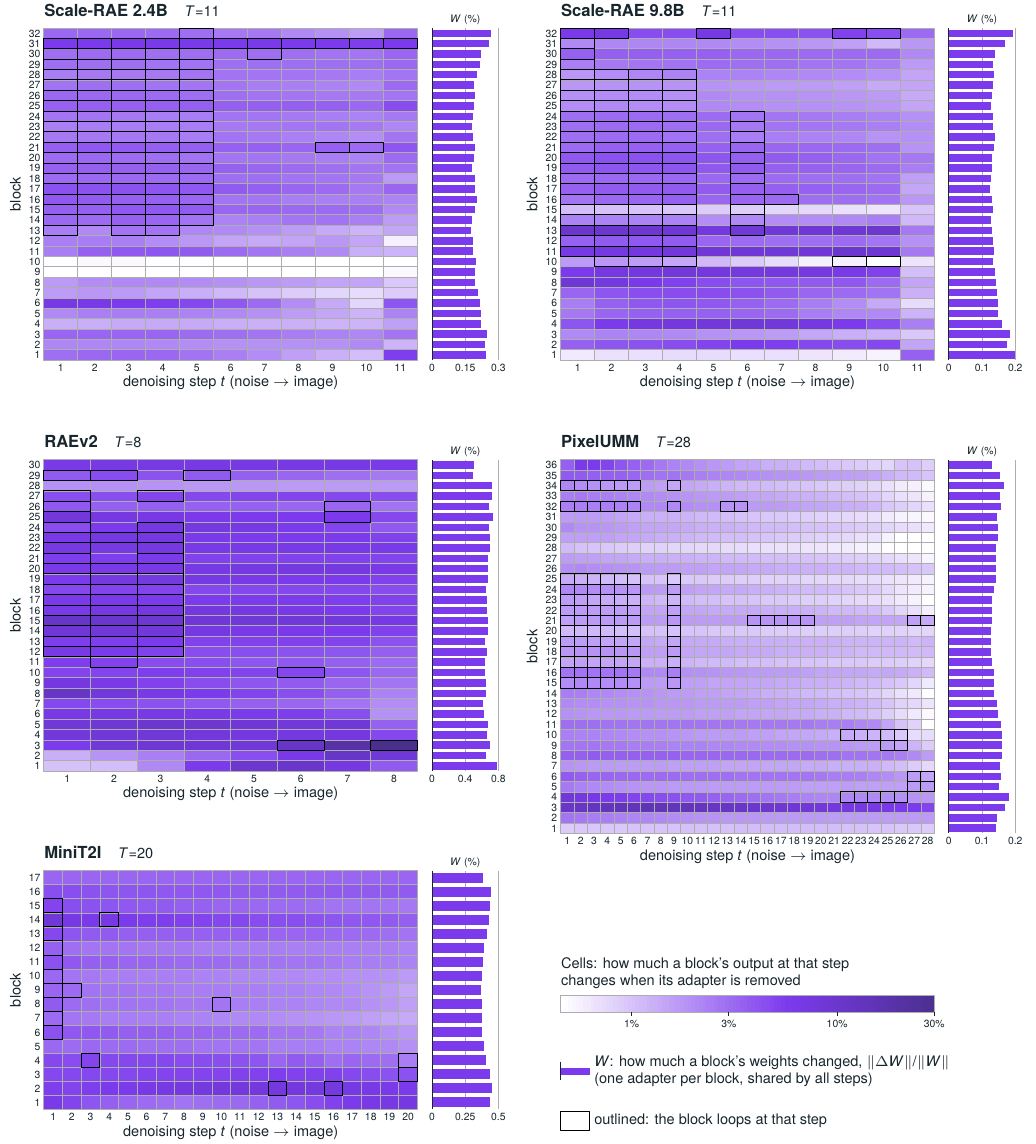}%
  \caption{\textbf{Impact of learned adapters}, for the schedules of \cref{fig:genome-schedules}.
    A black outline marks a cell where that block loops at that step.
    A cell's shade is how much block $b$'s output at step $t$ changes when only that block's NoRA adapter is removed (reset to its initialization, $\Delta W{=}0$; on Scale-RAE also its adaLN offset).
    Mathematically:
    $\sum\lVert\Delta'_b(h)-\Delta_b(h)\rVert/\sum\lVert\Delta_b(h)\rVert$ computed over every evaluation of the block at that step, 32 ImageReward prompts and the image tokens,
    where $h$ is that block's input on the \method{} trajectory.
    The $W$ bars show how much each block's weights changed, relative to their pretrained size.
    Mathematically, block $b$'s bar is
    $W_b=\sqrt{\sum_p\lVert\Delta W_p\rVert_F^2}\big/\sqrt{\sum_p\lVert W_p\rVert_F^2}$ (in \%, on each panel's own axis),
    where $p$ ranges over the block's adapted attention and MLP projections, $W_p$ is the pretrained weight matrix of projection $p$, $\Delta W_p$ is the change the NoRA adapter makes to it, and $\lVert\cdot\rVert_F$ is the Frobenius norm.
    The adapters change every block at every step: by $1.4\%$ on PixelUMM on median, and $5.5\%$ on RAEv2.
    Within a block, the adapter changes the output $1.13$--$1.32\times$ more at looped steps (geometric mean) than at the block's unlooped steps, but looped blocks do not generally receive larger weight changes (rank correlation between the number of steps a block loops at and $W_b$: $-0.66$ to $0.11$).}
  \label{fig:adapter-change}
\end{figure*}

\Cref{fig:genome-schedules} shows the schedules behind the \method{} rows.
On the three RAE backbones the search loops long spans of the middle and late blocks during the first few steps, then mostly switches to loops of one or two blocks, which on Scale-RAE sit mainly at the last blocks.
PixelUMM repeats one middle span over its first steps and moves most of its loops to early blocks in the last steps.
MiniT2I loops least ($+6\%$ block calls): a span of middle blocks at the first step, one block evaluated four times at the second step and another three times at the fourth, and loops of one or two blocks at five later steps.
Blocks in long looped spans are evaluated twice; three or more evaluations occur only in spans of one or two blocks.
\Cref{fig:adapter-change} shows where the learned adapters act on these schedules: they change every block at every step, and a block's looped steps only moderately more than its other steps; their weight changes are spread nearly evenly over the blocks.
\twocolumn[{\begin{minipage}{\textwidth}
  \centering
  \includegraphics[width=\textwidth]{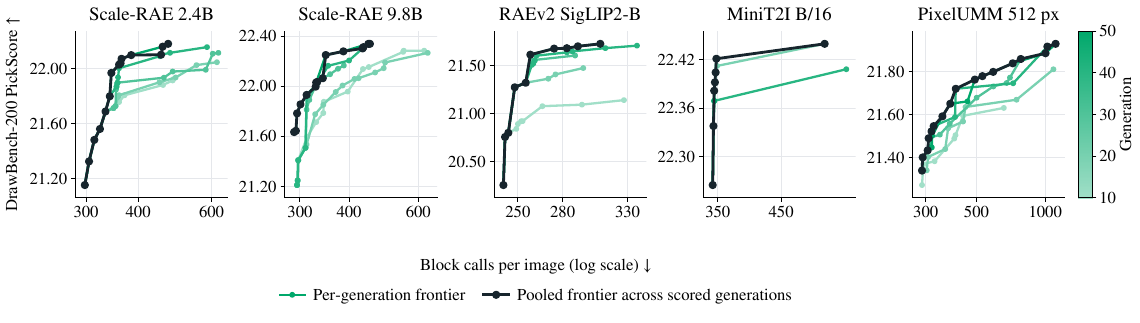}
  \captionsetup{hypcap=false}%
  \captionof{figure}{\textbf{Held-out PickScore fronts during search.}
    Green curves show the Pareto fronts at generations 10, 20, 30, 40, and 50, with lighter curves for earlier generations.
    The dark curve shows the Pareto front pooled across the five scored generations.
    PickScore is averaged over 200 DrawBench prompts, with one image per prompt. Block calls are on a log scale.}
  \label{fig:supp:frontiers}
\end{minipage}
\par\vspace{10pt}}]
\suppressfloats[t]%

\subsection{Search dynamics}
\label{sec:supp:frontiers}
At each of five search snapshots, we take the candidates on the training HPSv3 front and reevaluate them with PickScore on held-out DrawBench prompts and seeds.
\Cref{fig:supp:frontiers} shows the resulting quality--compute fronts for all five backbones.

\section{Ablations}
\label{app:ablation}

\subsection{Adapter parametrization}
\label{sec:supp:adapter-ablation}
\begin{table}[t]
\centering
\footnotesize
\setlength{\tabcolsep}{2.2pt}
\caption{\textbf{Adapter parametrization} on Scale-RAE DiT-2.4B with a fixed loop schedule (\cref{sec:supp:adapter-ablation}).
ImageReward $\uparrow$ after $N$ AdamW updates, at each method's learning rate (lr), on 100 prompts $\times$ 2 images; one adaptation seed per arm. TaRA$_{0.3}$: TaRA with Ledoit--Wolf shrinkage 0.3.
Two seeds of the same NoRA arm differ by 0.20 at 128 updates.
Best per column in \textbf{bold}.}
\label{tab:supp:adapter-ablation}
\begin{tabular}{lcrrcrr}
\toprule
 & \multicolumn{3}{c}{Screen, $T{=}11$} & \multicolumn{3}{c}{Confirm, $T{=}20$} \\
\cmidrule(lr){2-4}\cmidrule(lr){5-7}
Adapter & lr & $N{=}32$ & $N{=}64$ & lr & $N{=}64$ & $N{=}128$ \\
\midrule
\stripe No adaptation & -- & $-$1.151 & $-$1.151 & -- & 0.251 & 0.251 \\
LoRA & $10^{-3}$ & $-$0.131 & 0.292 & $10^{-3}$ & 0.692 & $-$1.088 \\
\stripe PiSSA & $10^{-4}$ & $-$0.492 & 0.021 & $2{\times}10^{-4}$ & 0.408 & 0.458 \\
TaRA & $10^{-4}$ & $-$0.727 & 0.060 & $2{\times}10^{-4}$ & 0.118 & 0.317 \\
\stripe TaRA$_{0.3}$ & $10^{-4}$ & 0.020 & 0.373 & $10^{-4}$ & \textbf{0.722} & 0.785 \\
\stripe  & & & & $2{\times}10^{-4}$ & 0.561 & $-$0.086 \\
NoRA & $3{\times}10^{-4}$ & \textbf{0.045} & \textbf{0.448} & $10^{-4}$ & 0.597 & 0.784 \\
 & & & & $2{\times}10^{-4}$ & 0.590 & \textbf{0.810} \\
\specialrule{\heavyrulewidth}{0pt}{\belowbottomsep}
\end{tabular}
\end{table}

We select the adapter parametrization through a preliminary
ablation on Scale-RAE DiT-2.4B. To isolate the effect of the
adapter from the evolutionary search, we optimize each adapter
under a fixed loop schedule using the inner loop described in
\cref{sec:method:inner}: four AdamW updates per round, four
images per update, ImageReward as the differentiable reward,
gradient clipping at 1.0, and no weight decay.

\paragraph{Adapter variants.}
We compare four parametrizations of the low-rank update
$\Delta W$ to a pretrained weight $W$. Adapters are applied
to the attention and MLP projections in every transformer
block, using rank 4 unless otherwise specified.

\begin{itemize}
    \item \textbf{LoRA}~\cite{hu2022lora}:
    $\Delta W=BA$, with $B$ initialized to zero and $A$
    initialized randomly. Both factors are trained.

    \item \textbf{PiSSA}~\cite{meng2024pissa}:
    initializes the trainable factors from the leading
    rank-$r$ singular components of $W$, with
    $B=U_rS_r^{1/2}$ and $A=S_r^{1/2}V_r^\top$.
    The frozen base weight is set to $W-BA$ to preserve
    the pretrained function at initialization.

    \item \textbf{TaRA}~\cite{tara}:
    follows PiSSA but initializes the factors using a
    curvature-weighted rank-$r$ approximation,
    $\Sigma_G^{-1}\mathrm{SVD}_r(\Sigma_G W\Sigma_X)
    \Sigma_X^{-1}$.
    The input-activation and output-gradient covariance
    factors $\Sigma_X$ and $\Sigma_G$ are estimated from
    32 reward-gradient trajectories. We additionally
    evaluate Ledoit--Wolf shrinkage towards the identity
    (weight 0.3), which pulls the noisy, elongated
    covariance ellipsoid towards a sphere.

    \item \textbf{NoRA}~\cite{nora}:
    parametrizes the update as $\Delta W=U(BA)V^\top$,
    where $U$ and $V$ are the frozen top-192 singular
    vectors of $W$. The inner factors are initialized
    from the leading singular values and trained with
    rank 48. As in PiSSA, the frozen base weight is
    adjusted to preserve the pretrained function.
    Despite its higher rank, NoRA uses fewer trainable
    parameters than rank-4 LoRA (2.75M vs.\ 4.59M).
\end{itemize}

\paragraph{Evaluation protocol.}
We first sweep learning rates for each variant over 64
gradient updates on a $T=11$ loop schedule, then evaluate
each variant at one or two learning rates over 128 updates on a $T=20$
schedule. We report ImageReward on 100 ImageReward prompts,
generating two images per prompt with held-out noise seeds
shared across all variants ($n=200$).

\paragraph{Results.}
NoRA achieves the highest or comparable reward to all
alternatives after 128 updates
(\cref{tab:supp:adapter-ablation}).
PiSSA and TaRA without shrinkage trail NoRA by 0.3--0.5
ImageReward points. With shrinkage, TaRA improves faster
initially ($+0.13$ over NoRA after 64 updates of the $T{=}20$ run, paired $t=3.4$)
and matches NoRA at 128 updates, but becomes unstable at
a learning rate of $2{\times}10^{-4}$, where NoRA remains
stable. LoRA requires a higher learning rate ($10^{-3}$)
to be competitive at 64 updates, but collapses before
128 updates.

We also observe substantial variation across adaptation
seeds: two runs of NoRA differ by 0.20 ImageReward points
at 128 updates (paired $t=4.1$), warranting caution when
interpreting smaller differences between variants.
We therefore adopt NoRA throughout our experiments for
its competitive reward, stability across learning rates
and schedule lengths, and parameter efficiency.

This ablation predates our final Scale-RAE
configuration (\cref{sec:supp:backbones}); we use it only
to compare adapter parametrizations.

\subsection{Inheritance}
\label{sec:supp:inheritance}
\begin{table*}[t]
\centering
\footnotesize
\setlength{\tabcolsep}{4pt}
\caption{\textbf{Inheritance} on RAEv2 SigLIP2-B (\cref{sec:supp:inheritance}). Each search uses the same configuration, seed and 50 generations; the pick follows the held-out rule of \cref{sec:supp:hparams}. Metrics as in~\cref{tab:scale-rae-main}. Best per column in \textbf{bold}, second best \underline{underlined}.}
\label{tab:supp:inheritance}
\rowcolors{1}{rowstripe}{}
\begin{tabular}{lrrcccccc}
\hiderowcolors
\toprule
 & & & & & & & \multicolumn{2}{c}{GenEval\,2 $\uparrow$} \\
\cmidrule(lr){8-9}
Search & \shortstack{Block\\calls $\downarrow$} & TMACs $\downarrow$ & DPG $\uparrow$ & \shortstack{Image-\\Reward $\uparrow$} & HPSv3 $\uparrow$ & \shortstack{Pick-\\Score $\uparrow$} & AM & GM \\
\midrule
\stripestart
Frozen, $T{=}18$ & 826 & 7.91 & 75.67 & 0.040 & 4.67 & 19.86 & \underline{0.454} & 0.086 \\
Darwinian, $T{=}10$ & \underline{398} & \underline{3.88} & \underline{76.13} & \underline{0.085} & \underline{4.79} & \underline{20.03} & \underline{0.454} & \underline{0.097} \\
\textbf{Lamarckian (\method{}), $T{=}8$} & \textbf{291} & \textbf{2.82} & \textbf{80.69} & \textbf{0.984} & \textbf{10.97} & \textbf{20.91} & \textbf{0.521} & \textbf{0.104} \\
\bottomrule
\end{tabular}
\end{table*}

We compare three ways of passing adapted weights through the search on RAEv2 SigLIP2-B, with the configuration, seed and 50 generations of the \method{} search (\cref{tab:supp:inheritance}).
\emph{Lamarckian} is \method{}: children inherit their parent's adapted weights and optimizer state.
\emph{Darwinian} adapts every child for the same number of updates and selects on the adapted score, but children start from the pretrained weights, so adaptation is not inherited; survivors keep their own adapted weights.
\emph{Frozen} runs the same search without adaptation, so it searches schedules for the pretrained weights.
The deployed pick of each search uses the held-out rule of \cref{sec:supp:hparams}.
The Lamarckian pick scores 80.69 on DPG-Bench at 2.82 TMACs,
compared with 76.13 at 3.88 TMACs for the Darwinian pick and
75.67 at 7.91 TMACs for the frozen pick.
It also has the highest HPSv3 and GenEval scores of the three picks
(\cref{tab:supp:inheritance,tab:geneval1-raev2-siglip2-b}).

\section{Baselines}
\label{sec:supp:baselines}

\subsection{Adapters-only control}
\label{sec:supp:adapters}

To isolate the contribution of looping from that of reward
fine-tuning, we train an adapters-only control using the same
NoRA parametrization, reward, training prompts, optimizer and
learning rate as \method{} on each backbone
(\cref{tab:supp:hparams}), but with a fixed, no-loop sampler.
We deliberately favor this baseline in both its inference
and adaptation budgets.

\paragraph{Inference budget.}
We use the shortest no-loop trajectory whose block-call count
meets or exceeds that of the selected \method{} candidate:
$T{=}15$ on Scale-RAE DiT-2.4B (480 vs.\ 468 block calls)
and DiT-9.8B (480 vs.\ 452), $T{=}10$ on RAEv2
(300 vs.\ 291), $T{=}22$ on MiniT2I (374 vs.\ 361),
and $T{=}32$ on PixelUMM (1152 vs.\ 1124).

\paragraph{Training and selection.}
We train each control for 512 AdamW updates with two
independent adaptation seeds. This gives each run
approximately three to four times as many gradient updates
as the lineages of the selected \method{} candidates
(124--184 updates).
We evaluate held-out HPSv3 every 32 updates and select
the best checkpoint across both seeds, giving 32
checkpoints to choose from per backbone.
As in \method{}, PixelUMM is trained at 256\,px and
evaluated at 512\,px.

\subsection{Efficient Adjoint Matching}
\label{sec:supp:eam}
\begin{table*}[t]
\centering
\footnotesize
\setlength{\tabcolsep}{4pt}
\caption{\textbf{EAM settings} (\cref{sec:supp:eam}). Updates use 512 samples each. ``Used'' is the checkpoint in Tabs.~\ref{tab:scale-rae-main} and~\ref{tab:pixel-main}, which also warm-starts EAM\,+\,\method{}. PixelUMM trains at 256\,px and is evaluated at 512\,px.}
\label{tab:supp:eam}
\rowcolors{1}{rowstripe}{}
\begin{tabular}{lccccc}
\hiderowcolors
\toprule
 & Scale-RAE DiT-2.4B & Scale-RAE DiT-9.8B & RAEv2 SigLIP2-B & MiniT2I B/16 & PixelUMM \\
\midrule
\stripestart
Training steps $T$ & 24 & 24 & 10 & 21 & 20 \\
Target ratio & $3{\times}10^3$ & $10^4$ & $3{\times}10^4$ & $3{\times}10^4$ & $10^4$ \\
Reward scale $\lambda$ & 8{,}577 & 30{,}651 & 19{,}681 & 138{,}706 & 17{,}911 \\
Updates trained & 566 & 184 & 2734 & 1760 & 610 \\
Update used & 566 (final) & 184 (final) & 2734 (final) & 360 (held-out best) & 610 (final) \\
GPU-hours & 71 & 44 & 53 & 88 & 106 \\
\bottomrule
\end{tabular}
\end{table*}

Efficient Adjoint Matching (EAM)~\cite{eam} is an alternative
approach to reward fine-tuning based on an adjoint-matching
objective~\cite{domingoenrich2025adjoint}.
EAM generates on-policy rollouts without gradients,
computes the reward gradient at the final image, and
regresses the model's velocity at a sampled noise level
onto an adjoint-derived target.

\paragraph{Training and selection.}
To isolate differences in reward optimization rather than
adapter parametrization, EAM uses the same NoRA adapters,
target projections, training prompts and ImageReward
objective as \method{}.
We give EAM a GPU-hour budget comparable to that of the \method{} search (\cref{tab:supp:eam,tab:supp:hparams}),
rather than the adaptation budget of any individual lineage.
The exception is PixelUMM, for which we terminate training
early after two instances of collapse.
To give EAM a favorable comparison, we evaluate both the
final checkpoint and the checkpoint with the highest
held-out HPSv3, using the same held-out prompts and seeds
as the \method{} search.

\paragraph{Implementation.}
Across backbones, we use $C{=}0.51$, AdamW with a learning
rate of $10^{-4}$, weight decay of $10^{-4}$, gradient
clipping at 1.0, and 512 samples per update.
Regression times are sampled from the backbone's shifted
time grid, with 60\% of each batch on the noise side and
$t\geq 0.02$. The anchor term is enabled, using the initial
adapter weights as reference.

We calibrate the reward scale $\lambda$ against the
base-velocity magnitude using 128 base rollouts.
For all backbones except MiniT2I, we screen target
reward-gradient-to-velocity ratios in
$\{10^3,3{\times}10^3,10^4,3{\times}10^4\}$
using short runs evaluated on held-out HPSv3.

\paragraph{Combining EAM with looping.}
We consider two variants initialized from EAM-trained
adapters:
\begin{itemize}
    \item \textbf{EAM\,+\,learned loops.}
    We freeze the EAM adapters and disable the inner loop,
    optimizing only the loop schedule and denoising step
    count $T$ on RAEv2.
    \item \textbf{EAM\,+\,\method{}.}
    We run the full \method{} search, initializing the
    generation-0 adapters with the EAM weights and a
    fresh optimizer. Subsequent generations inherit
    and adapt weights as usual.
\end{itemize}
EAM\,+\,\method{} uses the final EAM checkpoint on the RAE
backbones and PixelUMM, and the best held-out checkpoint
on MiniT2I. All other search settings remain unchanged
(\cref{tab:supp:hparams}).
To compare EAM with \method{} at matched compute, we sample EAM, without retraining, at $T{=}15$ on Scale-RAE (the block calls of the adapters-only control) at $T{=}9$ on RAEv2 (270 vs.\ 255 block calls of EAM\,+\,\method{}), at $T{=}22$ on MiniT2I (374 vs.\ 345), and at $T\in\{16,18,20,24,28,32\}$ on PixelUMM, where $T{=}18$ (648 vs.\ 637) is the block-matched row (\cref{tab:scale-rae-main,tab:pixel-main,tab:supp:steps}); the EAM rows of \cref{tab:tts-combo-eam} use $T{=}15$ on Scale-RAE, $T{=}9$ on RAEv2 and $T{=}18$ on PixelUMM.

\subsection{TTS samplers}
\label{sec:supp:tts-setup}
All samplers use ImageReward as the verifier, run at the step count $T$ of the model they sample from (the \method{} pick's $T$ for the \method{} rows; the smallest $T$ whose block calls reach those of the pick for the no-loop rows, $T{=}15$ on Scale-RAE, $T{=}10$ on RAEv2, $T{=}22$ on MiniT2I and $T{=}32$ on PixelUMM; the smallest $T$ that reaches the block calls of EAM\,+\,\method{} for the EAM rows, $T{=}15$, $9$, $21$ and $18$ on Scale-RAE, RAEv2, MiniT2I and PixelUMM), and use $N{\in}\{2,4\}$ particles.
Intermediate verifier calls score the decoded denoised prediction; the output is the final image with the highest ImageReward.
\begin{itemize}
  \item \textbf{Best-of-$N$}~\cite{ma2025inference}: $N$ independent trajectories; $V{=}N$ verifier calls.
  \item \textbf{PSP}~\cite{psp}: starts $2N$ trajectories, keeps the best $N$ and later the best $N/2$; the two pruning steps are the pair closest to 25\% and 50\% of $T$ that spends exactly $NT$ network evaluations, the cost of Best-of-$N$. $V{=}7$ at $N{=}2$ and 14 at $N{=}4$.
  \item \textbf{GLASS\,+\,FKS}~\cite{glass,singhal2025fks}: the trajectory is split into four segments at steps $\mathrm{round}(iT/4)$; within a segment, GLASS transitions ($\rho{=}0.4$) take as many inner evaluations as the segment has sampler steps, and Feynman--Kac steering resamples the particles multinomially at every interior boundary with the \texttt{max} potential and $\lambda{=}10$ on ImageReward. A boundary's denoised preview is reused as the next segment's first evaluation. $V{=}8$ at $N{=}2$ and 16 at $N{=}4$.
\end{itemize}
On the 4-step MeanFlow model the same rules apply with $T{=}4$. For \method{} on MeanFlow ($T{=}3$), PSP keeps its $2N\to N\to N/2$ shape at steps 1 and 2, which costs $3.5N$ instead of $3N$ evaluations (+17\%); GLASS\,+\,FKS has three segments at $T{=}3$, so $V{=}6$ at $N{=}2$ and 12 at $N{=}4$.

\subsection{Dense Token Loop and Loop Guidance}
\label{sec:supp:lg}
We run Dense Token Loop and Loop Guidance~\cite{yan2026loopguidance} with the settings of their paper on each RAE backbone, in our pipeline (prompt template, sampler and evaluation of \cref{sec:supp:backbones,sec:supp:eval}).
Dense Token Loop executes one fixed segment of blocks four times with the damping of \cref{eq:damped-loop} ($\ell_{t,b}{=}3$) on the steps of the first half of sampling, and no loops elsewhere: blocks 12--27 at steps 1--13 of $T{=}25$ on Scale-RAE (1424 block calls), and blocks 15--22 at steps 1--25 of $T{=}50$ on RAEv2 (2100 block calls).
Loop Guidance adds one unlooped pass at each looped step and extrapolates $v+g(v_{\text{loop}}-v)$ (1840 and 2850 block calls), with the paper's guidance scales: $g{=}2.8$ on DiT-2.4B, 6 on DiT-9.8B and 9 on RAEv2; we did not re-tune $g$ for these baselines.
For \method{}\,+\,Loop Guidance in the main tables we use $g{=}6$ on both Scale-RAE models, chosen on GenEval\,2 arithmetic mean from $g\in\{2,3,6,10\}$ (\cref{tab:lg-sweep-full}): it is the best value on DiT-2.4B and within 0.004 of $g{=}10$ on DiT-9.8B, where $g{=}10$ lowers HPSv3 and PickScore. On RAEv2, Loop Guidance does not improve GenEval\,2 at any $g$, so the main tables do not apply it there.
\definecolor{lgup}{rgb}{0.0,0.55,0.2}
\definecolor{lgdn}{rgb}{0.8,0.0,0.0}
\begin{table*}[t]
\centering
\footnotesize
    \caption[Loop Guidance on \method{} loops]{\textbf{Loop Guidance on \method{} loops.} $g{=}1$ is base \method{}; any $g{>}1$ adds a single unlooped pass per looped call, so cost is fixed for $g{>}1$.
    Metrics are evaluated as in~\cref{tab:scale-rae-main,tab:pixel-main}, with a distinct seed for this sweep, except on MiniT2I, which uses the seeds of~\cref{tab:pixel-main}, so its $g{=}1$ row is the \method{} row there.
    The first row of each block ($g{=}1$, black) is the baseline; \textcolor{lgup}{green ($\uparrow$)} and \textcolor{lgdn}{red ($\downarrow$)} denote values statistically significant higher or lower than it (paired 95\% CI).
}
\label{tab:lg-sweep-full}
\rowcolors{1}{rowstripe}{}
\begin{tabular}{NNcrrrrrrrr}
\hiderowcolors
\toprule
& & & & & & & & & \multicolumn{2}{c}{GenEval\,2 $\uparrow$} \\
\cmidrule(lr){10-11}
& Training & $g$ & \shortstack{Block\\calls $\downarrow$} & TMACs $\downarrow$ & DPG $\uparrow$ & \shortstack{Image-\\Reward $\uparrow$} & HPSv3 $\uparrow$ & \shortstack{Pick-\\Score $\uparrow$} & AM & GM \\
\midrule
\stripestart
& & 1 & 468 & 9.21 & 82.15 & 1.000 & 10.82 & 21.40 & 0.601 & 0.136 \\
& & 1.25 & 820 & 16.1 & 82.16 & \textcolor{lgup}{$\uparrow$1.014} & \textcolor{lgup}{$\uparrow$10.95} & \textcolor{lgup}{$\uparrow$21.42} & 0.603 & 0.137 \\
& & 1.5 & 820 & 16.1 & 82.14 & \textcolor{lgup}{$\uparrow$1.023} & \textcolor{lgup}{$\uparrow$11.05} & \textcolor{lgup}{$\uparrow$21.44} & \textcolor{lgup}{$\uparrow$0.609} & 0.141 \\
& & 1.75 & 820 & 16.1 & \textcolor{lgup}{$\uparrow$82.54} & \textcolor{lgup}{$\uparrow$1.030} & \textcolor{lgup}{$\uparrow$11.12} & \textcolor{lgup}{$\uparrow$21.44} & \textcolor{lgup}{$\uparrow$0.614} & 0.142 \\
& & 2 & 820 & 16.1 & 82.41 & \textcolor{lgup}{$\uparrow$1.039} & \textcolor{lgup}{$\uparrow$11.17} & \textcolor{lgup}{$\uparrow$21.45} & \textcolor{lgup}{$\uparrow$0.616} & 0.141 \\
& & 3 & 820 & 16.1 & 82.55 & \textcolor{lgup}{$\uparrow$1.048} & \textcolor{lgup}{$\uparrow$11.23} & 21.43 & \textcolor{lgup}{$\uparrow$0.622} & 0.142 \\
& & 6 & 820 & 16.1 & 81.75 & \textcolor{lgup}{$\uparrow$1.024} & \textcolor{lgup}{$\uparrow$11.10} & \textcolor{lgdn}{$\downarrow$21.28} & \textcolor{lgup}{$\uparrow$0.627} & 0.136 \\
\multirow{-8}{*}{\rotatebox{90}{\shortstack{Scale-RAE\\DiT-2.4B}}} &\multirow{-8}{*}{NoRA} & 10 & 820 & 16.1 & \textcolor{lgdn}{$\downarrow$81.09} & \textcolor{lgdn}{$\downarrow$0.973} & \textcolor{lgdn}{$\downarrow$10.61} & \textcolor{lgdn}{$\downarrow$21.01} & \textcolor{lgup}{$\uparrow$0.626} & 0.129 \\
\midrule
\stripestart
& & 1 & 452 & 35.3 & 83.78 & 0.991 & 10.88 & 21.50 & 0.631 & 0.171 \\
& & 1.25 & 740 & 57.8 & \textcolor{lgup}{$\uparrow$84.18} & \textcolor{lgup}{$\uparrow$1.010} & \textcolor{lgup}{$\uparrow$10.97} & \textcolor{lgup}{$\uparrow$21.52} & 0.636 & 0.169 \\
& & 1.5 & 740 & 57.8 & \textcolor{lgup}{$\uparrow$84.22} & \textcolor{lgup}{$\uparrow$1.020} & \textcolor{lgup}{$\uparrow$11.05} & \textcolor{lgup}{$\uparrow$21.54} & \textcolor{lgup}{$\uparrow$0.639} & 0.168 \\
& & 1.75 & 740 & 57.8 & \textcolor{lgup}{$\uparrow$84.53} & \textcolor{lgup}{$\uparrow$1.029} & \textcolor{lgup}{$\uparrow$11.12} & \textcolor{lgup}{$\uparrow$21.57} & \textcolor{lgup}{$\uparrow$0.640} & 0.167 \\
& & 2 & 740 & 57.8 & \textcolor{lgup}{$\uparrow$84.42} & \textcolor{lgup}{$\uparrow$1.033} & \textcolor{lgup}{$\uparrow$11.19} & \textcolor{lgup}{$\uparrow$21.59} & \textcolor{lgup}{$\uparrow$0.644} & 0.168 \\
& & 3 & 740 & 57.8 & \textcolor{lgup}{$\uparrow$84.54} & \textcolor{lgup}{$\uparrow$1.063} & \textcolor{lgup}{$\uparrow$11.29} & \textcolor{lgup}{$\uparrow$21.61} & \textcolor{lgup}{$\uparrow$0.652} & 0.166 \\
& & 6 & 740 & 57.8 & 84.22 & \textcolor{lgup}{$\uparrow$1.050} & \textcolor{lgup}{$\uparrow$11.19} & \textcolor{lgup}{$\uparrow$21.55} & \textcolor{lgup}{$\uparrow$0.660} & 0.167 \\
& & 10 & 740 & 57.8 & 83.94 & 0.995 & \textcolor{lgdn}{$\downarrow$10.56} & \textcolor{lgdn}{$\downarrow$21.16} & \textcolor{lgup}{$\uparrow$0.664} & 0.166 \\
& & 15 & 740 & 57.8 & \textcolor{lgdn}{$\downarrow$77.53} & \textcolor{lgdn}{$\downarrow$0.404} & \textcolor{lgdn}{$\downarrow$4.68} & \textcolor{lgdn}{$\downarrow$19.84} & 0.635 & 0.188 \\
\multirow{-10}{*}{\rotatebox{90}{\shortstack{Scale-RAE\\DiT-9.8B}}} &\multirow{-10}{*}{NoRA} & 20 & 740 & 57.8 & \textcolor{lgdn}{$\downarrow$53.93} & \textcolor{lgdn}{$\downarrow$$-$0.981} & \textcolor{lgdn}{$\downarrow$$-$2.75} & \textcolor{lgdn}{$\downarrow$18.56} & \textcolor{lgdn}{$\downarrow$0.481} & \textcolor{lgdn}{$\downarrow$0.141} \\
\midrule
\stripestart
& & 1 & 291 & 2.82 & 80.70 & 0.984 & 10.97 & 20.91 & 0.522 & 0.105 \\
& & 1.25 & 501 & 4.85 & 80.86 & 0.987 & \textcolor{lgup}{$\uparrow$11.00} & 20.90 & 0.519 & 0.102 \\
& & 1.5 & 501 & 4.85 & 80.91 & 0.983 & \textcolor{lgup}{$\uparrow$11.01} & \textcolor{lgdn}{$\downarrow$20.89} & 0.519 & 0.100 \\
& & 1.75 & 501 & 4.85 & 80.89 & 0.984 & \textcolor{lgup}{$\uparrow$11.03} & \textcolor{lgdn}{$\downarrow$20.89} & 0.519 & 0.099 \\
& & 2 & 501 & 4.85 & 80.95 & 0.980 & \textcolor{lgup}{$\uparrow$11.04} & \textcolor{lgdn}{$\downarrow$20.88} & 0.521 & 0.099 \\
& & 3 & 501 & 4.85 & 80.68 & \textcolor{lgdn}{$\downarrow$0.952} & 10.95 & \textcolor{lgdn}{$\downarrow$20.83} & 0.517 & \textcolor{lgdn}{$\downarrow$0.083} \\
& & 6 & 501 & 4.85 & \textcolor{lgdn}{$\downarrow$79.05} & \textcolor{lgdn}{$\downarrow$0.854} & \textcolor{lgdn}{$\downarrow$10.54} & \textcolor{lgdn}{$\downarrow$20.62} & 0.515 & \textcolor{lgdn}{$\downarrow$0.077} \\
\multirow{-8}{*}{\rotatebox{90}{\shortstack{RAEv2\\SigLIP2-B}}} &\multirow{-8}{*}{NoRA} & 10 & 501 & 4.85 & \textcolor{lgdn}{$\downarrow$76.51} & \textcolor{lgdn}{$\downarrow$0.695} & \textcolor{lgdn}{$\downarrow$9.74} & \textcolor{lgdn}{$\downarrow$20.31} & \textcolor{lgdn}{$\downarrow$0.500} & \textcolor{lgdn}{$\downarrow$0.070} \\
\midrule
\stripestart
&  & 1 & 361 & 8.56 & 84.28 & 0.982 & 10.59 & 21.13 & 0.710 & 0.251 \\
&  & 1.25 & 497 & 11.79 & 84.34 & 0.975 & \textcolor{lgup}{$\uparrow$10.67} & 21.13 & 0.706 & 0.245 \\
&  & 1.5 & 497 & 11.79 & 84.18 & 0.973 & \textcolor{lgup}{$\uparrow$10.74} & 21.13 & 0.713 & 0.246 \\
&  & 1.75 & 497 & 11.79 & \textcolor{lgdn}{$\downarrow$83.91} & \textcolor{lgdn}{$\downarrow$0.962} & \textcolor{lgup}{$\uparrow$10.83} & \textcolor{lgdn}{$\downarrow$21.11} & 0.714 & 0.251 \\
&  & 2 & 497 & 11.79 & \textcolor{lgdn}{$\downarrow$83.80} & \textcolor{lgdn}{$\downarrow$0.967} & \textcolor{lgup}{$\uparrow$10.90} & \textcolor{lgdn}{$\downarrow$21.11} & 0.712 & 0.243 \\
&  & 3 & 497 & 11.79 & 84.18 & \textcolor{lgdn}{$\downarrow$0.952} & \textcolor{lgup}{$\uparrow$11.19} & \textcolor{lgdn}{$\downarrow$21.06} & 0.714 & 0.255 \\
&  & 6 & 497 & 11.79 & 84.11 & \textcolor{lgdn}{$\downarrow$0.857} & \textcolor{lgup}{$\uparrow$10.96} & \textcolor{lgdn}{$\downarrow$20.83} & 0.713 & 0.260 \\
\multirow{-8}{*}{\rotatebox{90}{\shortstack{MiniT2I\\B/16}}} &\multirow{-8}{*}{NoRA} & 10 & 497 & 11.79 & \textcolor{lgdn}{$\downarrow$82.24} & \textcolor{lgdn}{$\downarrow$0.544} & \textcolor{lgdn}{$\downarrow$8.77} & \textcolor{lgdn}{$\downarrow$20.24} & \textcolor{lgdn}{$\downarrow$0.683} & 0.259 \\
\midrule
\stripestart
& & 1 & 1124 & 464.0 & 85.96 & 0.725 & 9.71 & 21.05 & 0.700 & 0.238 \\
& & 1.25 & 1880 & 776.1 & 85.77 & 0.721 & \textcolor{lgup}{$\uparrow$9.78} & \textcolor{lgdn}{$\downarrow$21.00} & 0.705 & 0.242 \\
& & 1.5 & 1880 & 776.1 & 85.97 & 0.718 & \textcolor{lgup}{$\uparrow$9.86} & \textcolor{lgdn}{$\downarrow$20.95} & 0.699 & 0.235 \\
 &\multirow{-4}{*}{NoRA} & 1.75 & 1880 & 776.1 & 85.87 & \textcolor{lgdn}{$\downarrow$0.699} & \textcolor{lgup}{$\uparrow$9.91} & \textcolor{lgdn}{$\downarrow$20.89} & 0.695 & 0.225 \\
\cmidrule(lr){2-11}
\stripestart
& & 1 & 637 & 263.0 & 86.39 & 0.752 & 9.47 & 21.09 & 0.705 & 0.246 \\
& & 1.25 & 1069 & 441.3 & 86.10 & \textcolor{lgup}{$\uparrow$0.770} & \textcolor{lgup}{$\uparrow$9.53} & 21.09 & 0.703 & 0.243 \\
& & 1.5 & 1069 & 441.3 & \textcolor{lgdn}{$\downarrow$85.91} & 0.758 & \textcolor{lgup}{$\uparrow$9.62} & \textcolor{lgdn}{$\downarrow$21.06} & 0.698 & 0.238 \\
\multirow{-8}{*}{\rotatebox{90}{\shortstack{PixelUMM\\512\,px}}} &\multirow{-4}{*}{Curriculum} & 1.75 & 1069 & 441.3 & \textcolor{lgdn}{$\downarrow$85.89} & 0.751 & \textcolor{lgup}{$\uparrow$9.60} & \textcolor{lgdn}{$\downarrow$21.00} & \textcolor{lgdn}{$\downarrow$0.691} & 0.230 \\
\bottomrule
\end{tabular}
\end{table*}

\Cref{tab:lg-sweep-full} applies Loop Guidance to the loops \method{} learned, sweeping its guidance scale $g$.

\section{Evaluation protocol}
\label{sec:supp:eval}
\paragraph{Image resolutions.}
The image evaluations use $224\times224$ for Scale-RAE,
$256\times256$ for RAEv2, and $512\times512$ for MiniT2I and
PixelUMM in the main tables. GenEval\,2 uses a common judging resolution,
as described below.

\paragraph{IR-100.}
For the preference frontiers, we generate one image per method for each
of the 100 ImageReward prompts~\cite{xu2023imagereward}, using seed
$7654321+i$ for zero-based prompt index $i$. We average per-image scores
from ImageReward-v1.0, HPSv3~\cite{ma2025hpsv3}, and
PickScore-v1~\cite{kirstain2023pickscore}.

\paragraph{HPDv3.}
The preference columns in the main tables use one output per prompt on
a fixed subset of 1{,}200 of the 12{,}000 HPDv3 benchmark
prompts~\cite{ma2025hpsv3}. To reduce evaluation cost across configurations
while preserving category balance, we sample 100 of the 1{,}000 prompts
in each of the 12 categories without replacement. For each category, we
shuffle its source indices with Python's \texttt{random.Random}, seeded
with the string \texttt{hpdv3-bench:20261010:}\allowbreak\textit{category},
where \textit{category} is the dataset's category name. We take the first
100 indices and retain their original order within each category.
We report mean ImageReward-v1.0, HPSv3, and PickScore-v1 over these same
1{,}200 prompts for every row.

For runs that generate the subset directly in eight shards of 150
prompts, the seed is $7654321+5000s+i$ for zero-based shard $s$ and
within-shard index $i$. PixelUMM runs that generate the concatenated subset in one pass use $7654321+i$ with $i$
indexing the concatenated subset. For runs that generate all 12{,}000
prompts, we restrict the per-image scores to the selected prompts and
retain the seed $7654321+j$, where $j$ is the original full-list index.
Comparisons across these seed conventions share prompts but are unpaired
in noise.

\paragraph{DPG-Bench.}
We generate four images per prompt for the 1{,}065 official
prompts~\cite{hu2024ella}, with consecutive seeds from zero and common
assignments across methods. We use ELLA's official DPG-Bench scorer
with the mPLUG large COCO VQA checkpoint. The scorer excludes
\texttt{partiprompts97}, yielding scores for 1{,}064 prompts.

\paragraph{GenEval\,2.}
We generate one image for each of the 800 official
prompts~\cite{geneval2}, using seeds 0--799 in prompt order.
For scoring at $512\times512$, we resize the Scale-RAE and RAEv2
outputs with Lanczos interpolation. We use the official Soft-TIFA
implementation (revision \texttt{a6e82d2}) with Qwen3-VL-8B-Instruct
and report the dataset averages of the per-prompt arithmetic and
geometric means of the question scores.

\paragraph{GenEval.}
We follow the official GenEval protocol~\cite{ghosh2023geneval}
with 553 prompts, four images per prompt, and consecutive seeds from
zero. We use the official object-detection-based scorer and average the
six category accuracies for the overall score. The evaluations in
\cref{tab:geneval1} run on NVIDIA RTX PRO 6000 Blackwell Server GPUs.

\paragraph{VBench.}
For PixelUMM video evaluation we generate five clips per prompt for
944 GPT-enhanced VBench prompts~\cite{huang2024vbench}. Each clip has
96 frames at $176\times320$ pixels (height by width) and 24 frames per
second. We use DPM-Solver++ with CFG scale 6 and time shift 10.
The seed for clip $k$ of prompt $i$ is $20261003+1000i+k$ for
$k=0,\ldots,4$, shared across methods. We score all 16 dimensions with
VBench (revision \texttt{fd18b3d}) in standard mode and use its
normalization and weights for the quality, semantic, and total scores.
We use five clips per prompt for every dimension, including temporal
flickering, for which the standard protocol uses 25.
All methods are generated and scored on nodes with eight
NVIDIA RTX PRO 6000 Blackwell Server Edition GPUs, with the same protocol, seeds and configuration;
the no-loop $T{=}32$ and EAM $T{=}18$ rows ran on a second node.

\section{Additional results}
\label{sec:supp:results}

\subsection{Pareto frontiers by family}
\label{sec:supp:pareto}
\begin{figure*}[tp]
  \centering
  \includegraphics{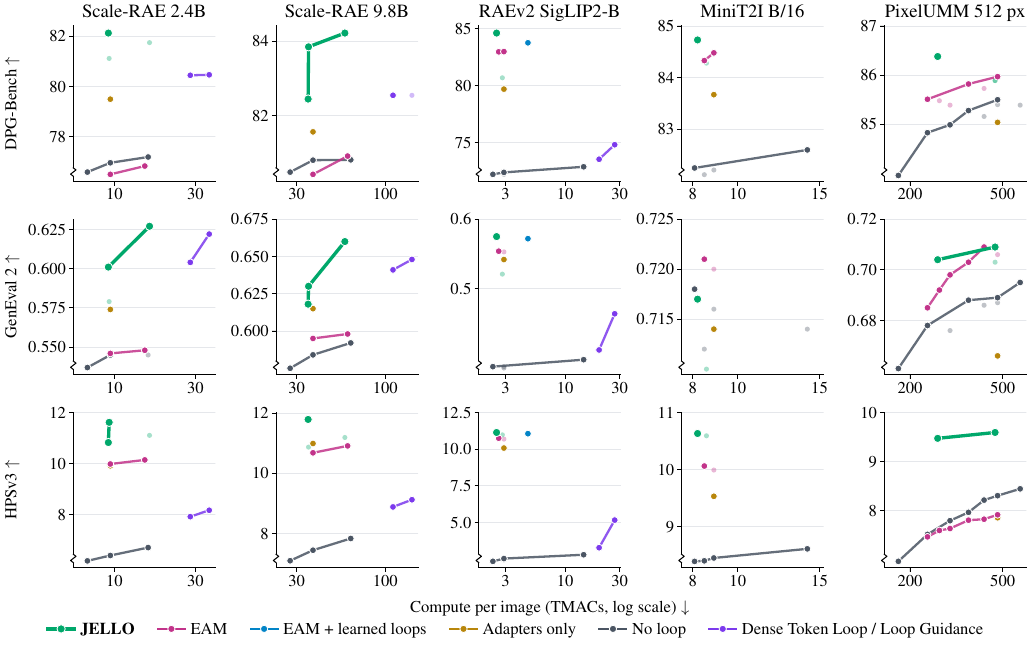}
  \caption{\textbf{Single-sample methods.}
    No TTS and no MeanFlow.
    DPG-Bench and GenEval\,2 are never optimized; HPSv3 is the search reward.
    Each line is a family's Pareto front, and faint dots are its other members.
    \method{} includes \method{}\,+\,Loop Guidance and EAM\,+\,\method{}.
    EAM\,+\,learned loops runs the genetic search over loop schedules on the EAM checkpoint with no adapter tuning (RAEv2 only).
    Adapters only trains NoRA adapters with \method{}'s inner loop and reward on a fixed no-loop sampler with at least as many block calls as \method{}'s pick, with no loops.}
  \label{fig:pareto-base}
\end{figure*}

\begin{figure*}[tp]
  \centering
  \includegraphics{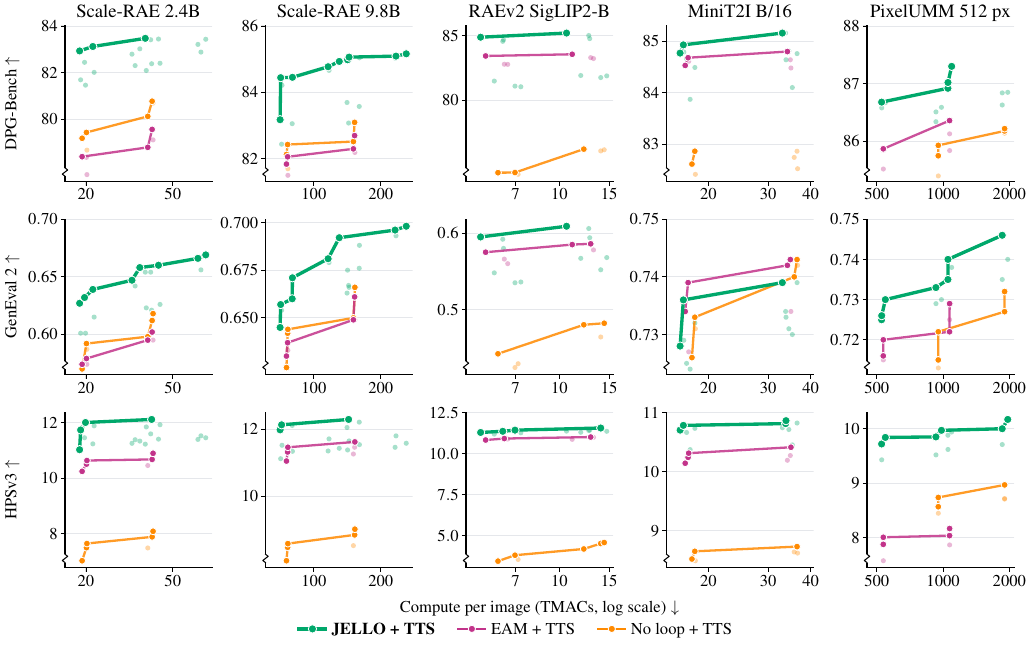}
  \caption{\textbf{TTS, grouped by model family.}
    Best-of-$N$, PSP and GLASS\,+\,FKS with two and four candidates; MeanFlow is in Fig.~\ref{fig:pareto-meanflow}.
    \method{}\,+\,TTS includes \method{}\,+\,Loop Guidance\,+\,TTS and EAM\,+\,\method{}\,+\,TTS.
    Every candidate runs at its model's own number of steps, so the cost of a sampler differs between models
    (on Scale-RAE, no loop samples at $T{=}15$ and EAM at $T{=}15$).
    Lines and faint dots as in Fig.~\ref{fig:pareto-base}.}
  \label{fig:pareto-tts}
\end{figure*}

\begin{figure*}[tp]
  \centering
  \includegraphics{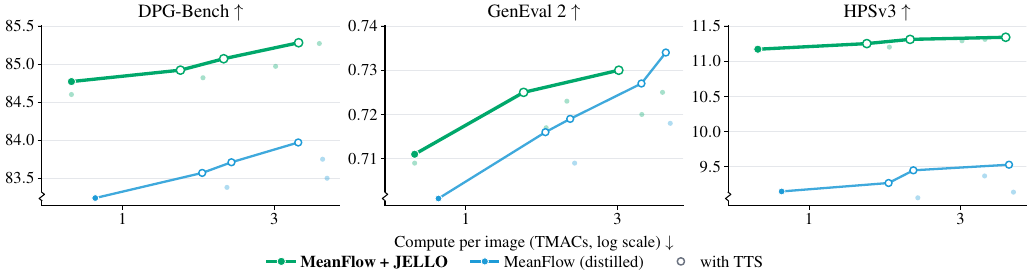}
  \caption{\textbf{\method{} on a distilled model.}
    MeanFlow is the distilled 4-step version of MiniT2I.
    Filled dots are single samples; hollow dots add TTS (Best-of-$N$, PSP or GLASS\,+\,FKS with two or four candidates).
    Each line is a family's Pareto front.}
  \label{fig:pareto-meanflow}
\end{figure*}

\Crefrange{fig:pareto-base}{fig:pareto-meanflow} split \cref{fig:backbones} into its families and add GenEval\,2.
\Cref{fig:pareto-base} compares single-sample methods, including the adapters-only and EAM\,+\,learned-loops controls.
\Cref{fig:pareto-tts} groups every TTS row by the model it samples from.
\Cref{fig:pareto-meanflow} applies \method{} to MeanFlow, the distilled 4-step version of MiniT2I.

\makeatletter{\renewcommand{\dblfloatpagefraction}{0.01}\@dblfloatplacement\clearpage}\makeatother
\onecolumn
\subsection{\texorpdfstring{Additional step counts}{Additional step counts}}
\label{sec:supp:steps}
\Cref{tab:supp:steps} lists the rows left out of the main tables: EAM at its training step count on Scale-RAE, RAEv2 ($T{=}10$) and PixelUMM ($T{=}20$), and PixelUMM at further step counts without loops and with EAM, including EAM at $T{=}32$, which matches the block calls of standalone \method{} (1152 vs.\ 1124).
It also lists step-matched no-loop baselines ($T{=}11$ on Scale-RAE, $T{=}8$ on RAEv2 and $T{=}20$ on MiniT2I), and MiniT2I without loops and with EAM at $T{=}21$.
More no-loop steps saturate: 40 steps (1440 block calls) score 85.39 on DPG, below 32 steps (85.50) and below \method{} (85.89 at 1124 block calls).

\bigskip
\noindent\begin{minipage}{\textwidth}
\centering
\footnotesize
\setlength{\tabcolsep}{4pt}
\captionsetup{hypcap=false}
\captionof{table}[Additional step counts]{\textbf{Additional step counts}, as in Tabs.~\ref{tab:scale-rae-main} and~\ref{tab:pixel-main}, which keep the block-matched baselines and each baseline's own step count; here, EAM at its training step count on Scale-RAE and RAEv2, and PixelUMM without loops and with EAM at more step counts (including its training step count, $T{=}20$; EAM at $T{=}32$ matches the block calls of standalone \method{}, 1152 vs.\ 1124)%
, as well as step-matched no-loop baselines ($T{=}11$ on Scale-RAE, $T{=}8$ on RAEv2, $T{=}20$ on MiniT2I) and MiniT2I without loops and with EAM at $T{=}21$. $^\ast$Repeated from the main tables for comparison. Best and second-best score of each backbone are \textbf{bolded} and \underline{underlined}. All rows are also points in Figs.~\ref{fig:teaser-results} and~\ref{fig:backbones}.}
\label{tab:supp:steps}
\begin{tabular}{lllrrcccccc}
\toprule
 & & & & & & & & & \multicolumn{2}{c}{GenEval\,2 $\uparrow$} \\
\cmidrule(lr){10-11}
 & Training & Method & Block calls $\downarrow$ & TMACs $\downarrow$ & DPG $\uparrow$ & ImageReward $\uparrow$ & HPSv3 $\uparrow$ & PickScore $\uparrow$ & AM & GM \\
\midrule
\stripe\nostripe & \nostripe\multirow{-1}{*}{None} & No loop, $T{=}11$ & 352 & 6.93 & 76.60 & 0.371 & 6.19 & 20.59 & 0.537 & \textbf{0.142} \\
\cmidrule(lr){2-11}
\stripe\nostripe & \nostripe & EAM, $T{=}24$ & 768 & 15.1 & \underline{76.84} & \underline{1.042} & \underline{10.14} & \underline{21.06} & \underline{0.548} & \underline{0.127} \\
\nostripe\multirow{-3}{*}{\scriptsize\shortstack{Scale-RAE\\DiT-2.4B}} & \nostripe\multirow{-2}{*}{Curriculum} & \textbf{EAM\,+\,\method{}, $T{=}11$}\textsuperscript{$\ast$} & 473 & 9.31 & \textbf{81.12} & \textbf{1.216} & \textbf{11.61} & \textbf{21.48} & \textbf{0.579} & 0.119 \\
\midrule
\stripe\nostripe & \nostripe\multirow{-1}{*}{None} & No loop, $T{=}11$ & 352 & 27.5 & 80.49 & 0.502 & 7.09 & 20.90 & 0.575 & \textbf{0.157} \\
\cmidrule(lr){2-11}
\stripe\nostripe & \nostripe & EAM, $T{=}24$ & 768 & 60.0 & \underline{80.92} & \underline{1.088} & \underline{10.91} & \underline{21.40} & \underline{0.598} & \underline{0.146} \\
\nostripe\multirow{-3}{*}{\scriptsize\shortstack{Scale-RAE\\DiT-9.8B}} & \nostripe\multirow{-2}{*}{Curriculum} & \textbf{EAM\,+\,\method{}, $T{=}11$}\textsuperscript{$\ast$} & 449 & 35.1 & \textbf{82.45} & \textbf{1.211} & \textbf{11.79} & \textbf{21.74} & \textbf{0.618} & \textbf{0.157} \\
\midrule
\stripe\nostripe & \nostripe\multirow{-1}{*}{None} & No loop, $T{=}8$ & 240 & 2.33 & 72.25 & $-$0.257 & 2.35 & 19.68 & 0.388 & 0.078 \\
\cmidrule(lr){2-11}
\stripe\nostripe & \nostripe & EAM, $T{=}10$ & 300 & 2.91 & \underline{82.98} & \textbf{1.433} & \underline{10.68} & \underline{20.60} & \underline{0.553} & \underline{0.145} \\
\nostripe\multirow{-3}{*}{\scriptsize\shortstack{RAEv2\\SigLIP2-B}} & \nostripe\multirow{-2}{*}{Curriculum} & \textbf{EAM\,+\,\method{}, $T{=}8$}\textsuperscript{$\ast$} & 255 & 2.51 & \textbf{84.60} & \underline{1.395} & \textbf{11.13} & \textbf{20.81} & \textbf{0.575} & \textbf{0.152} \\
\midrule
\stripe\nostripe & \nostripe & No loop, $T{=}20$ & 340 & 8.07 & 82.25 & 0.757 & 8.39 & 21.01 & \underline{0.718} & 0.246 \\
\nostripe & \nostripe\multirow{-2}{*}{None} & No loop, $T{=}21$ & 357 & 8.47 & 82.12 & 0.760 & 8.40 & 21.01 & 0.712 & 0.238 \\
\cmidrule(lr){2-11}
\stripe\nostripe & \nostripe\multirow{-1}{*}{NoRA} & \textbf{\method{}, $T{=}20$}\textsuperscript{$\ast$} & 361 & 8.56 & 84.28 & 0.982 & \underline{10.59} & 21.13 & 0.710 & \underline{0.251} \\
\cmidrule(lr){2-11}
\stripe\nostripe & \nostripe & EAM, $T{=}21$ & 357 & 8.47 & \underline{84.33} & \underline{1.146} & 10.06 & \underline{21.21} & \textbf{0.721} & \textbf{0.253} \\
\nostripe\multirow{-5}{*}{\scriptsize\shortstack{MiniT2I\\B/16}} & \nostripe\multirow{-2}{*}{Curriculum} & \textbf{EAM\,+\,\method{}, $T{=}20$}\textsuperscript{$\ast$} & 345 & 8.19 & \textbf{84.73} & \textbf{1.162} & \textbf{10.63} & \textbf{21.33} & 0.717 & 0.242 \\
\midrule
\stripe\nostripe & \nostripe & No loop, $T{=}12$ & 432 & 178.3 & 83.96 & 0.381 & 6.96 & 20.54 & 0.661 & 0.220 \\
\nostripe & \nostripe & No loop, $T{=}16$ & 576 & 237.8 & 84.83 & 0.452 & 7.51 & 20.65 & 0.678 & 0.225 \\
\stripe\nostripe & \nostripe & No loop, $T{=}20$ & 720 & 297.2 & 84.99 & 0.499 & 7.79 & 20.72 & 0.676 & 0.228 \\
\nostripe & \nostripe & No loop, $T{=}24$ & 864 & 356.7 & 85.28 & 0.527 & 7.96 & 20.76 & 0.688 & \underline{0.237} \\
\stripe\nostripe & \nostripe\multirow{-5}{*}{None} & No loop, $T{=}40$ & 1440 & 594.5 & 85.39 & 0.582 & 8.44 & 20.84 & 0.695 & 0.235 \\
\cmidrule(lr){2-11}
\stripe\nostripe & \nostripe\multirow{-1}{*}{NoRA} & \textbf{\method{}, $T{=}28$}\textsuperscript{$\ast$} & 1124 & 464.0 & 85.89 & \underline{0.680} & \textbf{9.59} & \underline{21.01} & 0.703 & 0.236 \\
\cmidrule(lr){2-11}
\stripe\nostripe & \nostripe & EAM, $T{=}16$ & 576 & 237.8 & 85.51 & 0.497 & 7.46 & 20.48 & 0.685 & 0.221 \\
\nostripe & \nostripe & EAM, $T{=}20$ & 720 & 297.2 & 85.39 & 0.554 & 7.63 & 20.55 & 0.698 & 0.225 \\
\stripe\nostripe & \nostripe & EAM, $T{=}24$ & 864 & 356.7 & 85.82 & 0.587 & 7.80 & 20.59 & 0.703 & 0.227 \\
\nostripe & \nostripe & EAM, $T{=}28$ & 1008 & 416.1 & 85.73 & 0.605 & 7.82 & 20.61 & \textbf{0.709} & 0.236 \\
\stripe\nostripe & \nostripe & EAM, $T{=}32$ & 1152 & 475.6 & \underline{85.97} & 0.620 & 7.91 & 20.63 & \underline{0.706} & 0.229 \\
\nostripe\multirow{-12}{*}{\rotatebox{90}{\shortstack{PixelUMM\\(512\,px)}}} & \nostripe\multirow{-6}{*}{Curriculum} & \textbf{EAM\,+\,\method{}, $T{=}16$}\textsuperscript{$\ast$} & 637 & 263.0 & \textbf{86.38} & \textbf{0.756} & \underline{9.47} & \textbf{21.09} & 0.704 & \textbf{0.243} \\
\bottomrule
\end{tabular}
\end{minipage}

\clearpage
\subsection{Combination with TTS}
\label{sec:supp:tts}
\Cref{tab:tts-combo} holds the full results of \cref{sec:exp:tts}: each TTS sampler (Best-of-$N$, PSP and GLASS\,+\,FKS, with two and four particles; \cref{sec:supp:tts-setup}) runs on the pretrained no-loop backbone and on \method{}, with the same sampler, particle count and verifier.

\medskip
\noindent\ifdefined\ttsLab\else\newlength{\ttsLab}\newlength{\ttsNum}\fi
\definecolor{ttsHead}{gray}{0.80}  %

\begin{minipage}{\textwidth}
\centering
\footnotesize
\setlength{\tabcolsep}{2.5pt}
\renewcommand{\arraystretch}{0.96}
\settowidth{\ttsLab}{GLASS\,+\,FKS ($n{=}4$)}\addtolength{\ttsLab}{2\tabcolsep}
\setlength{\ttsNum}{\dimexpr(\textwidth-\ttsLab-28\tabcolsep-6\arrayrulewidth)/14\relax}
\captionof{table}{\textbf{Combination with TTS.} Each row runs one sampler; each metric gives the pretrained model without loops (left) and \method{} (right, loops and adapters in every particle), with the same sampler, particle count and verifier. The no-loop model runs at the smallest step count whose block calls reach those of \method{} (MeanFlow: its 4 distilled steps). The shaded line above each backbone gives both horizons and the block calls of one sample. ImageReward is the selection verifier on every backbone; the RAE backbones run with CFG off. On MeanFlow MiniT2I the no-loop DPG and GenEval\,2 cells come from another GPU. On PixelUMM and MeanFlow MiniT2I, the \method{} rows here ran on a different GPU generation than Tab.~\ref{tab:pixel-main}, which slightly changes their GenEval\,2 (and, on MeanFlow, DPG) scores at $n{=}1$. ImageReward, HPSv3 and PickScore are means over the 1,200-prompt HPDv3 subset of Tab.~\ref{tab:scale-rae-main}. Bold: the better value of each pair (both on a tie). TMACs count every particle and verifier call.}
\label{tab:tts-combo}
\rowcolors{1}{rowstripe}{}
\begin{tabular}{@{}>{\raggedright\arraybackslash}p{\dimexpr\ttsLab-\tabcolsep\relax}*{2}{>{\raggedleft\arraybackslash}p{\ttsNum}}|*{2}{>{\raggedleft\arraybackslash}p{\ttsNum}}|*{2}{>{\raggedleft\arraybackslash}p{\ttsNum}}|*{2}{>{\raggedleft\arraybackslash}p{\ttsNum}}|*{2}{>{\raggedleft\arraybackslash}p{\ttsNum}}|*{2}{>{\raggedleft\arraybackslash}p{\ttsNum}}|*{2}{>{\raggedleft\arraybackslash}p{\ttsNum}}@{}}
\hiderowcolors
\toprule
 & \multicolumn{2}{c|}{TMACs $\downarrow$} & \multicolumn{2}{c|}{DPG $\uparrow$} & \multicolumn{2}{c|}{ImageReward $\uparrow$} & \multicolumn{2}{c|}{HPSv3 $\uparrow$} & \multicolumn{2}{c|}{PickScore $\uparrow$} & \multicolumn{2}{c|}{GenEval\,2 AM $\uparrow$} & \multicolumn{2}{c}{GenEval\,2 GM $\uparrow$} \\
\cmidrule(lr){2-3}\cmidrule(lr){4-5}\cmidrule(lr){6-7}\cmidrule(lr){8-9}\cmidrule(lr){10-11}\cmidrule(lr){12-13}\cmidrule(lr){14-15}
TTS & \multicolumn{1}{c}{\scriptsize no loop} & \multicolumn{1}{c|}{\scriptsize ours} & \multicolumn{1}{c}{\scriptsize no loop} & \multicolumn{1}{c|}{\scriptsize ours} & \multicolumn{1}{c}{\scriptsize no loop} & \multicolumn{1}{c|}{\scriptsize ours} & \multicolumn{1}{c}{\scriptsize no loop} & \multicolumn{1}{c|}{\scriptsize ours} & \multicolumn{1}{c}{\scriptsize no loop} & \multicolumn{1}{c|}{\scriptsize ours} & \multicolumn{1}{c}{\scriptsize no loop} & \multicolumn{1}{c|}{\scriptsize ours} & \multicolumn{1}{c}{\scriptsize no loop} & \multicolumn{1}{c}{\scriptsize ours} \\
\midrule
\hiderowcolors
\rowcolor{ttsHead}\multicolumn{15}{@{}l}{\textbf{Scale-RAE DiT-2.4B}: no loop: $T{=}15$; 480 block calls\quad|\quad \method{}: $T{=}11$; 468 block calls} \\
\stripestart
None & 9.46 & 9.21 & 76.97 & \textbf{82.13} & 0.409 & \textbf{1.000} & 6.40 & \textbf{10.82} & 20.65 & \textbf{21.40} & 0.545 & \textbf{0.601} & 0.133 & \textbf{0.137} \\
Best-of-$N$ ($n{=}2$) & 19.2 & 18.7 & 79.18 & \textbf{82.93} & 0.711 & \textbf{1.187} & 7.03 & \textbf{11.03} & 20.79 & \textbf{21.49} & 0.570 & \textbf{0.627} & 0.149 & \textbf{0.172} \\
Best-of-$N$ ($n{=}4$) & 38.4 & 37.4 & 80.12 & \textbf{83.47} & 0.912 & \textbf{1.312} & 7.49 & \textbf{11.23} & 20.91 & \textbf{21.56} & 0.598 & \textbf{0.654} & 0.168 & \textbf{0.204} \\
PSP ($n{=}2$) & 20.1 & 21.5 & 79.43 & \textbf{83.12} & 0.795 & \textbf{1.234} & 7.50 & \textbf{11.24} & 20.88 & \textbf{21.51} & 0.592 & \textbf{0.639} & 0.166 & \textbf{0.184} \\
PSP ($n{=}4$) & 40.2 & 43.0 & 80.77 & \textbf{83.44} & 0.999 & \textbf{1.362} & 7.89 & \textbf{11.41} & 21.00 & \textbf{21.58} & 0.612 & \textbf{0.660} & 0.179 & \textbf{0.208} \\
GLASS\,+\,FKS ($n{=}2$) & 20.2 & 19.7 & 78.67 & \textbf{82.44} & 0.844 & \textbf{1.258} & 7.65 & \textbf{11.46} & 21.01 & \textbf{21.61} & 0.587 & \textbf{0.632} & 0.160 & \textbf{0.170} \\
GLASS\,+\,FKS ($n{=}4$) & 40.6 & 39.6 & 80.69 & \textbf{83.41} & 1.070 & \textbf{1.403} & 8.09 & \textbf{11.60} & 21.11 & \textbf{21.69} & 0.618 & \textbf{0.654} & 0.188 & \textbf{0.192} \\
\midrule
\hiderowcolors
\rowcolor{ttsHead}\multicolumn{15}{@{}l}{\textbf{Scale-RAE DiT-9.8B}: no loop: $T{=}15$; 480 block calls\quad|\quad \method{}: $T{=}11$; 452 block calls} \\
\stripestart
None & 37.5 & 35.3 & 80.81 & \textbf{83.85} & 0.546 & \textbf{0.990} & 7.44 & \textbf{10.87} & 21.00 & \textbf{21.50} & 0.584 & \textbf{0.630} & 0.156 & \textbf{0.169} \\
Best-of-$N$ ($n{=}2$) & 75.3 & 70.9 & 82.12 & \textbf{84.44} & 0.823 & \textbf{1.187} & 8.08 & \textbf{11.12} & 21.16 & \textbf{21.61} & 0.624 & \textbf{0.657} & 0.182 & \textbf{0.190} \\
Best-of-$N$ ($n{=}4$) & 150.6 & 141.8 & 82.51 & \textbf{84.98} & 1.011 & \textbf{1.319} & 8.53 & \textbf{11.38} & 21.27 & \textbf{21.69} & 0.650 & \textbf{0.675} & 0.200 & \textbf{0.212} \\
PSP ($n{=}2$) & 76.2 & 80.1 & 82.42 & \textbf{84.45} & 0.915 & \textbf{1.246} & 8.48 & \textbf{11.34} & 21.24 & \textbf{21.66} & 0.642 & \textbf{0.671} & 0.191 & \textbf{0.212} \\
PSP ($n{=}4$) & 152.5 & 160.3 & 83.09 & \textbf{85.04} & 1.087 & \textbf{1.369} & 8.85 & \textbf{11.54} & 21.33 & \textbf{21.74} & 0.661 & \textbf{0.688} & 0.202 & \textbf{0.228} \\
GLASS\,+\,FKS ($n{=}2$) & 76.4 & 71.9 & 81.69 & \textbf{84.21} & 0.926 & \textbf{1.250} & 8.59 & \textbf{11.52} & 21.36 & \textbf{21.73} & 0.644 & \textbf{0.657} & \textbf{0.191} & \textbf{0.191} \\
GLASS\,+\,FKS ($n{=}4$) & 152.9 & 144.0 & 82.65 & \textbf{85.06} & 1.140 & \textbf{1.401} & 9.02 & \textbf{11.65} & 21.48 & \textbf{21.81} & \textbf{0.666} & \textbf{0.666} & \textbf{0.219} & 0.194 \\
\midrule
\hiderowcolors
\rowcolor{ttsHead}\multicolumn{15}{@{}l}{\textbf{RAEv2 SigLIP2-B}: no loop: $T{=}10$; 300 block calls\quad|\quad \method{}: $T{=}8$; 291 block calls} \\
\stripestart
None & 2.91 & 2.82 & 72.42 & \textbf{80.69} & $-$0.246 & \textbf{0.984} & 2.54 & \textbf{10.97} & 19.68 & \textbf{20.91} & 0.388 & \textbf{0.521} & 0.077 & \textbf{0.104} \\
Best-of-$N$ ($n{=}2$) & 6.07 & 5.89 & 74.40 & \textbf{81.48} & 0.078 & \textbf{1.165} & 3.46 & \textbf{11.18} & 19.84 & \textbf{21.00} & 0.442 & \textbf{0.548} & 0.104 & \textbf{0.116} \\
Best-of-$N$ ($n{=}4$) & 12.2 & 11.9 & 76.22 & \textbf{81.91} & 0.368 & \textbf{1.305} & 4.20 & \textbf{11.29} & 19.98 & \textbf{21.05} & 0.480 & \textbf{0.567} & 0.127 & \textbf{0.129} \\
PSP ($n{=}2$) & 6.97 & 7.31 & 74.41 & \textbf{81.04} & 0.105 & \textbf{1.166} & 3.82 & \textbf{11.26} & 19.89 & \textbf{20.99} & 0.424 & \textbf{0.536} & 0.100 & \textbf{0.101} \\
PSP ($n{=}4$) & 14.0 & 14.7 & 76.08 & \textbf{81.88} & 0.403 & \textbf{1.296} & 4.53 & \textbf{11.35} & 20.04 & \textbf{21.06} & 0.464 & \textbf{0.568} & 0.113 & \textbf{0.125} \\
GLASS\,+\,FKS ($n{=}2$) & 7.15 & 6.97 & 74.27 & \textbf{81.09} & 0.149 & \textbf{1.190} & 3.56 & \textbf{11.42} & 19.91 & \textbf{21.00} & 0.429 & \textbf{0.535} & \textbf{0.096} & \textbf{0.096} \\
GLASS\,+\,FKS ($n{=}4$) & 14.4 & 14.0 & 76.17 & \textbf{81.75} & 0.532 & \textbf{1.349} & 4.59 & \textbf{11.55} & 20.11 & \textbf{21.08} & 0.482 & \textbf{0.552} & \textbf{0.129} & 0.094 \\
\midrule
\hiderowcolors
\rowcolor{ttsHead}\multicolumn{15}{@{}l}{\textbf{MiniT2I B/16}: no loop: $T{=}22$; 374 block calls\quad|\quad \method{}: $T{=}20$; 361 block calls} \\
\stripestart
None & 8.88 & 8.56 & 82.21 & \textbf{84.28} & 0.764 & \textbf{0.982} & 8.45 & \textbf{10.59} & 21.02 & \textbf{21.13} & \textbf{0.716} & 0.710 & 0.246 & \textbf{0.251} \\
Best-of-$N$ ($n{=}2$) & 17.89 & 17.25 & 82.61 & \textbf{84.66} & 0.905 & \textbf{1.101} & 8.52 & \textbf{10.66} & 21.07 & \textbf{21.18} & \textbf{0.726} & 0.725 & 0.259 & \textbf{0.283} \\
Best-of-$N$ ($n{=}4$) & 35.79 & 34.51 & 82.74 & \textbf{84.81} & 0.998 & \textbf{1.189} & 8.64 & \textbf{10.71} & 21.10 & \textbf{21.22} & \textbf{0.740} & 0.731 & 0.274 & \textbf{0.293} \\
PSP ($n{=}2$) & 18.24 & 18.25 & 82.86 & \textbf{84.49} & 0.932 & \textbf{1.134} & 8.65 & \textbf{10.73} & 21.09 & \textbf{21.19} & \textbf{0.733} & 0.732 & 0.266 & \textbf{0.287} \\
PSP ($n{=}4$) & 36.48 & 36.49 & 82.86 & \textbf{84.76} & 1.037 & \textbf{1.226} & 8.73 & \textbf{10.82} & 21.15 & \textbf{21.25} & \textbf{0.743} & 0.739 & 0.284 & \textbf{0.291} \\
GLASS\,+\,FKS ($n{=}2$) & 18.31 & 17.67 & 82.41 & \textbf{83.87} & 0.913 & \textbf{1.120} & 8.49 & \textbf{10.37} & 21.05 & \textbf{21.18} & \textbf{0.731} & 0.724 & 0.258 & \textbf{0.264} \\
GLASS\,+\,FKS ($n{=}4$) & 36.62 & 35.33 & 82.52 & \textbf{84.10} & 1.039 & \textbf{1.232} & 8.62 & \textbf{10.45} & 21.07 & \textbf{21.22} & \textbf{0.742} & 0.730 & \textbf{0.285} & 0.276 \\
\midrule
\hiderowcolors
\rowcolor{ttsHead}\multicolumn{15}{@{}l}{\textbf{MiniT2I MeanFlow}: no loop: 4 steps; 68 block calls\quad|\quad \method{}: $T{=}3$; 57 block calls} \\
\stripestart
None & 0.82 & 0.69 & 83.24 & \textbf{84.77} & 0.787 & \textbf{1.030} & 9.15 & \textbf{11.17} & 21.05 & \textbf{21.25} & 0.701 & \textbf{0.711} & 0.226 & \textbf{0.253} \\
Best-of-$N$ ($n{=}2$) & 1.78 & 1.52 & 83.57 & \textbf{84.92} & 0.946 & \textbf{1.128} & 9.27 & \textbf{11.25} & 21.13 & \textbf{21.29} & 0.716 & \textbf{0.725} & 0.242 & \textbf{0.269} \\
Best-of-$N$ ($n{=}4$) & 3.57 & 3.03 & 83.97 & \textbf{84.97} & 1.051 & \textbf{1.201} & 9.37 & \textbf{11.29} & 21.16 & \textbf{21.31} & 0.727 & \textbf{0.730} & 0.267 & \textbf{0.285} \\
PSP ($n{=}2$) & 2.13 & 2.08 & 83.38 & \textbf{85.07} & 0.951 & \textbf{1.119} & 9.45 & \textbf{11.31} & 21.15 & \textbf{21.30} & 0.719 & \textbf{0.723} & 0.259 & \textbf{0.270} \\
PSP ($n{=}4$) & 4.26 & 4.16 & 83.75 & \textbf{85.27} & 1.079 & \textbf{1.204} & 9.53 & \textbf{11.34} & 21.20 & \textbf{21.33} & \textbf{0.734} & 0.725 & 0.275 & \textbf{0.283} \\
GLASS\,+\,FKS ($n{=}2$) & 2.20 & 1.79 & 83.71 & \textbf{84.82} & 0.926 & \textbf{1.122} & 9.06 & \textbf{11.20} & 21.01 & \textbf{21.25} & 0.709 & \textbf{0.717} & 0.244 & \textbf{0.265} \\
GLASS\,+\,FKS ($n{=}4$) & 4.40 & 3.58 & 83.50 & \textbf{85.28} & 1.063 & \textbf{1.214} & 9.14 & \textbf{11.31} & 21.04 & \textbf{21.28} & 0.718 & \textbf{0.720} & \textbf{0.268} & \textbf{0.268} \\
\midrule
\hiderowcolors
\rowcolor{ttsHead}\multicolumn{15}{@{}l}{\textbf{PixelUMM (512\,px)}: no loop: $T{=}32$; 1152 block calls\quad|\quad \method{}: $T{=}28$; 1124 block calls} \\
\stripestart
None & 475.6 & 464.0 & 85.40 & \textbf{85.89} & 0.571 & \textbf{0.680} & 8.30 & \textbf{9.59} & 20.84 & \textbf{21.01} & 0.689 & \textbf{0.709} & 0.234 & \textbf{0.255} \\
Best-of-$N$ ($n{=}2$) & 951.3 & 928.1 & 85.75 & \textbf{86.34} & 0.785 & \textbf{0.886} & 8.57 & \textbf{9.85} & 20.94 & \textbf{21.12} & 0.715 & \textbf{0.733} & 0.255 & \textbf{0.268} \\
Best-of-$N$ ($n{=}4$) & 1902.6 & 1856.3 & 86.18 & \textbf{86.63} & 0.936 & \textbf{1.015} & 8.71 & \textbf{10.00} & 21.00 & \textbf{21.17} & 0.727 & \textbf{0.746} & 0.262 & \textbf{0.289} \\
PSP ($n{=}2$) & 951.6 & 983.4 & 85.93 & \textbf{86.59} & 0.835 & \textbf{0.936} & 8.74 & \textbf{9.97} & 20.97 & \textbf{21.16} & 0.722 & \textbf{0.730} & 0.254 & \textbf{0.260} \\
PSP ($n{=}4$) & 1903.3 & 1966.7 & 86.22 & \textbf{86.85} & 1.000 & \textbf{1.080} & 8.97 & \textbf{10.17} & 21.06 & \textbf{21.22} & 0.732 & \textbf{0.740} & 0.273 & \textbf{0.287} \\
GLASS\,+\,FKS ($n{=}2$) & 951.7 & 928.5 & 85.40 & \textbf{86.51} & 0.825 & \textbf{0.914} & 8.45 & \textbf{9.52} & 20.91 & \textbf{21.14} & 0.713 & \textbf{0.729} & 0.248 & \textbf{0.272} \\
GLASS\,+\,FKS ($n{=}4$) & 1903.4 & 1857.1 & 86.14 & \textbf{86.84} & 1.008 & \textbf{1.097} & 8.72 & \textbf{9.71} & 21.01 & \textbf{21.22} & 0.732 & \textbf{0.735} & \textbf{0.279} & 0.273 \\
\bottomrule
\end{tabular}
\end{minipage}

\clearpage
\subsection{\texorpdfstring{TTS on EAM and EAM\,+\,\method{}}{TTS on EAM and EAM + JELLO}}
\label{sec:supp:eam-tts}
\Cref{tab:tts-combo-eam} runs Best-of-$N$, PSP and GLASS\,+\,FKS with two and four particles on the EAM checkpoint and on EAM\,+\,\method{}, the curriculum that searches loops and adapters starting from EAM.
In all 30 sampler-backbone pairs EAM\,+\,\method{} scores higher on DPG, HPSv3 and PickScore, and it uses less compute in 24 of them (PSP uses 5--9\% more TMACs than EAM at $T{=}15$ on Scale-RAE and 2\% more than EAM at $T{=}18$ on PixelUMM).
EAM matches or exceeds it on ImageReward, its training reward and the verifier, in 9 of the 30 pairs.
These rows are included in the fronts of Figs.~\ref{fig:backbones} and~\ref{fig:pareto-tts}.

\bigskip
\noindent\ifdefined\ttsLab\else\newlength{\ttsLab}\newlength{\ttsNum}\fi
\definecolor{ttsHead}{gray}{0.80}  %

\begin{minipage}{\textwidth}
\centering
\footnotesize
\setlength{\tabcolsep}{2.5pt}
\renewcommand{\arraystretch}{0.96}
\settowidth{\ttsLab}{GLASS\,+\,FKS ($n{=}4$)}\addtolength{\ttsLab}{2\tabcolsep}
\setlength{\ttsNum}{\dimexpr(\textwidth-\ttsLab-28\tabcolsep-6\arrayrulewidth)/14\relax}
\captionof{table}{\textbf{EAM and EAM\,+\,\method{} with TTS}, in the layout of Tab.~\ref{tab:tts-combo}. Each metric gives the EAM checkpoint (left) and EAM\,+\,\method{} (right; \method{} searched from the EAM adapters). EAM runs at the smallest step count whose block calls reach those of EAM\,+\,\method{} ($T{=}15$ on Scale-RAE, $T{=}9$ on RAEv2, $T{=}18$ on PixelUMM; MiniT2I keeps its training $T{=}21$, 357 block calls, so its $n{=}1$ row is not the $T{=}22$ row of Tab.~\ref{tab:pixel-main}). The other $n{=}1$ rows are in Tabs.~\ref{tab:scale-rae-main} and~\ref{tab:pixel-main}; ImageReward is also the verifier and EAM's training reward. ImageReward, HPSv3 and PickScore are means over the 1,200-prompt HPDv3 subset of Tab.~\ref{tab:scale-rae-main}. Bold: the better value of each pair (both on a tie). TMACs count every particle and verifier call.}
\label{tab:tts-combo-eam}
\rowcolors{1}{rowstripe}{}
\begin{tabular}{@{}>{\raggedright\arraybackslash}p{\dimexpr\ttsLab-\tabcolsep\relax}*{2}{>{\raggedleft\arraybackslash}p{\ttsNum}}|*{2}{>{\raggedleft\arraybackslash}p{\ttsNum}}|*{2}{>{\raggedleft\arraybackslash}p{\ttsNum}}|*{2}{>{\raggedleft\arraybackslash}p{\ttsNum}}|*{2}{>{\raggedleft\arraybackslash}p{\ttsNum}}|*{2}{>{\raggedleft\arraybackslash}p{\ttsNum}}|*{2}{>{\raggedleft\arraybackslash}p{\ttsNum}}@{}}
\hiderowcolors
\toprule
 & \multicolumn{2}{c|}{TMACs $\downarrow$} & \multicolumn{2}{c|}{DPG $\uparrow$} & \multicolumn{2}{c|}{ImageReward $\uparrow$} & \multicolumn{2}{c|}{HPSv3 $\uparrow$} & \multicolumn{2}{c|}{PickScore $\uparrow$} & \multicolumn{2}{c|}{GenEval\,2 AM $\uparrow$} & \multicolumn{2}{c}{GenEval\,2 GM $\uparrow$} \\
\cmidrule(lr){2-3}\cmidrule(lr){4-5}\cmidrule(lr){6-7}\cmidrule(lr){8-9}\cmidrule(lr){10-11}\cmidrule(lr){12-13}\cmidrule(lr){14-15}
TTS & \multicolumn{1}{c}{\scriptsize EAM} & \multicolumn{1}{c|}{\scriptsize ours} & \multicolumn{1}{c}{\scriptsize EAM} & \multicolumn{1}{c|}{\scriptsize ours} & \multicolumn{1}{c}{\scriptsize EAM} & \multicolumn{1}{c|}{\scriptsize ours} & \multicolumn{1}{c}{\scriptsize EAM} & \multicolumn{1}{c|}{\scriptsize ours} & \multicolumn{1}{c}{\scriptsize EAM} & \multicolumn{1}{c|}{\scriptsize ours} & \multicolumn{1}{c}{\scriptsize EAM} & \multicolumn{1}{c|}{\scriptsize ours} & \multicolumn{1}{c}{\scriptsize EAM} & \multicolumn{1}{c}{\scriptsize ours} \\
\midrule
\hiderowcolors
\rowcolor{ttsHead}\multicolumn{15}{@{}l}{\textbf{Scale-RAE DiT-2.4B}: EAM: $T{=}15$; 480 block calls\quad|\quad EAM\,+\,\method{}: $T{=}11$; 473 block calls} \\
\stripestart
Best-of-$N$ ($n{=}2$) & 19.2 & 18.9 & 78.39 & \textbf{81.69} & 1.252 & \textbf{1.379} & 10.25 & \textbf{11.74} & 21.14 & \textbf{21.56} & 0.574 & \textbf{0.601} & \textbf{0.150} & 0.136 \\
Best-of-$N$ ($n{=}4$) & 38.4 & 37.8 & 78.79 & \textbf{82.09} & 1.395 & \textbf{1.486} & 10.46 & \textbf{11.85} & 21.22 & \textbf{21.63} & 0.595 & \textbf{0.623} & \textbf{0.164} & 0.158 \\
PSP ($n{=}2$) & 20.1 & 21.8 & 78.36 & \textbf{82.01} & 1.290 & \textbf{1.421} & 10.51 & \textbf{11.89} & 21.20 & \textbf{21.61} & 0.579 & \textbf{0.615} & 0.151 & \textbf{0.152} \\
PSP ($n{=}4$) & 40.2 & 43.7 & 79.56 & \textbf{82.40} & 1.424 & \textbf{1.519} & 10.68 & \textbf{11.93} & 21.27 & \textbf{21.64} & 0.602 & \textbf{0.626} & \textbf{0.175} & 0.161 \\
GLASS\,+\,FKS ($n{=}2$) & 20.2 & 19.9 & 77.62 & \textbf{81.46} & 1.327 & \textbf{1.422} & 10.64 & \textbf{12.01} & 21.29 & \textbf{21.65} & 0.574 & \textbf{0.601} & \textbf{0.139} & 0.130 \\
GLASS\,+\,FKS ($n{=}4$) & 40.6 & 40.0 & 79.11 & \textbf{82.38} & 1.476 & \textbf{1.536} & 10.90 & \textbf{12.12} & 21.36 & \textbf{21.70} & 0.595 & \textbf{0.621} & \textbf{0.159} & 0.146 \\
\midrule
\hiderowcolors
\rowcolor{ttsHead}\multicolumn{15}{@{}l}{\textbf{Scale-RAE DiT-9.8B}: EAM: $T{=}15$; 480 block calls\quad|\quad EAM\,+\,\method{}: $T{=}11$; 449 block calls} \\
\stripestart
Best-of-$N$ ($n{=}2$) & 75.3 & 70.5 & 81.83 & \textbf{83.17} & 1.256 & \textbf{1.360} & 11.05 & \textbf{11.98} & 21.48 & \textbf{21.83} & 0.630 & \textbf{0.645} & 0.174 & \textbf{0.181} \\
Best-of-$N$ ($n{=}4$) & 150.6 & 141.0 & 82.29 & \textbf{83.69} & 1.391 & \textbf{1.464} & 11.26 & \textbf{12.05} & 21.54 & \textbf{21.86} & 0.649 & \textbf{0.663} & 0.185 & \textbf{0.203} \\
PSP ($n{=}2$) & 76.2 & 79.9 & 82.05 & \textbf{83.05} & 1.318 & \textbf{1.405} & 11.32 & \textbf{12.11} & 21.56 & \textbf{21.86} & 0.637 & \textbf{0.660} & 0.183 & \textbf{0.204} \\
PSP ($n{=}4$) & 152.5 & 160.0 & 82.69 & \textbf{83.57} & 1.434 & \textbf{1.499} & 11.46 & \textbf{12.21} & 21.61 & \textbf{21.92} & 0.661 & \textbf{0.676} & 0.205 & \textbf{0.217} \\
GLASS\,+\,FKS ($n{=}2$) & 76.4 & 71.6 & 81.49 & \textbf{82.43} & 1.333 & \textbf{1.403} & 11.46 & \textbf{12.13} & 21.62 & \textbf{21.89} & 0.633 & \textbf{0.654} & 0.174 & \textbf{0.197} \\
GLASS\,+\,FKS ($n{=}4$) & 152.9 & 143.3 & 82.18 & \textbf{83.07} & 1.480 & \textbf{1.519} & 11.62 & \textbf{12.29} & 21.72 & \textbf{21.97} & 0.649 & \textbf{0.667} & 0.189 & \textbf{0.207} \\
\midrule
\hiderowcolors
\rowcolor{ttsHead}\multicolumn{15}{@{}l}{\textbf{RAEv2 SigLIP2-B}: EAM: $T{=}9$; 270 block calls\quad|\quad EAM\,+\,\method{}: $T{=}8$; 255 block calls} \\
\stripestart
Best-of-$N$ ($n{=}2$) & 5.49 & 5.27 & 83.42 & \textbf{84.87} & \textbf{1.524} & 1.500 & 10.82 & \textbf{11.28} & 20.64 & \textbf{20.87} & 0.575 & \textbf{0.595} & 0.166 & \textbf{0.172} \\
Best-of-$N$ ($n{=}4$) & 11.1 & 10.6 & 83.55 & \textbf{85.19} & \textbf{1.597} & 1.566 & 10.86 & \textbf{11.36} & 20.66 & \textbf{20.89} & 0.585 & \textbf{0.609} & 0.180 & \textbf{0.181} \\
PSP ($n{=}2$) & 6.39 & 6.31 & 82.78 & \textbf{84.55} & \textbf{1.514} & 1.479 & 10.91 & \textbf{11.35} & 20.68 & \textbf{20.89} & 0.566 & \textbf{0.592} & \textbf{0.158} & \textbf{0.158} \\
PSP ($n{=}4$) & 12.9 & 12.7 & 83.29 & \textbf{85.00} & \textbf{1.591} & 1.560 & 11.00 & \textbf{11.40} & 20.69 & \textbf{20.90} & 0.586 & \textbf{0.606} & \textbf{0.179} & 0.169 \\
GLASS\,+\,FKS ($n{=}2$) & 6.57 & 6.35 & 82.77 & \textbf{84.67} & \textbf{1.547} & 1.518 & 10.88 & \textbf{11.33} & 20.62 & \textbf{20.84} & 0.560 & \textbf{0.580} & \textbf{0.148} & 0.138 \\
GLASS\,+\,FKS ($n{=}4$) & 13.2 & 12.8 & 83.22 & \textbf{84.76} & \textbf{1.627} & 1.598 & 10.98 & \textbf{11.42} & 20.66 & \textbf{20.86} & 0.578 & \textbf{0.594} & \textbf{0.163} & 0.151 \\
\midrule
\hiderowcolors
\rowcolor{ttsHead}\multicolumn{15}{@{}l}{\textbf{MiniT2I B/16}: EAM: $T{=}21$; 357 block calls\quad|\quad EAM\,+\,\method{}: $T{=}20$; 345 block calls} \\
\stripestart
Best-of-$N$ ($n{=}2$) & 17.09 & 16.51 & 84.53 & \textbf{84.77} & 1.241 & \textbf{1.246} & 10.14 & \textbf{10.70} & 21.25 & \textbf{21.35} & \textbf{0.734} & 0.728 & \textbf{0.274} & 0.262 \\
Best-of-$N$ ($n{=}4$) & 34.17 & 33.02 & 84.80 & \textbf{85.16} & 1.315 & \textbf{1.319} & 10.19 & \textbf{10.74} & 21.28 & \textbf{21.38} & \textbf{0.742} & 0.739 & \textbf{0.297} & 0.278 \\
PSP ($n{=}2$) & 17.43 & 16.88 & 84.68 & \textbf{84.93} & \textbf{1.274} & 1.271 & 10.24 & \textbf{10.78} & 21.28 & \textbf{21.38} & \textbf{0.739} & 0.736 & 0.278 & \textbf{0.282} \\
PSP ($n{=}4$) & 34.86 & 33.76 & 84.64 & \textbf{85.16} & \textbf{1.349} & 1.339 & 10.27 & \textbf{10.81} & 21.31 & \textbf{21.41} & \textbf{0.743} & 0.734 & \textbf{0.286} & 0.278 \\
GLASS\,+\,FKS ($n{=}2$) & 17.50 & 16.93 & 84.61 & \textbf{84.79} & 1.255 & \textbf{1.264} & 10.31 & \textbf{10.76} & 21.27 & \textbf{21.38} & 0.727 & \textbf{0.729} & 0.243 & \textbf{0.260} \\
GLASS\,+\,FKS ($n{=}4$) & 35.00 & 33.85 & 84.48 & \textbf{84.64} & \textbf{1.359} & 1.349 & 10.41 & \textbf{10.86} & 21.32 & \textbf{21.40} & \textbf{0.734} & 0.733 & 0.265 & \textbf{0.269} \\
\midrule
\hiderowcolors
\rowcolor{ttsHead}\multicolumn{15}{@{}l}{\textbf{PixelUMM (512\,px)}: EAM: $T{=}18$; 648 block calls\quad|\quad EAM\,+\,\method{}: $T{=}16$; 637 block calls} \\
\stripestart
Best-of-$N$ ($n{=}2$) & 535.2 & 526.0 & 85.86 & \textbf{86.68} & 0.750 & \textbf{0.948} & 7.88 & \textbf{9.72} & 20.64 & \textbf{21.20} & 0.716 & \textbf{0.725} & 0.254 & \textbf{0.265} \\
Best-of-$N$ ($n{=}4$) & 1070.3 & 1052.1 & 86.36 & \textbf{86.92} & 0.893 & \textbf{1.085} & 8.04 & \textbf{9.88} & 20.68 & \textbf{21.26} & 0.722 & \textbf{0.735} & 0.269 & \textbf{0.276} \\
PSP ($n{=}2$) & 535.5 & 547.0 & 85.87 & \textbf{86.67} & 0.770 & \textbf{0.994} & 8.01 & \textbf{9.84} & 20.68 & \textbf{21.24} & 0.720 & \textbf{0.730} & 0.264 & \textbf{0.269} \\
PSP ($n{=}4$) & 1071.0 & 1094.1 & 86.13 & \textbf{87.30} & 0.921 & \textbf{1.124} & 8.17 & \textbf{9.94} & 20.75 & \textbf{21.32} & 0.729 & \textbf{0.738} & 0.275 & \textbf{0.292} \\
GLASS\,+\,FKS ($n{=}2$) & 535.6 & 526.5 & 85.52 & \textbf{86.58} & 0.769 & \textbf{0.960} & 7.58 & \textbf{9.43} & 20.54 & \textbf{21.13} & 0.715 & \textbf{0.726} & 0.255 & \textbf{0.287} \\
GLASS\,+\,FKS ($n{=}4$) & 1071.2 & 1052.9 & 85.84 & \textbf{87.02} & 0.956 & \textbf{1.119} & 7.87 & \textbf{9.62} & 20.66 & \textbf{21.23} & 0.725 & \textbf{0.740} & 0.262 & \textbf{0.285} \\
\bottomrule
\end{tabular}
\end{minipage}

\clearpage
\subsection{Higher-budget RAEv2 TTS}
\label{sec:supp:raev2-tts-budget}
\noindent\begin{minipage}[t]{\dimexpr(\textwidth-\columnsep)/2\relax}
\vspace{0pt}
With a longer horizon ($T{=}17$) and four particles, 2040 block calls (7$\times$ the 291 of \method{}), no-loop TTS on RAEv2 still trails \method{} at $T{=}8$ without TTS (Tab.~\ref{tab:tts-combo}) on DPG, ImageReward, HPSv3, PickScore, GenEval\,2 AM and GenEval (Tab.~\ref{tab:raev2-tts-budget}; GenEval in Tab.~\ref{tab:geneval1-raev2-siglip2-b}); only its GenEval\,2 GM is higher (0.120--0.125 against 0.104).
\end{minipage}\hfill
\begin{minipage}[t]{\dimexpr(\textwidth-\columnsep)/2\relax}
\vspace{0pt}%
\captionsetup{skip=3pt}
\providecommand{\fittab}[3]{%
  \sbox0{\setlength{\tabcolsep}{0pt}\rowcolors{1}{rowstripe}{}\begin{tabular}{#2}#3\end{tabular}}%
  \ifdim\wd0>\columnwidth\PackageWarning{fittab}{Table wider than the column by \the\dimexpr\wd0-\columnwidth\relax}\fi
  \setlength{\tabcolsep}{\dimexpr(\columnwidth-\wd0)/\numexpr2*#1\relax\relax}%
  \ifdim\tabcolsep<2pt\PackageWarning{fittab}{Column padding only \the\tabcolsep}\fi%
  \rowcolors{1}{rowstripe}{}\begin{tabular}{#2}#3\end{tabular}}

\begingroup
\centering
\scriptsize%
\captionsetup{hypcap=false}%
\captionof{table}{\textbf{Higher-budget TTS baselines on RAEv2} (no reward training, no loops, $T{=}17$, four particles, ImageReward verifier; 2040 block calls each). These use a longer horizon than the matched $T{=}8$ comparisons in Tab.~\ref{tab:tts-combo}. Metrics follow Tab.~\ref{tab:scale-rae-main}; TMACs include the verifier. Best and second-best per column are \textbf{bolded} and \underline{underlined}.}
\label{tab:raev2-tts-budget}
\fittab{8}{lrrrrrrr}{%
\hiderowcolors
\toprule
 & & & & & & \multicolumn{2}{c}{GenEval\,2 $\uparrow$} \\
\cmidrule(l){7-8}
TTS & TMACs $\downarrow$ & DPG $\uparrow$ & \shortstack{Image-\\Reward $\uparrow$} & HPSv3 $\uparrow$ & \shortstack{Pick-\\Score $\uparrow$} & AM & GM \\
\midrule
\stripestart
Best-of-$N$ & 20.4 & 76.56 & 0.374 & 4.44 & 19.96 & 0.488 & \underline{0.124} \\
PSP & 22.2 & \textbf{76.82} & \underline{0.480} & \textbf{5.08} & \underline{20.04} & \textbf{0.492} & 0.120 \\
GLASS\,+\,FKS & 22.5 & \underline{76.65} & \textbf{0.591} & \underline{4.94} & \textbf{20.08} & \underline{0.490} & \textbf{0.125} \\
\bottomrule}
\par
\endgroup

\end{minipage}

\subsection{Text-to-video results}
\label{sec:supp:video}
\noindent\begin{minipage}{\textwidth}
\centering
\footnotesize
\setlength{\tabcolsep}{1.45pt}
\captionsetup{hypcap=false}%
\captionof{table}{\textbf{Text-to-video results, every VBench dimension} on PixelUMM (VBench, scores $\times100$; summary in Tab.~\ref{tab:pixelumm_vbench}), by training strategy: none, NoRA adapters, and the curriculum that starts \method{} from EAM adapters (Tab.~\ref{tab:pixel-main}). Schedules and adapters are learned on images only. 5 videos per prompt with VBench's GPT-enhanced prompts, as in PixelUMM; all rows on one GPU type with shared seeds.}
\label{tab:pixelumm_vbench_full}
\begin{tabular}{lrccccccccccccccccccc}
\toprule
 & & \multicolumn{8}{c}{Quality} & \multicolumn{10}{c}{Semantic} & \\
\cmidrule(lr){3-10} \cmidrule(lr){11-20}
Method & \rotatebox{90}{TMACs $\downarrow$} & \rotatebox{90}{\shortstack[l]{Subject\\consistency}} & \rotatebox{90}{\shortstack[l]{Background\\consistency}} & \rotatebox{90}{\shortstack[l]{Temporal\\flickering}} & \rotatebox{90}{\shortstack[l]{Motion\\smoothness}} & \rotatebox{90}{\shortstack[l]{Dynamic\\degree}} & \rotatebox{90}{\shortstack[l]{Aesthetic\\quality}} & \rotatebox{90}{\shortstack[l]{Imaging\\quality}} & \rotatebox{90}{\textbf{Quality score}} & \rotatebox{90}{Object class} & \rotatebox{90}{\shortstack[l]{Multiple\\objects}} & \rotatebox{90}{Human action} & \rotatebox{90}{Color} & \rotatebox{90}{\shortstack[l]{Spatial\\relationship}} & \rotatebox{90}{Scene} & \rotatebox{90}{\shortstack[l]{Appearance\\style}} & \rotatebox{90}{\shortstack[l]{Temporal\\style}} & \rotatebox{90}{\shortstack[l]{Overall\\consistency}} & \rotatebox{90}{\textbf{Semantic score}} & \rotatebox{90}{\textbf{Total score}} \\
\midrule
\stripe No loop, $T{=}32$ & 2880 & \underline{95.73} & \underline{97.57} & \textbf{99.58} & \textbf{98.97} & \underline{56.39} & 57.40 & 63.10 & \underline{82.56} & \underline{95.14} & \underline{78.20} & 96.80 & 78.43 & \underline{69.89} & \underline{54.45} & \underline{23.43} & \textbf{26.01} & \textbf{27.80} & 79.39 & \underline{81.92} \\
\cmidrule(lr){1-21}
\stripe \textbf{\method{}, $T{=}28$} & 2809 & \textbf{97.19} & \textbf{97.74} & \underline{99.47} & \underline{98.78} & 48.61 & \textbf{59.14} & \underline{66.75} & \textbf{82.94} & \textbf{96.34} & \textbf{79.44} & \underline{97.80} & \underline{80.67} & 68.99 & 52.03 & \textbf{24.01} & \underline{25.73} & \underline{27.62} & \underline{79.68} & \textbf{82.29} \\
\cmidrule(lr){1-21}
\stripe EAM, $T{=}18$ & 1619 & 87.81 & 95.68 & 97.91 & 97.34 & \textbf{85.28} & 48.36 & 51.24 & 78.19 & 78.39 & 37.44 & 85.00 & 79.46 & 43.96 & 39.49 & 21.41 & 21.83 & 23.75 & 63.60 & 75.27 \\
\textbf{EAM\,+\,\method{}, $T{=}16$} & 1592 & 95.44 & 97.19 & 98.98 & 98.36 & 52.50 & \underline{58.50} & \textbf{67.16} & 82.34 & 94.84 & 74.88 & \textbf{99.00} & \textbf{83.27} & \textbf{75.07} & \textbf{55.31} & 23.36 & 25.59 & 27.53 & \textbf{80.23} & \underline{81.92} \\
\bottomrule
\end{tabular}
\end{minipage}

\subsection{GenEval}
\label{sec:supp:geneval}
\newcommand{\geCasesWrong}{%
  remote/{a black tv remote}/1/0/{\method{}: read as brown},
  yellowmeter/{a yellow parking meter}/1/0/{\method{}: no meter found},
  airplane/{a pink tv remote and a blue airplane}/1/0/{\method{}: plane read as pink},
  twometers/{two parking meters}/0/0/{counted 1 and 0},
  fridge/{a yellow parking meter and a pink refrigerator}/0/1/{No loop: no meter found}}
\newcommand{\geCasesRight}{%
  giraffe/{a red giraffe}/1/0/{\method{}: brown giraffe},
  cake/{a red cake and a purple chair}/1/0/{\method{}: pink cake},
  dog/{a red dog}/1/0/{\method{}: orange dog}}
\newcommand{\geNoHyph}{\hyphenpenalty10000\exhyphenpenalty10000}
\newcommand{\geMain}{\fontsize{9}{10.8}\selectfont}\newcommand{\geMinor}{\fontsize{8}{9.6}\selectfont}
\definecolor{geOk}{HTML}{00A86B}%
\definecolor{geBad}{HTML}{FF8A00}%
\newcommand{\geBadge}[4]{%
  \pgfmathsetmacro\bx{#1+#3-5.5}\pgfmathsetmacro\by{#2+5.5}%
  \ifnum#4=1
    \fill[geOk, draw=white, line width=0.6pt] (\bx,\by) circle (4.3);
    \draw[white, line width=1.1pt, line cap=round, line join=round] (\bx-2.1,\by+0.1) -- (\bx-0.6,\by+1.6) -- (\bx+2.1,\by-1.6);
  \else
    \fill[geBad, draw=white, line width=0.6pt] (\bx,\by) circle (4.3);
    \draw[white, line width=1.1pt, line cap=round] (\bx-1.6,\by-1.6) -- (\bx+1.6,\by+1.6) (\bx-1.6,\by+1.6) -- (\bx+1.6,\by-1.6);
  \fi}
\noindent\begin{minipage}{\textwidth}
  \centering
  \begingroup\tzFont
  \begin{tikzpicture}[x=1pt, y=-1pt]
    \def\tzUnit{1pt}
    \pgfmathsetmacro\lab{10}\pgfmathsetmacro\gap{3}\pgfmathsetmacro\pgap{12}%
    \pgfmathsetmacro\side{0.88*(\linewidth/1pt-\lab-6*\gap-\pgap)/8}
    \pgfmathsetmacro\head{46}\pgfmathsetmacro\ttl{13}%
    \pgfmathsetmacro\top{\ttl+\head}
    \node[rotate=90, inner sep=0pt, font=\geMinor\bfseries, text=tzMuted] at (\lab/2-1,\top+\side/2) {\tzBaseName};
    \node[rotate=90, inner sep=0pt, font=\geMinor\bfseries, text=tzJello] at (\lab/2-1,\top+\side*1.5+\gap) {\tzOursName};
    \newcommand{\geCol}[6]{%
      \node[anchor=south, inner sep=0pt, text width=\side pt, align=center, font=\geMinor\itshape\geNoHyph, text=tzInk]
        at (#1+\side/2,\top-3) {#3};
      \tzImage{#1}{\top}{\side}{figures/geneval_cases/#2_noloop}
      \tzImage{#1}{\top+\side+\gap}{\side}{figures/geneval_cases/#2_jello}
      \geBadge{#1}{\top}{\side}{#4}
      \geBadge{#1}{\top+\side+\gap}{\side}{#5}
      \node[anchor=north, inner sep=0pt, text width=\side pt, align=center, font=\geMinor, text=geBad!80!tzInk]
        at (#1+\side/2,\top+2*\side+\gap+3) {#6};}
    \foreach \n/\p/\a/\b/\t [count=\i from 0] in \geCasesWrong {
      \pgfmathsetmacro\cx{\lab+\i*(\side+\gap)}\geCol{\cx}{\n}{\p}{\a}{\b}{\t}}
    \pgfmathsetmacro\xb{\lab+5*(\side+\gap)-\gap+\pgap}
    \foreach \n/\p/\a/\b/\t [count=\i from 0] in \geCasesRight {
      \pgfmathsetmacro\cx{\xb+\i*(\side+\gap)}\geCol{\cx}{\n}{\p}{\a}{\b}{\t}}
    \pgfmathsetmacro\xae{\lab+5*\side+4*\gap}\pgfmathsetmacro\xbe{\xb+3*\side+2*\gap}
    \draw[tzAxis, line width=0.5pt] (\lab,\ttl-1) -- (\xae,\ttl-1);
    \draw[tzAxis, line width=0.5pt] (\xb,\ttl-1) -- (\xbe,\ttl-1);
    \node[anchor=south, inner sep=0pt, font=\geMain\bfseries, text=tzInk] at ({(\lab+\xae)/2},\ttl-3) {(a) GenEval fails images that follow the prompt};
    \node[anchor=south, inner sep=0pt, font=\geMain\bfseries, text=tzInk] at ({(\xb+\xbe)/2},\ttl-3) {(b) GenEval catches real errors};
  \end{tikzpicture}%
  \endgroup
  \captionsetup{hypcap=false}%
  
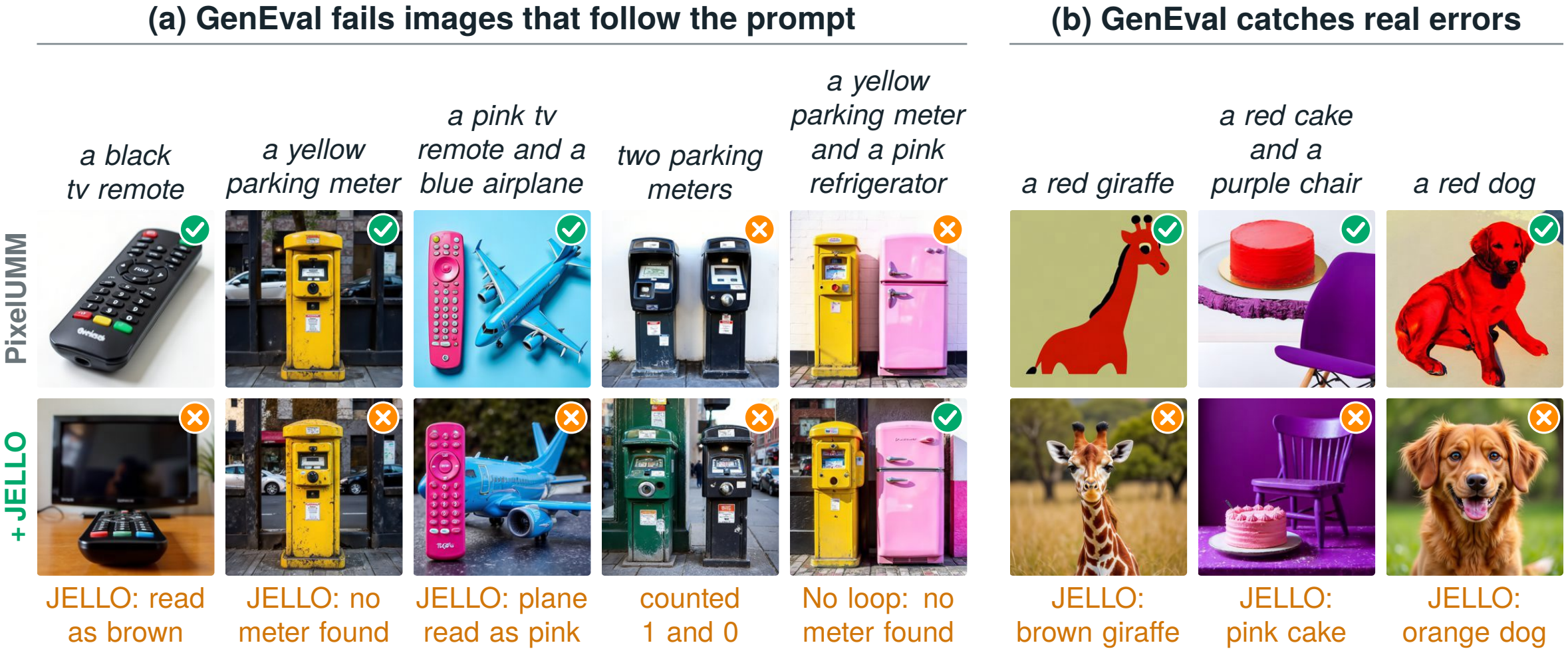
\captionof{figure}{\textbf{GenEval verdicts on same-seed PixelUMM samples}, without loops (top) and with \method{} (bottom), at $T{=}28$ and 256\,px (illustrative; the GenEval scores in the tables use 512\,px).
    Badges give GenEval's verdict ({\color{geOk}$\checkmark$}~correct, {\color{geBad}$\times$}~incorrect) and the line below each pair the reason for each failure.
    \textbf{(a)}~The detector misses objects that are present, miscounts them, or misreads their colour under warm light, on images from both models; the two yellow parking meters are nearly identical but receive opposite verdicts.
    \textbf{(b)}~\method{} also makes real errors: it renders a requested red giraffe and red dog in natural colours and shifts a red cake toward pink.
    Seeds, left to right: (a)~1258, 1236, 1940, 1015, 2032; (b)~1218, 2005, 1159 (GenEval protocol, \cref{sec:supp:eval}).}
  \label{fig:geneval-cases}
\end{minipage}

\twocolumn
The main paper reports GenEval\,2~\cite{geneval2} instead of GenEval~\cite{ghosh2023geneval}, because GenEval\,2 judges images more reliably. We still evaluate GenEval on every configuration and report all of it here.
GenEval checks each image with an object detector and assigns colours with a classifier on the detected objects, then applies strict rules: exact counts, one colour from a fixed list per object, and relative positions.
These checks often fail images that follow the prompt (\cref{fig:geneval-cases}a). The detector misses objects that are clearly present and miscounts them. Under warm light, the colour check reads a black remote as brown and a blue airplane as pink.
Reward alignment moves images toward photographic scenes with warm lighting and detailed backgrounds, which in our inspection makes these failures more frequent for \method{} (we did not count them). The errors also affect the model without loops, so two nearly identical images can receive opposite verdicts.
GenEval also catches real errors (\cref{fig:geneval-cases}b). When a prompt asks for an unnatural colour, \method{} sometimes renders the object in its natural colour, and it can shift colours toward pink, as with a red cake. GenEval\,2 asks a vision-language judge about each object, attribute, count and relation, so it also catches these errors.

\Cref{tab:geneval1} and the five tables after it report GenEval for every configuration of the main and TTS tables, one table per model, including adapters-only, EAM, EAM\,+\,\method{} and every TTS row. All 203 configurations were evaluated with the official protocol (553 prompts $\times$ 4 images).
\begingroup
\makeatletter
\setlength{\@fptop}{0pt}
\setlength{\@fpsep}{\floatsep}
\makeatother
\providecommand{\fittab}[3]{%
  \sbox0{\setlength{\tabcolsep}{0pt}\rowcolors{1}{rowstripe}{}\begin{tabular}{#2}#3\end{tabular}}%
  \ifdim\wd0>\columnwidth\PackageWarning{fittab}{Table wider than the column by \the\dimexpr\wd0-\columnwidth\relax}\fi
  \setlength{\tabcolsep}{\dimexpr(\columnwidth-\wd0)/\numexpr2*#1\relax\relax}%
  \ifdim\tabcolsep<2pt\PackageWarning{fittab}{Column padding only \the\tabcolsep}\fi%
  \rowcolors{1}{rowstripe}{}\begin{tabular}{#2}#3\end{tabular}}

\begin{table}[tp]
\centering
\footnotesize
\caption{\textbf{GenEval on Scale-RAE DiT-2.4B.} Every configuration reported in the paper, including EAM and EAM\,+\,\method{} with TTS. Official 553 prompts $\times$ 4 images, seeds from 0, on NVIDIA RTX PRO 6000 Blackwell Server GPUs; rows that appear in several tables share one evaluation. $T$ is the number of denoising steps (network evaluations). Best and second-best score of each backbone are \textbf{bolded} and \underline{underlined}.}
\label{tab:geneval1}
\fittab{5}{Nlrrr}{%
\hiderowcolors
\toprule
Method & TTS & $T$ & \shortstack[r]{Block\\calls $\downarrow$} & GenEval $\uparrow$ \\
\midrule
\stripestart
 & None & 15 & 480 & 0.465 \\
 & Best-of-$N$ ($n{=}2$) & 15 & 960 & 0.526 \\
 & PSP ($n{=}2$) & 15 & 960 & 0.552 \\
 & GLASS\,+\,FKS ($n{=}2$) & 15 & 960 & 0.576 \\
 & Best-of-$N$ ($n{=}4$) & 15 & 1920 & 0.573 \\
 & PSP ($n{=}4$) & 15 & 1920 & 0.604 \\
 & GLASS\,+\,FKS ($n{=}4$) & 15 & 1920 & 0.623 \\
\multirow{-8}{*}{No loop} & None & 25 & 800 & 0.483 \\
\midrule
\stripestart
Dense Token Loop & None & 25 & 1424 & 0.573 \\
\midrule
\stripestart
Loop Guidance, $g{=}2.8$ & None & 25 & 1840 & 0.594 \\
\midrule
\stripestart
Adapters only & None & 15 & 480 & 0.499 \\
\midrule
\stripestart
 & None & 15 & 480 & 0.453 \\
 & None & 24 & 768 & 0.462 \\
& Best-of-$N$ ($n{=}2$) & 15 & 960 & 0.504 \\
& PSP ($n{=}2$) & 15 & 960 & 0.524 \\
& GLASS\,+\,FKS ($n{=}2$) & 15 & 960 & 0.523 \\
& Best-of-$N$ ($n{=}4$) & 15 & 1920 & 0.533 \\
& PSP ($n{=}4$) & 15 & 1920 & 0.578 \\
\multirow{-8}{*}{EAM} & GLASS\,+\,FKS ($n{=}4$) & 15 & 1920 & 0.570 \\
\midrule
\stripestart
 & None & 11 & 468 & 0.561 \\
 & Best-of-$N$ ($n{=}2$) & 11 & 936 & 0.607 \\
 & PSP ($n{=}2$) & 11 & 1033 & 0.629 \\
 & GLASS\,+\,FKS ($n{=}2$) & 11 & 936 & 0.616 \\
 & Best-of-$N$ ($n{=}4$) & 11 & 1872 & 0.637 \\
 & PSP ($n{=}4$) & 11 & 2066 & 0.658 \\
\multirow{-7}{*}{\textbf{\method{}}} & GLASS\,+\,FKS ($n{=}4$) & 11 & 1872 & 0.655 \\
\midrule
\stripestart
 & None & 11 & 820 & 0.604 \\
 & Best-of-$N$ ($n{=}2$) & 11 & 1640 & 0.639 \\
 & PSP ($n{=}2$) & 11 & 1737 & 0.671 \\
 & GLASS\,+\,FKS ($n{=}2$) & 11 & 1640 & 0.646 \\
 & Best-of-$N$ ($n{=}4$) & 11 & 3280 & \underline{0.683} \\
 & PSP ($n{=}4$) & 11 & 3474 & \textbf{0.699} \\
\multirow{-7}{*}{\textbf{\method{}\,+\,LG ($g{=}6$)}} & GLASS\,+\,FKS ($n{=}4$) & 11 & 3280 & 0.664 \\
\midrule
\stripestart
 & None & 11 & 473 & 0.527 \\
 & Best-of-$N$ ($n{=}2$) & 11 & 946 & 0.570 \\
 & PSP ($n{=}2$) & 11 & 1049 & 0.579 \\
 & GLASS\,+\,FKS ($n{=}2$) & 11 & 946 & 0.581 \\
 & Best-of-$N$ ($n{=}4$) & 11 & 1892 & 0.597 \\
 & PSP ($n{=}4$) & 11 & 2098 & 0.612 \\
\multirow{-7}{*}{\textbf{EAM\,+\,\method{}}} & GLASS\,+\,FKS ($n{=}4$) & 11 & 1892 & 0.608 \\
\bottomrule}
\end{table}
\begin{table}[tp]
\centering
\footnotesize
\caption{\textbf{GenEval on Scale-RAE DiT-9.8B}, as in Tab.~\ref{tab:geneval1}.}
\label{tab:geneval1-scale-rae-dit9-8b}
\fittab{5}{Nlrrr}{%
\hiderowcolors
\toprule
Method & TTS & $T$ & \shortstack[r]{Block\\calls $\downarrow$} & GenEval $\uparrow$ \\
\midrule
\stripestart
 & None & 15 & 480 & 0.528 \\
 & Best-of-$N$ ($n{=}2$) & 15 & 960 & 0.599 \\
 & PSP ($n{=}2$) & 15 & 960 & 0.631 \\
 & GLASS\,+\,FKS ($n{=}2$) & 15 & 960 & 0.615 \\
 & Best-of-$N$ ($n{=}4$) & 15 & 1920 & 0.640 \\
 & PSP ($n{=}4$) & 15 & 1920 & 0.672 \\
 & GLASS\,+\,FKS ($n{=}4$) & 15 & 1920 & 0.659 \\
\multirow{-8}{*}{No loop} & None & 25 & 800 & 0.545 \\
\midrule
\stripestart
Dense Token Loop & None & 25 & 1424 & 0.619 \\
\midrule
\stripestart
Loop Guidance, $g{=}6$ & None & 25 & 1840 & 0.641 \\
\midrule
\stripestart
Adapters only & None & 15 & 480 & 0.564 \\
\midrule
\stripestart
 & None & 15 & 480 & 0.501 \\
 & None & 24 & 768 & 0.516 \\
& Best-of-$N$ ($n{=}2$) & 15 & 960 & 0.574 \\
& PSP ($n{=}2$) & 15 & 960 & 0.602 \\
& GLASS\,+\,FKS ($n{=}2$) & 15 & 960 & 0.590 \\
& Best-of-$N$ ($n{=}4$) & 15 & 1920 & 0.606 \\
& PSP ($n{=}4$) & 15 & 1920 & 0.634 \\
\multirow{-8}{*}{EAM} & GLASS\,+\,FKS ($n{=}4$) & 15 & 1920 & 0.626 \\
\midrule
\stripestart
 & None & 11 & 452 & 0.593 \\
 & Best-of-$N$ ($n{=}2$) & 11 & 904 & 0.627 \\
 & PSP ($n{=}2$) & 11 & 1011 & 0.661 \\
 & GLASS\,+\,FKS ($n{=}2$) & 11 & 904 & 0.648 \\
 & Best-of-$N$ ($n{=}4$) & 11 & 1808 & 0.665 \\
 & PSP ($n{=}4$) & 11 & 2022 & 0.688 \\
\multirow{-7}{*}{\textbf{\method{}}} & GLASS\,+\,FKS ($n{=}4$) & 11 & 1808 & 0.682 \\
\midrule
\stripestart
 & None & 11 & 740 & 0.644 \\
 & Best-of-$N$ ($n{=}2$) & 11 & 1480 & 0.682 \\
 & PSP ($n{=}2$) & 11 & 1651 & 0.711 \\
 & GLASS\,+\,FKS ($n{=}2$) & 11 & 1480 & 0.693 \\
 & Best-of-$N$ ($n{=}4$) & 11 & 2960 & 0.718 \\
 & PSP ($n{=}4$) & 11 & 3302 & \textbf{0.724} \\
\multirow{-7}{*}{\textbf{\method{}\,+\,LG ($g{=}6$)}} & GLASS\,+\,FKS ($n{=}4$) & 11 & 2960 & \underline{0.720} \\
\midrule
\stripestart
 & None & 11 & 449 & 0.567 \\
 & Best-of-$N$ ($n{=}2$) & 11 & 898 & 0.615 \\
 & PSP ($n{=}2$) & 11 & 1007 & 0.648 \\
 & GLASS\,+\,FKS ($n{=}2$) & 11 & 898 & 0.613 \\
 & Best-of-$N$ ($n{=}4$) & 11 & 1796 & 0.660 \\
 & PSP ($n{=}4$) & 11 & 2014 & 0.668 \\
\multirow{-7}{*}{\textbf{EAM\,+\,\method{}}} & GLASS\,+\,FKS ($n{=}4$) & 11 & 1796 & 0.643 \\
\bottomrule}
\end{table}
\begin{table}[tp]
\centering
\footnotesize
\caption{\textbf{GenEval on RAEv2 SigLIP2-B}, as in Tab.~\ref{tab:geneval1}.}
\label{tab:geneval1-raev2-siglip2-b}
\fittab{5}{Nlrrr}{%
\hiderowcolors
\toprule
Method & TTS & $T$ & \shortstack[r]{Block\\calls $\downarrow$} & GenEval $\uparrow$ \\
\midrule
\stripestart
 & None & 10 & 300 & 0.339 \\
 & Best-of-$N$ ($n{=}2$) & 10 & 600 & 0.411 \\
 & PSP ($n{=}2$) & 10 & 600 & 0.417 \\
 & GLASS\,+\,FKS ($n{=}2$) & 10 & 600 & 0.413 \\
 & Best-of-$N$ ($n{=}4$) & 10 & 1200 & 0.470 \\
 & PSP ($n{=}4$) & 10 & 1200 & 0.471 \\
 & GLASS\,+\,FKS ($n{=}4$) & 10 & 1200 & 0.486 \\
 & Best-of-$N$ ($n{=}4$) & 17 & 2040 & 0.493 \\
 & PSP ($n{=}4$) & 17 & 2040 & 0.507 \\
 & GLASS\,+\,FKS ($n{=}4$) & 17 & 2040 & 0.504 \\
\multirow{-11}{*}{No loop} & None & 50 & 1500 & 0.351 \\
\midrule
\stripestart
Dense Token Loop & None & 50 & 2100 & 0.376 \\
\midrule
\stripestart
Loop Guidance, $g{=}9$ & None & 50 & 2850 & 0.449 \\
\midrule
\stripestart
Adapters only & None & 10 & 300 & 0.508 \\
\midrule
\stripestart
 & None & 9 & 270 & 0.511 \\
 & None & 10 & 300 & 0.510 \\
 & Best-of-$N$ ($n{=}2$) & 9 & 540 & 0.541 \\
 & PSP ($n{=}2$) & 9 & 540 & 0.547 \\
 & GLASS\,+\,FKS ($n{=}2$) & 9 & 540 & 0.544 \\
 & Best-of-$N$ ($n{=}4$) & 9 & 1080 & 0.558 \\
 & PSP ($n{=}4$) & 9 & 1080 & 0.578 \\
\multirow{-8}{*}{EAM} & GLASS\,+\,FKS ($n{=}4$) & 9 & 1080 & 0.556 \\
\midrule
\stripestart
\textbf{EAM\,+\,learned loops} & None & 12 & 486 & 0.535 \\
\midrule
\stripestart
Frozen search & None & 18 & 826 & 0.404 \\
Darwinian search & None & 10 & 398 & 0.396 \\
\midrule
\stripestart
 & None & 8 & 291 & 0.515 \\
 & Best-of-$N$ ($n{=}2$) & 8 & 582 & 0.567 \\
 & PSP ($n{=}2$) & 8 & 636 & 0.572 \\
 & GLASS\,+\,FKS ($n{=}2$) & 8 & 582 & 0.560 \\
 & Best-of-$N$ ($n{=}4$) & 8 & 1164 & 0.597 \\
 & PSP ($n{=}4$) & 8 & 1272 & 0.609 \\
\multirow{-7}{*}{\textbf{\method{}}} & GLASS\,+\,FKS ($n{=}4$) & 8 & 1164 & 0.594 \\
\midrule
\stripestart
 & None & 8 & 255 & 0.567 \\
 & Best-of-$N$ ($n{=}2$) & 8 & 510 & 0.594 \\
 & PSP ($n{=}2$) & 8 & 524 & 0.586 \\
 & GLASS\,+\,FKS ($n{=}2$) & 8 & 510 & 0.590 \\
 & Best-of-$N$ ($n{=}4$) & 8 & 1020 & \underline{0.611} \\
 & PSP ($n{=}4$) & 8 & 1048 & \underline{0.611} \\
\multirow{-7}{*}{\textbf{EAM\,+\,\method{}}} & GLASS\,+\,FKS ($n{=}4$) & 8 & 1020 & \textbf{0.612} \\
\bottomrule}
\end{table}
\begin{table}[tp]
\centering
\footnotesize
\caption{\textbf{GenEval on MiniT2I B/16}, as in Tab.~\ref{tab:geneval1}.}
\label{tab:geneval1-minit2i-b16}
\fittab{5}{Nlrrr}{%
\hiderowcolors
\toprule
Method & TTS & $T$ & \shortstack[r]{Block\\calls $\downarrow$} & GenEval $\uparrow$ \\
\midrule
\stripestart
 & None & 22 & 374 & 0.850 \\
 & Best-of-$N$ ($n{=}2$) & 22 & 748 & 0.863 \\
 & PSP ($n{=}2$) & 22 & 748 & 0.874 \\
 & GLASS\,+\,FKS ($n{=}2$) & 22 & 748 & 0.869 \\
 & Best-of-$N$ ($n{=}4$) & 22 & 1496 & \underline{0.880} \\
 & PSP ($n{=}4$) & 22 & 1496 & 0.874 \\
 & GLASS\,+\,FKS ($n{=}4$) & 22 & 1496 & 0.868 \\
\multirow{-8}{*}{No loop} & None & 35 & 595 & 0.859 \\
\midrule
\stripestart
Adapters only & None & 22 & 374 & 0.837 \\
\midrule
\stripestart
 & None & 21 & 357 & 0.858 \\
 & None & 22 & 374 & 0.855 \\
 & Best-of-$N$ ($n{=}2$) & 21 & 714 & 0.876 \\
 & PSP ($n{=}2$) & 21 & 714 & 0.876 \\
 & GLASS\,+\,FKS ($n{=}2$) & 21 & 714 & 0.864 \\
 & Best-of-$N$ ($n{=}4$) & 21 & 1428 & \textbf{0.881} \\
 & PSP ($n{=}4$) & 21 & 1428 & 0.875 \\
\multirow{-8}{*}{EAM} & GLASS\,+\,FKS ($n{=}4$) & 21 & 1428 & 0.871 \\
\midrule
\stripestart
 & None & 20 & 361 & 0.843 \\
 & Best-of-$N$ ($n{=}2$) & 20 & 722 & 0.852 \\
 & PSP ($n{=}2$) & 20 & 750 & 0.858 \\
 & GLASS\,+\,FKS ($n{=}2$) & 20 & 722 & 0.849 \\
 & Best-of-$N$ ($n{=}4$) & 20 & 1444 & 0.863 \\
 & PSP ($n{=}4$) & 20 & 1500 & 0.864 \\
\multirow{-7}{*}{\textbf{\method{}}} & GLASS\,+\,FKS ($n{=}4$) & 20 & 1444 & 0.854 \\
\midrule
\stripestart
 & None & 20 & 345 & 0.838 \\
 & Best-of-$N$ ($n{=}2$) & 20 & 690 & 0.843 \\
 & PSP ($n{=}2$) & 20 & 691 & 0.847 \\
 & GLASS\,+\,FKS ($n{=}2$) & 20 & 690 & 0.844 \\
 & Best-of-$N$ ($n{=}4$) & 20 & 1380 & 0.847 \\
 & PSP ($n{=}4$) & 20 & 1382 & 0.855 \\
\multirow{-7}{*}{\textbf{EAM\,+\,\method{}}} & GLASS\,+\,FKS ($n{=}4$) & 20 & 1380 & 0.840 \\
\bottomrule}
\end{table}
\begin{table}[tp]
\centering
\footnotesize
\caption{\textbf{GenEval on MeanFlow MiniT2I}, as in Tab.~\ref{tab:geneval1}.}
\label{tab:geneval1-minit2i-mf}
\fittab{5}{Nlrrr}{%
\hiderowcolors
\toprule
Method & TTS & $T$ & \shortstack[r]{Block\\calls $\downarrow$} & GenEval $\uparrow$ \\
\midrule
\stripestart
 & None & 4 & 68 & 0.829 \\
 & Best-of-$N$ ($n{=}2$) & 4 & 136 & 0.847 \\
 & PSP ($n{=}2$) & 4 & 136 & 0.857 \\
 & GLASS\,+\,FKS ($n{=}2$) & 4 & 136 & 0.830 \\
 & Best-of-$N$ ($n{=}4$) & 4 & 272 & 0.854 \\
 & PSP ($n{=}4$) & 4 & 272 & \textbf{0.866} \\
\multirow{-7}{*}{MeanFlow} & GLASS\,+\,FKS ($n{=}4$) & 4 & 272 & 0.848 \\
\midrule
\stripestart
 & None & 3 & 57 & 0.848 \\
 & Best-of-$N$ ($n{=}2$) & 3 & 114 & 0.859 \\
 & PSP ($n{=}2$) & 3 & 132 & 0.862 \\
 & GLASS\,+\,FKS ($n{=}2$) & 3 & 114 & 0.845 \\
 & Best-of-$N$ ($n{=}4$) & 3 & 228 & \underline{0.864} \\
 & PSP ($n{=}4$) & 3 & 264 & 0.858 \\
\multirow{-7}{*}{\textbf{MeanFlow\,+\,\method{}}} & GLASS\,+\,FKS ($n{=}4$) & 3 & 228 & 0.856 \\
\bottomrule}
\end{table}
\begin{table}[tp]
\centering
\footnotesize
\caption{\textbf{GenEval on PixelUMM (512\,px)}, as in Tab.~\ref{tab:geneval1}.}
\label{tab:geneval1-pixelumm}
\fittab{5}{Nlrrr}{%
\hiderowcolors
\toprule
Method & TTS & $T$ & \shortstack[r]{Block\\calls $\downarrow$} & GenEval $\uparrow$ \\
\midrule
\stripestart
 & None & 32 & 1152 & 0.762 \\
 & Best-of-$N$ ($n{=}2$) & 32 & 2304 & 0.810 \\
 & PSP ($n{=}2$) & 32 & 2304 & 0.819 \\
 & GLASS\,+\,FKS ($n{=}2$) & 32 & 2304 & 0.789 \\
 & Best-of-$N$ ($n{=}4$) & 32 & 4608 & \underline{0.823} \\
 & PSP ($n{=}4$) & 32 & 4608 & \textbf{0.837} \\
 & GLASS\,+\,FKS ($n{=}4$) & 32 & 4608 & 0.820 \\
 & None & 12 & 432 & 0.727 \\
 & None & 16 & 576 & 0.750 \\
 & None & 20 & 720 & 0.747 \\
 & None & 24 & 864 & 0.746 \\
\multirow{-12}{*}{No loop} & None & 40 & 1440 & 0.758 \\
\midrule
\stripestart
Adapters only & None & 32 & 1152 & 0.738 \\
\midrule
\stripestart
 & None & 16 & 576 & 0.722 \\
 & None & 18 & 648 & 0.729 \\
 & None & 20 & 720 & 0.730 \\
 & None & 24 & 864 & 0.742 \\
 & None & 28 & 1008 & 0.750 \\
 & None & 32 & 1152 & 0.755 \\
 & Best-of-$N$ ($n{=}2$) & 18 & 1296 & 0.769 \\
 & PSP ($n{=}2$) & 18 & 1296 & 0.777 \\
 & GLASS\,+\,FKS ($n{=}2$) & 18 & 1296 & 0.763 \\
 & Best-of-$N$ ($n{=}4$) & 18 & 2592 & 0.793 \\
 & PSP ($n{=}4$) & 18 & 2592 & 0.811 \\
\multirow{-12}{*}{EAM} & GLASS\,+\,FKS ($n{=}4$) & 18 & 2592 & 0.779 \\
\midrule
\stripestart
 & None & 28 & 1124 & 0.740 \\
 & Best-of-$N$ ($n{=}2$) & 28 & 2248 & 0.774 \\
 & PSP ($n{=}2$) & 28 & 2381 & 0.773 \\
 & GLASS\,+\,FKS ($n{=}2$) & 28 & 2248 & 0.751 \\
 & Best-of-$N$ ($n{=}4$) & 28 & 4496 & 0.785 \\
 & PSP ($n{=}4$) & 28 & 4762 & 0.789 \\
\multirow{-7}{*}{\textbf{\method{}}} & GLASS\,+\,FKS ($n{=}4$) & 28 & 4496 & 0.789 \\
\midrule
\stripestart
 & None & 16 & 637 & 0.723 \\
 & Best-of-$N$ ($n{=}2$) & 16 & 1274 & 0.757 \\
 & PSP ($n{=}2$) & 16 & 1324 & 0.786 \\
 & GLASS\,+\,FKS ($n{=}2$) & 16 & 1274 & 0.748 \\
 & Best-of-$N$ ($n{=}4$) & 16 & 2548 & 0.786 \\
 & PSP ($n{=}4$) & 16 & 2648 & 0.787 \\
\multirow{-7}{*}{\textbf{EAM\,+\,\method{}}} & GLASS\,+\,FKS ($n{=}4$) & 16 & 2548 & 0.775 \\
\bottomrule}
\end{table}

\clearpage
\endgroup

\onecolumn
\subsection{Latency}
\label{sec:supp:latency}
\Cref{tab:latency} reports wall-clock latency for every row of \cref{tab:scale-rae-main,tab:pixel-main} except EAM at $T{=}9$ (RAEv2) and $T{=}18$ (PixelUMM), and for the block-matched baselines on a single H100.
Latency follows block calls, so loops cost the same per block call as extra denoising steps.
At its reported schedule, \method{} is 3.7$\times$ faster than Loop Guidance on DiT-2.4B (152 vs.\ 565\,ms), 3.9$\times$ on DiT-9.8B (384 vs.\ 1493\,ms) and 7.8$\times$ on RAEv2 (80 vs.\ 626\,ms).
Looping also keeps the full benefit of compilation: we compile each transformer block once and replay it from a per-block CUDA graph at every loop iteration.
This gives a 1.4--5.5$\times$ speedup over eager execution for the looped rows, similar to the no-loop rows on each backbone.

\smallskip
\noindent\begin{minipage}{\textwidth}
\centering
\footnotesize
\setlength{\tabcolsep}{3pt}
\renewcommand{\arraystretch}{0.92}
\captionsetup{hypcap=false}%
\captionof{table}[Latency per image]{\textbf{Latency per image} (ms, median over 10 images) at batch size 1 on one H100 SXM, in eager PyTorch and with \texttt{torch.compile} (\texttt{max-autotune-no-cudagraphs} plus one CUDA graph per transformer block; applied for every backbone).
    We time image generation from cached text embeddings: every denoising call plus decoding to pixels.
    Each backbone runs in the precision of its quality evaluation (Scale-RAE in fp32 with TF32 matmuls, MeanFlow in fp32, the rest in bf16), with adapters merged into the weights.
    Three warm-up images precede timing, and no compilation or graph capture happens in the timed images.
    }
\label{tab:latency}
\rowcolors{1}{rowstripe}{}
\begin{tabular}{NNlrrrr}
\hiderowcolors
\toprule
 & Training & Method & Block calls $\downarrow$ & TMACs $\downarrow$ & Eager (ms) $\downarrow$ & Compiled (ms) $\downarrow$ \\
\midrule
\stripestart
&  & No loop, $T{=}15$ & 480 & 9.46 & 292 & 154 \\
&  & No loop, $T{=}25$ & 800 & 15.8 & 481 & 252 \\
&  & Dense Token Loop \cite{yan2026loopguidance} & 1424 & 28.0 & 847 & 440 \\
& \multirow{-4}{*}{None} & Loop Guidance, $g{=}2.8$ \cite{yan2026loopguidance} & 1840 & 36.2 & 1093 & 565 \\
\cmidrule(lr){2-7}
\stripestart
&  & Adapters only, $T{=}15$ & 480 & 9.46 & 293 & 155 \\
&  & \textbf{\method{}, $T{=}11$} & 468 & 9.21 & \textbf{286} & \textbf{152} \\
& \multirow{-3}{*}{NoRA} & \textbf{\method{}\,+\,Loop Guidance, $g{=}6$} & 820 & 16.1 & 493 & 258 \\
\cmidrule(lr){2-7}
\stripestart
&  & EAM, $T{=}15$ & 480 & 9.46 & 292 & 155 \\
\multirow{-9}{*}{\rotatebox{90}{\shortstack{Scale-RAE\\DiT-2.4B}}} & \multirow{-2}{*}{Curriculum} & \textbf{EAM\,+\,\method{}, $T{=}11$} & 473 & 9.31 & 289 & 154 \\
\midrule
\stripestart
&  & No loop, $T{=}15$ & 480 & 37.5 & 561 & 397 \\
 &  & No loop, $T{=}25$ & 800 & 62.6 & 924 & 651 \\
 &  & Dense Token Loop \cite{yan2026loopguidance} & 1424 & 111.1 & 1641 & 1159 \\
 & \multirow{-4}{*}{None} & Loop Guidance, $g{=}6$ \cite{yan2026loopguidance} & 1840 & 143.7 & 2113 & 1493 \\
\cmidrule(lr){2-7}
\stripestart
 &  & Adapters only, $T{=}15$ & 480 & 37.5 & 561 & 401 \\
 &  & \textbf{\method{}, $T{=}11$} & 452 & 35.3 & 531 & 384 \\
 & \multirow{-3}{*}{NoRA} & \textbf{\method{}\,+\,Loop Guidance, $g{=}6$} & 740 & 57.8 & 858 & 619 \\
\cmidrule(lr){2-7}
\stripestart
&  & EAM, $T{=}15$ & 480 & 37.5 & 563 & 401 \\
\multirow{-9}{*}{\rotatebox{90}{\shortstack{Scale-RAE\\DiT-9.8B}}} & \multirow{-2}{*}{Curriculum} & \textbf{EAM\,+\,\method{}, $T{=}11$} & 449 & 35.1 & \textbf{528} & \textbf{378} \\
\midrule
\stripestart
 &  & No loop, $T{=}10$ & 300 & 2.91 & 325 & 82.7 \\
 &  & No loop, $T{=}50$ & 1500 & 14.5 & 1241 & 349 \\
 &  & Dense Token Loop \cite{yan2026loopguidance} & 2100 & 19.8 & 1734 & 471 \\
 & \multirow{-4}{*}{None} & Loop Guidance, $g{=}9$ \cite{yan2026loopguidance} & 2850 & 27.1 & 2346 & 626 \\
\cmidrule(lr){2-7}
\stripestart
 &  & Adapters only, $T{=}10$ & 300 & 2.91 & 260 & 81.9 \\
 & \multirow{-2}{*}{NoRA} & \textbf{\method{}, $T{=}8$} & 291 & 2.82 & 256 & 80.3 \\
\cmidrule(lr){2-7}
\stripestart
 &  & EAM, $T{=}10$ & 300 & 2.91 & 260 & 81.9 \\
 &  & \textbf{EAM\,+\,learned loops, $T{=}12$} &486 & 4.72 & 418 & 124 \\
\multirow{-9}{*}{\rotatebox{90}{\shortstack{RAEv2\\SigLIP2-B}}} & \multirow{-3}{*}{Curriculum} & \textbf{EAM\,+\,\method{}, $T{=}8$} & 255 & 2.51 & \textbf{225} & \textbf{73.0} \\
\midrule
\stripestart
&  & No loop, $T{=}21$ & 357 & 8.47 & 578 & 106 \\
&  & No loop, $T{=}22$ & 374 & 8.88 & 603 & 111 \\
& \multirow{-3}{*}{None} & No loop, $T{=}35$ & 595 & 14.12 & 972 & 172 \\
\cmidrule(lr){2-7}
\stripestart
&  & Adapters only, $T{=}22$ & 374 & 8.88 & 606 & 111 \\
& \multirow{-2}{*}{NoRA} & \textbf{\method{}, $T{=}20$} & 361 & 8.56 & 587 & 108 \\
\cmidrule(lr){2-7}
\stripestart
&  & EAM, $T{=}21$ & 357 & 8.47 & 576 & 106 \\
&  & EAM, $T{=}22$ & 374 & 8.88 & 601 & 111 \\
& \multirow{-3}{*}{Curriculum} & \textbf{EAM\,+\,\method{}, $T{=}20$} & 345 & 8.19 & 563 & 103 \\
\cmidrule(lr){2-7}
\stripestart
&  & 4-step MeanFlow & 68 & 0.82 & 114 & 75.2 \\
\multirow{-10}{*}{\rotatebox{90}{\shortstack{MiniT2I\\B/16}}} & \multirow{-2}{*}{Distillation} & \textbf{MeanFlow\,+\,\method{}, $T{=}3$} & 57 & 0.69 & \textbf{94.5} & \textbf{63.2} \\
\midrule
\stripestart
 &  & No loop, $T{=}28$ & 1008 & 416.1 & 2284 & 1580 \\
 & \multirow{-2}{*}{None} & No loop, $T{=}32$ & 1152 & 475.6 & 2625 & 1814 \\
\cmidrule(lr){2-7}
\stripestart
 &  & Adapters only, $T{=}32$ & 1152 & 475.6 & 2621 & 1812 \\
 & \multirow{-2}{*}{NoRA} & \textbf{\method{}, $T{=}28$} & 1124 & 464.0 & 2582 & 1777 \\
\cmidrule(lr){2-7}
\stripestart
 &  & EAM, $T{=}20$ & 720 & 297.2 & 1645 & 1137 \\
&  & EAM, $T{=}32$ & 1152 & 475.6 & 2576 & 1776 \\
\multirow{-7}{*}{\rotatebox{90}{\shortstack{PixelUMM\\512\,px}}} & \multirow{-3}{*}{Curriculum} & \textbf{EAM\,+\,\method{}, $T{=}16$} & 637 & 263.0 & \textbf{1468} & \textbf{1015} \\
\bottomrule
\end{tabular}
\end{minipage}

\twocolumn
\section{Qualitative results}
\label{sec:supp:qual}

\subsection{Prompts and seeds of Figs.~\ref*{fig:teaser}, \ref*{fig:teaser-results} and~\ref*{fig:qualitative}}
\label{sec:supp:fig-prompts}
\Cref{tab:supp:figure-prompts} lists the prompt and noise seed behind every image in Figs.~\ref{fig:teaser}, \ref{fig:teaser-results} and~\ref{fig:qualitative}.
In Figs.~\ref{fig:teaser} and~\ref{fig:teaser-results}, all images are PixelUMM at 512\,px with $T{=}28$; each no-loop image uses the same prompt, seed and step count as the \method{} image next to it.
In \cref{fig:qualitative}, both images of a pair use the same prompt and seed, and the table gives the step counts of each; the prompts come from HPDv3 and MJHQ-30K and are reproduced verbatim, typos included.

\subsection{Samples across backbones}
\label{sec:supp:samples}
\begin{figure*}[p]
  \centering
  \includegraphics{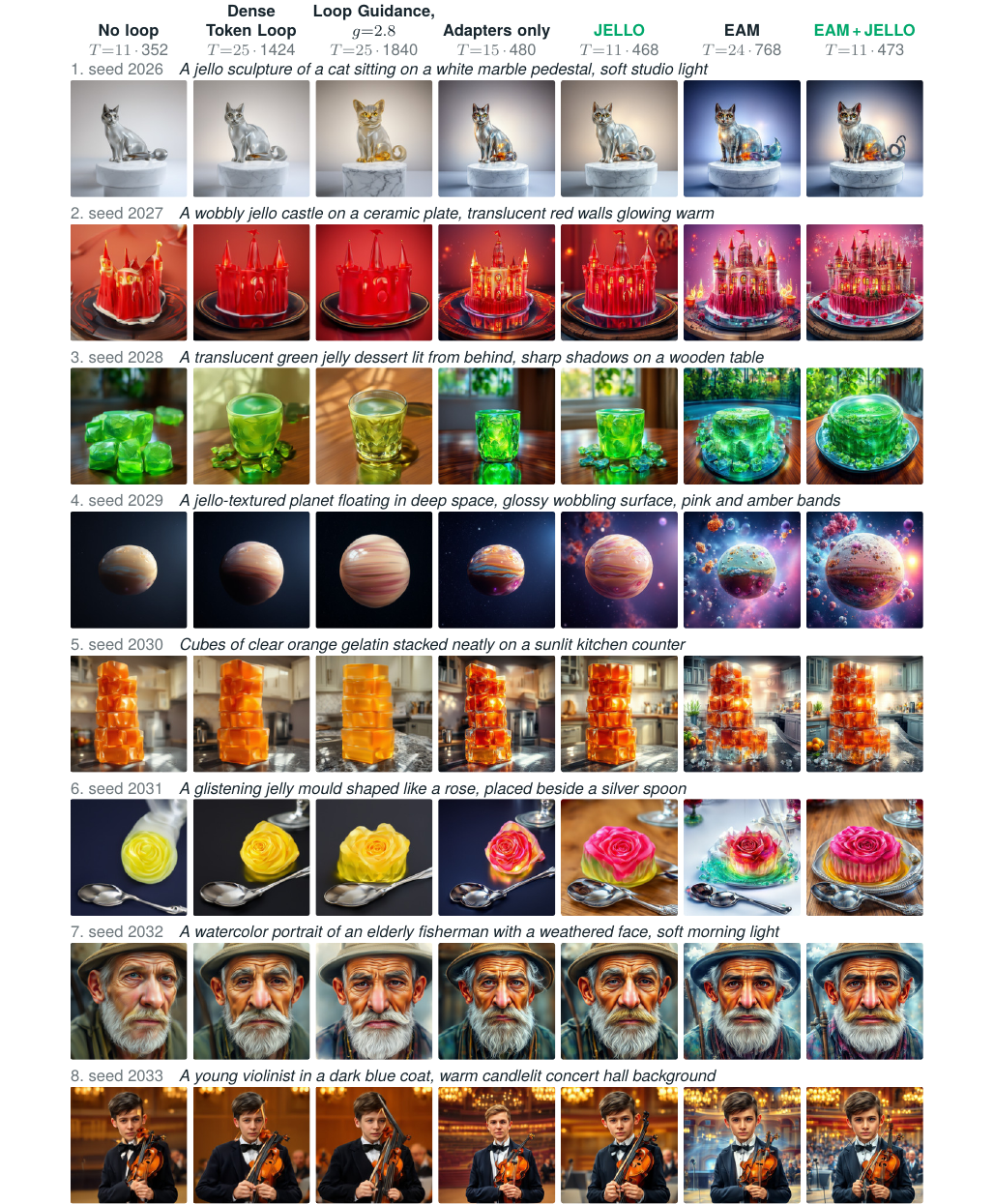}
  \caption{\textbf{Samples on Scale-RAE DiT-2.4B (224\,px), prompts 1-8.} Every image in a row shares the prompt and noise seed printed above it; column headers give the step count $T$ and block calls per image (\cref{sec:supp:samples}).}
  \label{fig:gallery-scale-rae-2-4b-1}
\end{figure*}

\begin{figure*}[p]
  \centering
  \includegraphics{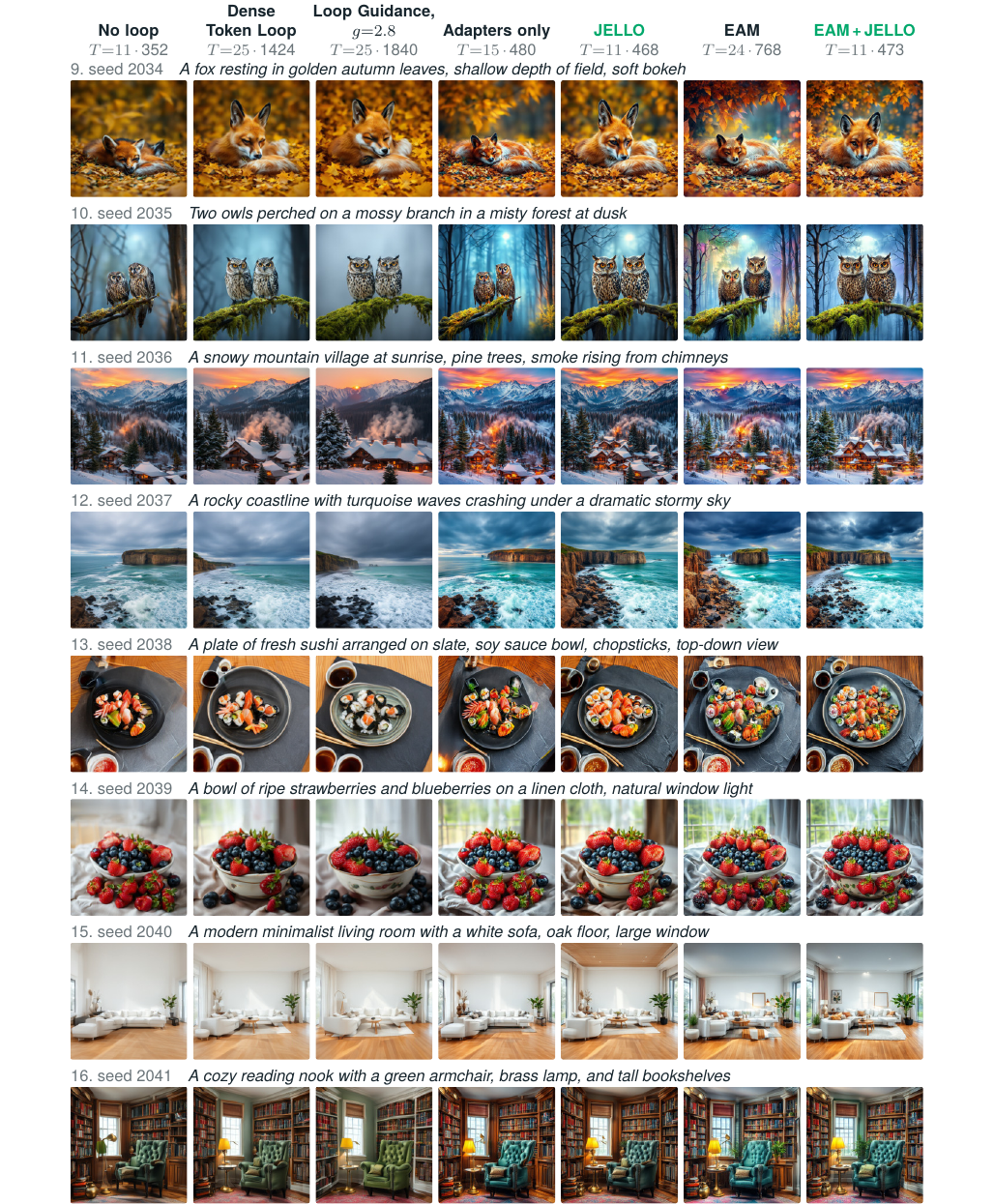}
  \caption{\textbf{Samples on Scale-RAE DiT-2.4B (224\,px), prompts 9-16.} Every image in a row shares the prompt and noise seed printed above it; column headers give the step count $T$ and block calls per image (\cref{sec:supp:samples}).}
  \label{fig:gallery-scale-rae-2-4b-2}
\end{figure*}

\begin{figure*}[p]
  \centering
  \includegraphics{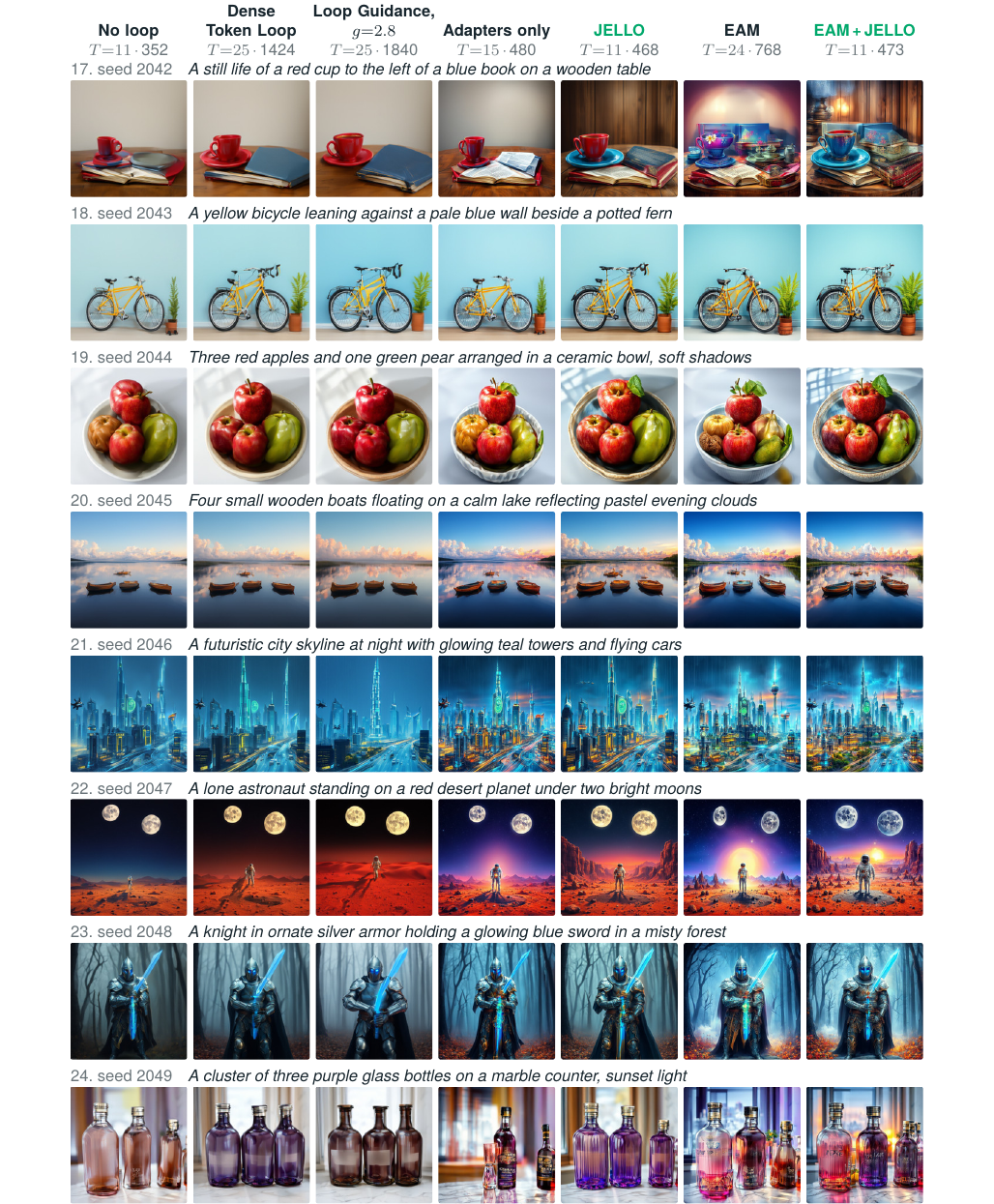}
  \caption{\textbf{Samples on Scale-RAE DiT-2.4B (224\,px), prompts 17-24.} Every image in a row shares the prompt and noise seed printed above it; column headers give the step count $T$ and block calls per image (\cref{sec:supp:samples}).}
  \label{fig:gallery-scale-rae-2-4b-3}
\end{figure*}

\begin{figure*}[p]
  \centering
  \includegraphics{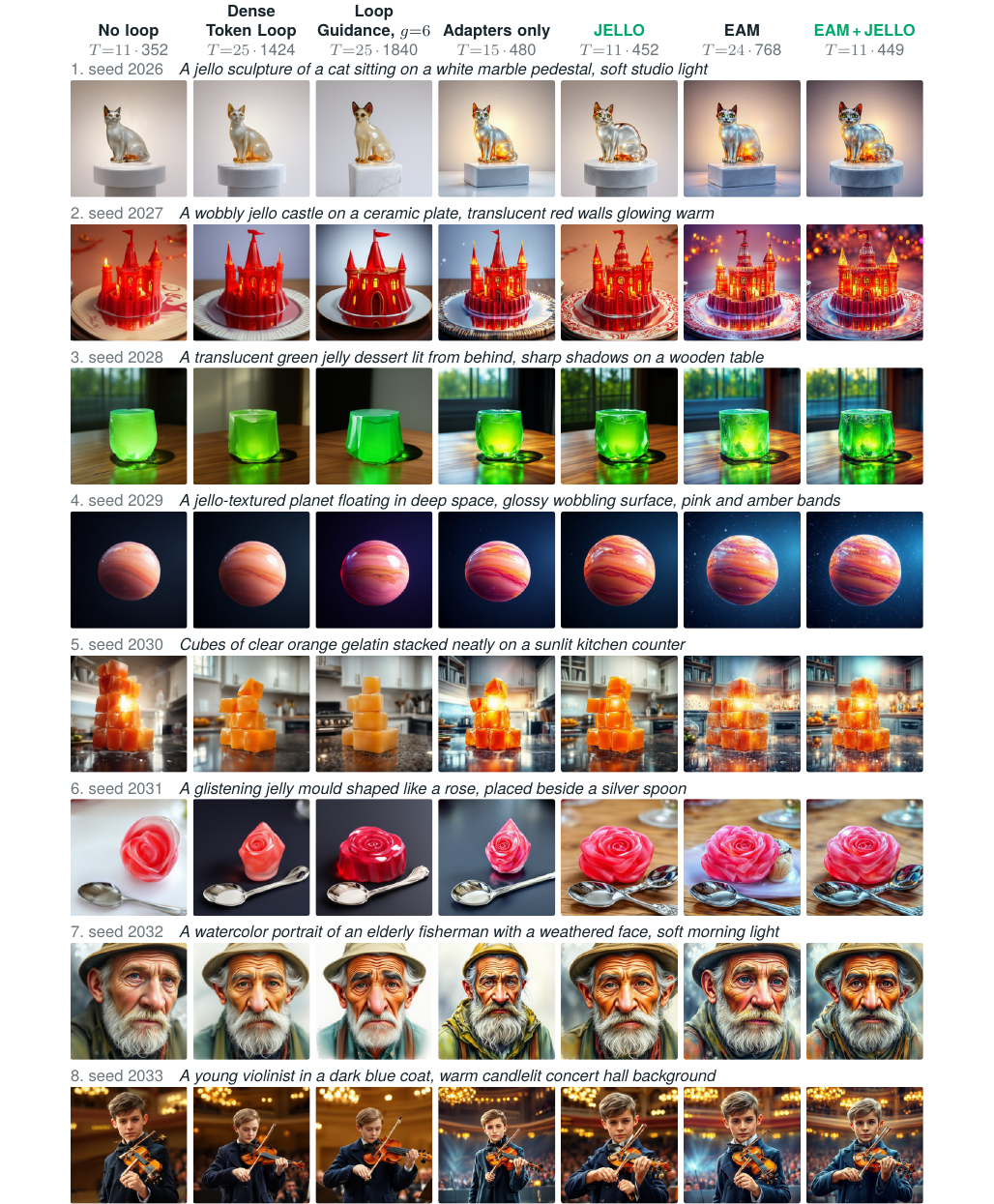}
  \caption{\textbf{Samples on Scale-RAE DiT-9.8B (224\,px), prompts 1-8.} Every image in a row shares the prompt and noise seed printed above it; column headers give the step count $T$ and block calls per image (\cref{sec:supp:samples}).}
  \label{fig:gallery-scale-rae-9-8b-1}
\end{figure*}

\begin{figure*}[p]
  \centering
  \includegraphics{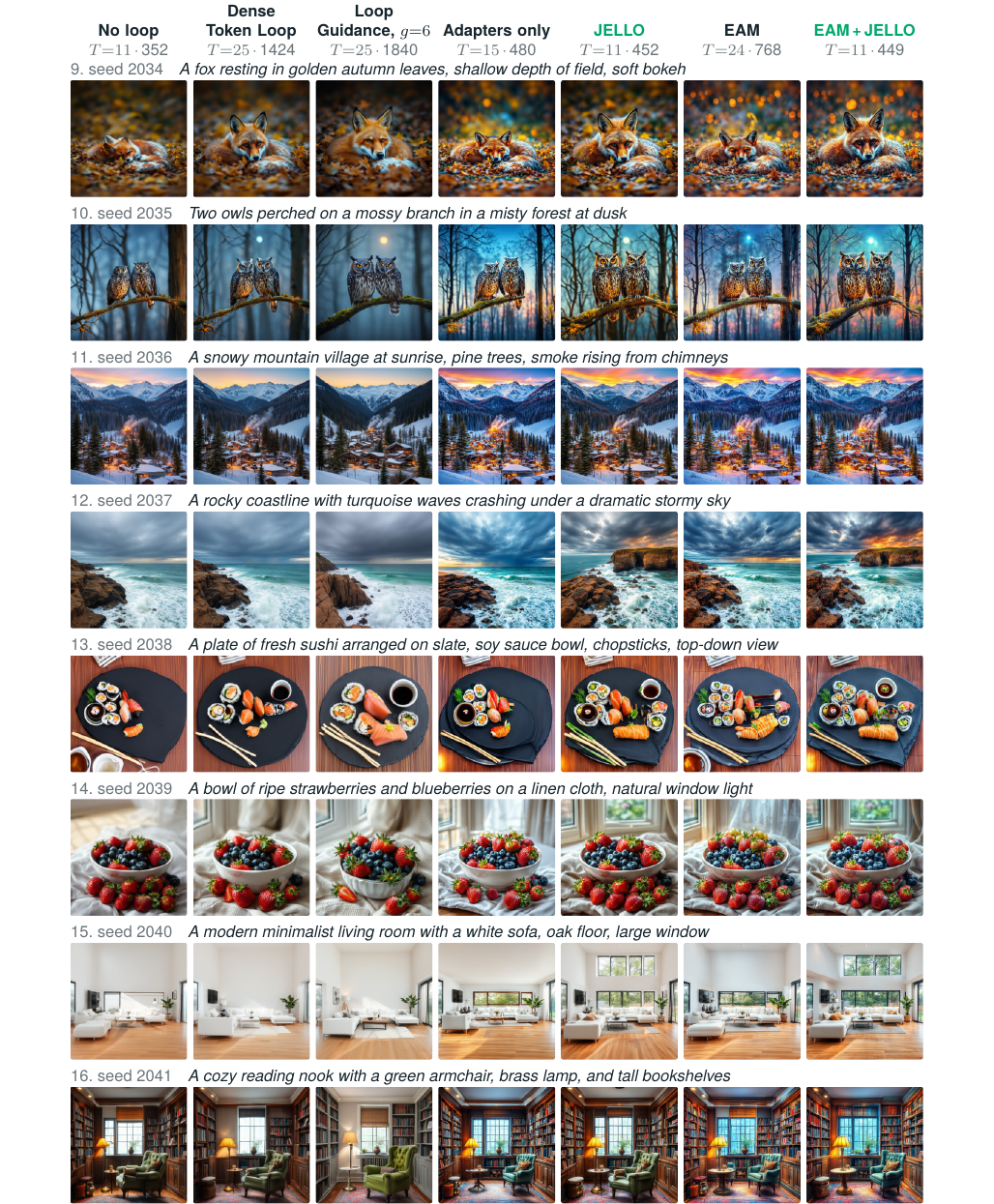}
  \caption{\textbf{Samples on Scale-RAE DiT-9.8B (224\,px), prompts 9-16.} Every image in a row shares the prompt and noise seed printed above it; column headers give the step count $T$ and block calls per image (\cref{sec:supp:samples}).}
  \label{fig:gallery-scale-rae-9-8b-2}
\end{figure*}

\begin{figure*}[p]
  \centering
  \includegraphics{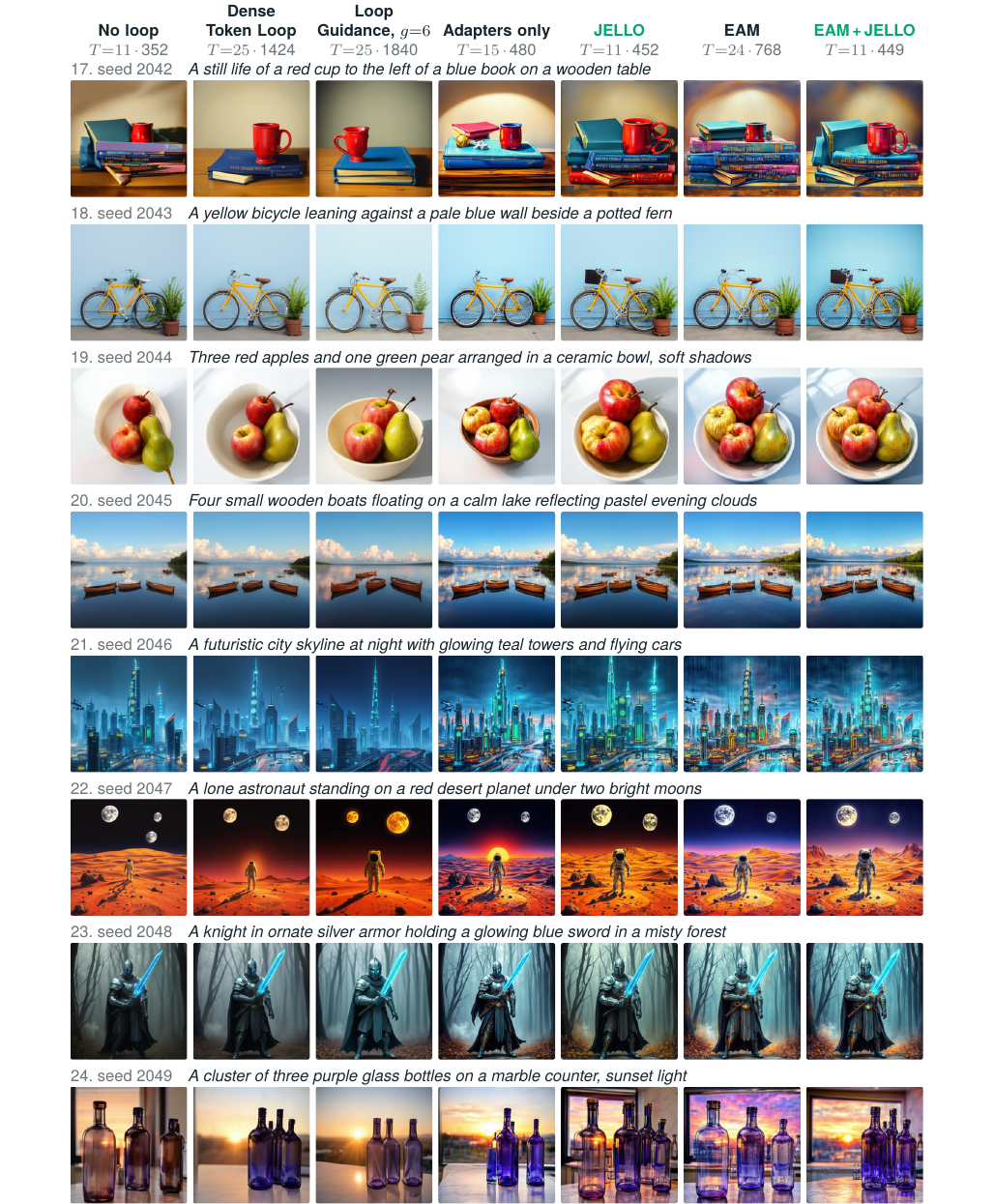}
  \caption{\textbf{Samples on Scale-RAE DiT-9.8B (224\,px), prompts 17-24.} Every image in a row shares the prompt and noise seed printed above it; column headers give the step count $T$ and block calls per image (\cref{sec:supp:samples}).}
  \label{fig:gallery-scale-rae-9-8b-3}
\end{figure*}

\begin{figure*}[p]
  \centering
  \includegraphics{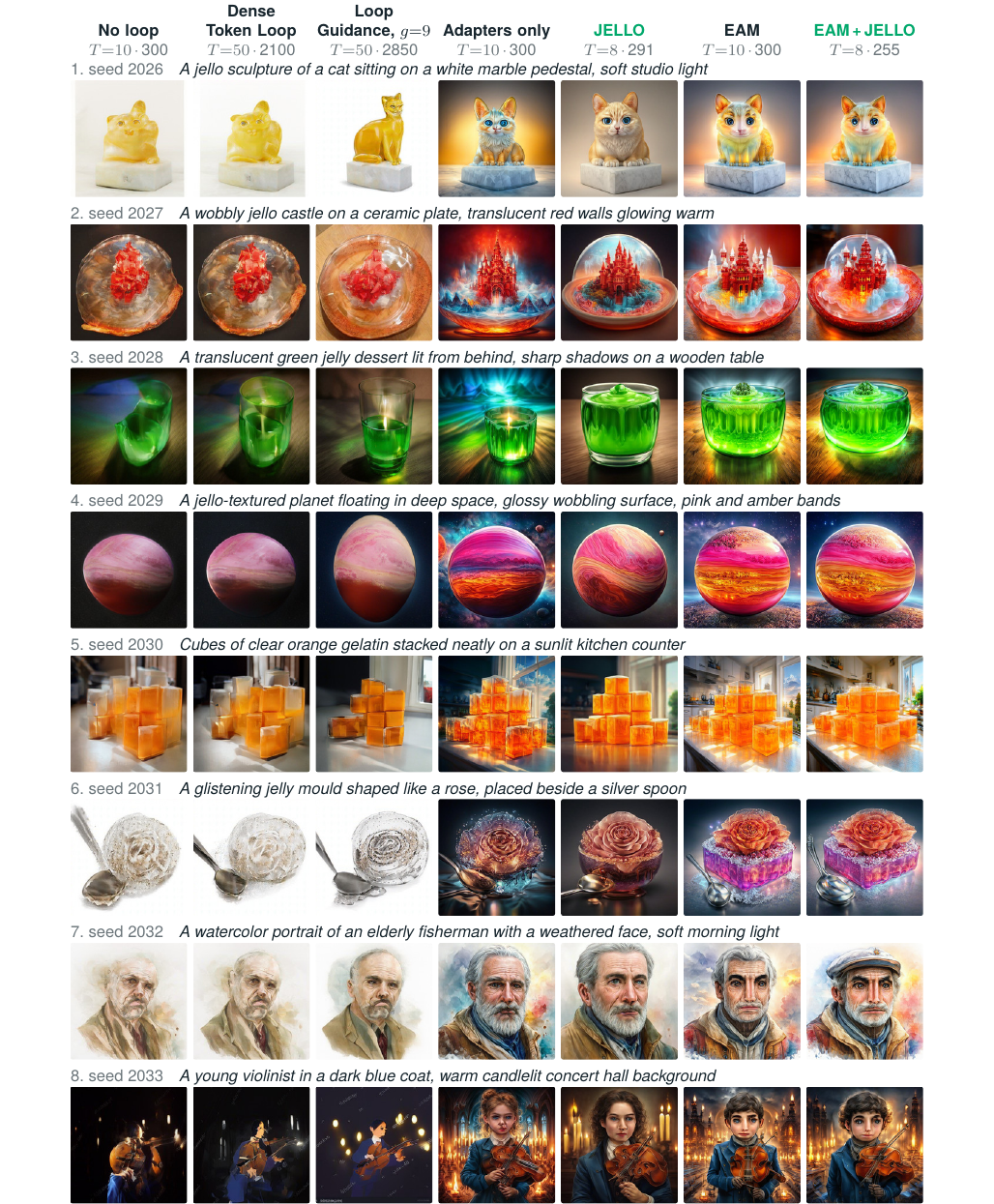}
  \caption{\textbf{Samples on RAEv2 SigLIP2-B (256\,px), prompts 1-8.} Every image in a row shares the prompt and noise seed printed above it; column headers give the step count $T$ and block calls per image (\cref{sec:supp:samples}).}
  \label{fig:gallery-raev2-1}
\end{figure*}

\begin{figure*}[p]
  \centering
  \includegraphics{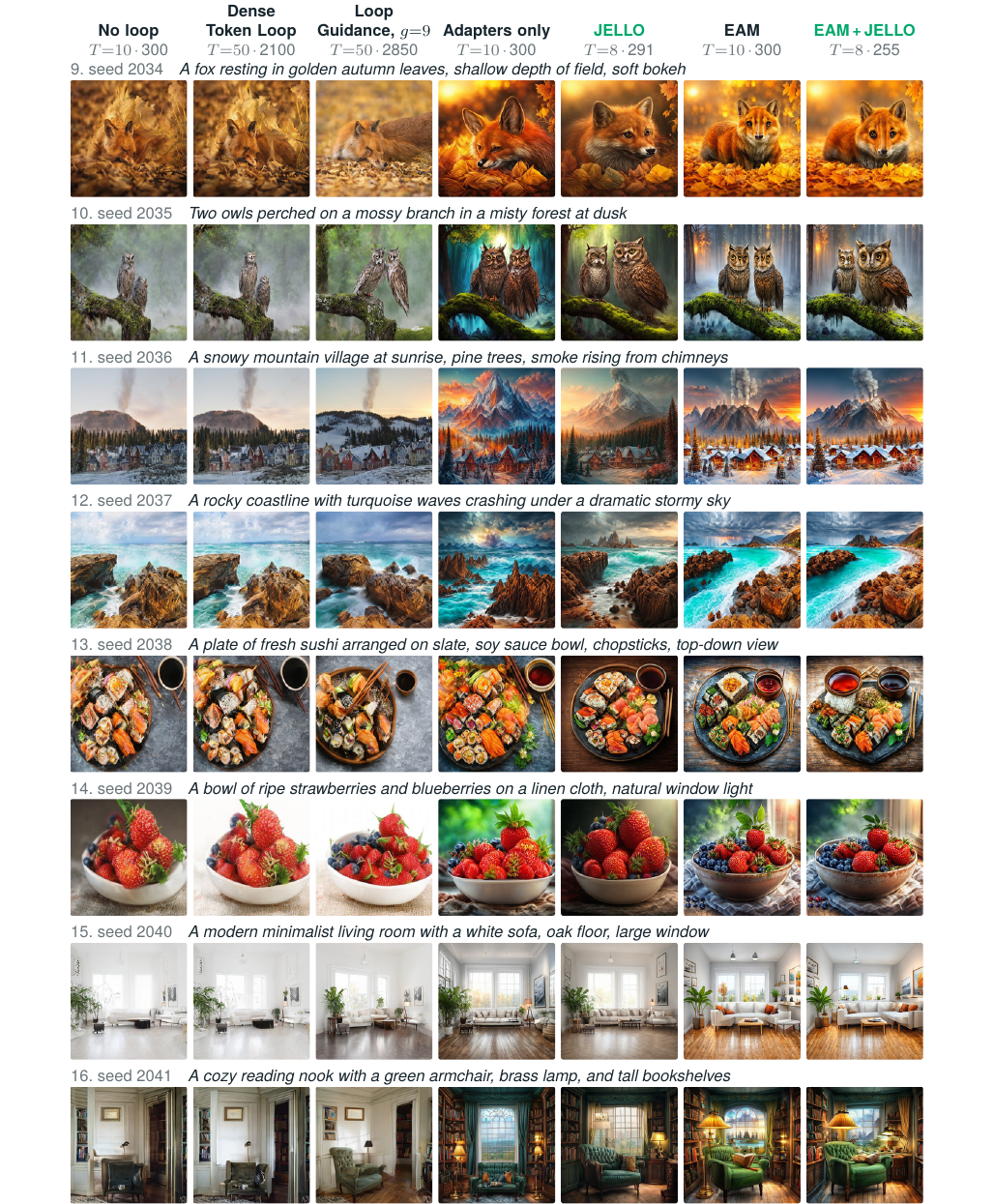}
  \caption{\textbf{Samples on RAEv2 SigLIP2-B (256\,px), prompts 9-16.} Every image in a row shares the prompt and noise seed printed above it; column headers give the step count $T$ and block calls per image (\cref{sec:supp:samples}).}
  \label{fig:gallery-raev2-2}
\end{figure*}

\begin{figure*}[p]
  \centering
  \includegraphics{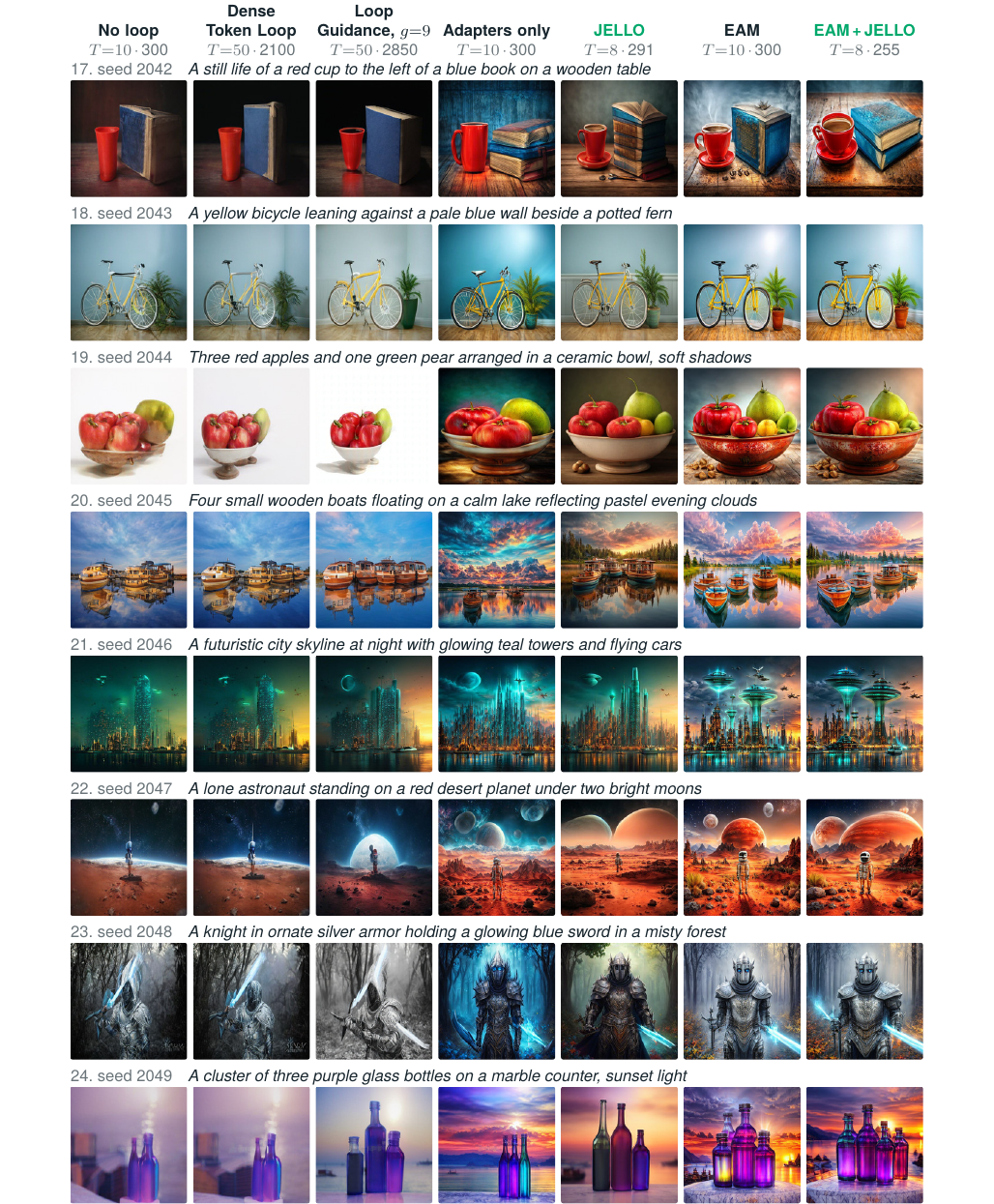}
  \caption{\textbf{Samples on RAEv2 SigLIP2-B (256\,px), prompts 17-24.} Every image in a row shares the prompt and noise seed printed above it; column headers give the step count $T$ and block calls per image (\cref{sec:supp:samples}).}
  \label{fig:gallery-raev2-3}
\end{figure*}

\begin{figure*}[p]
  \centering
  \includegraphics{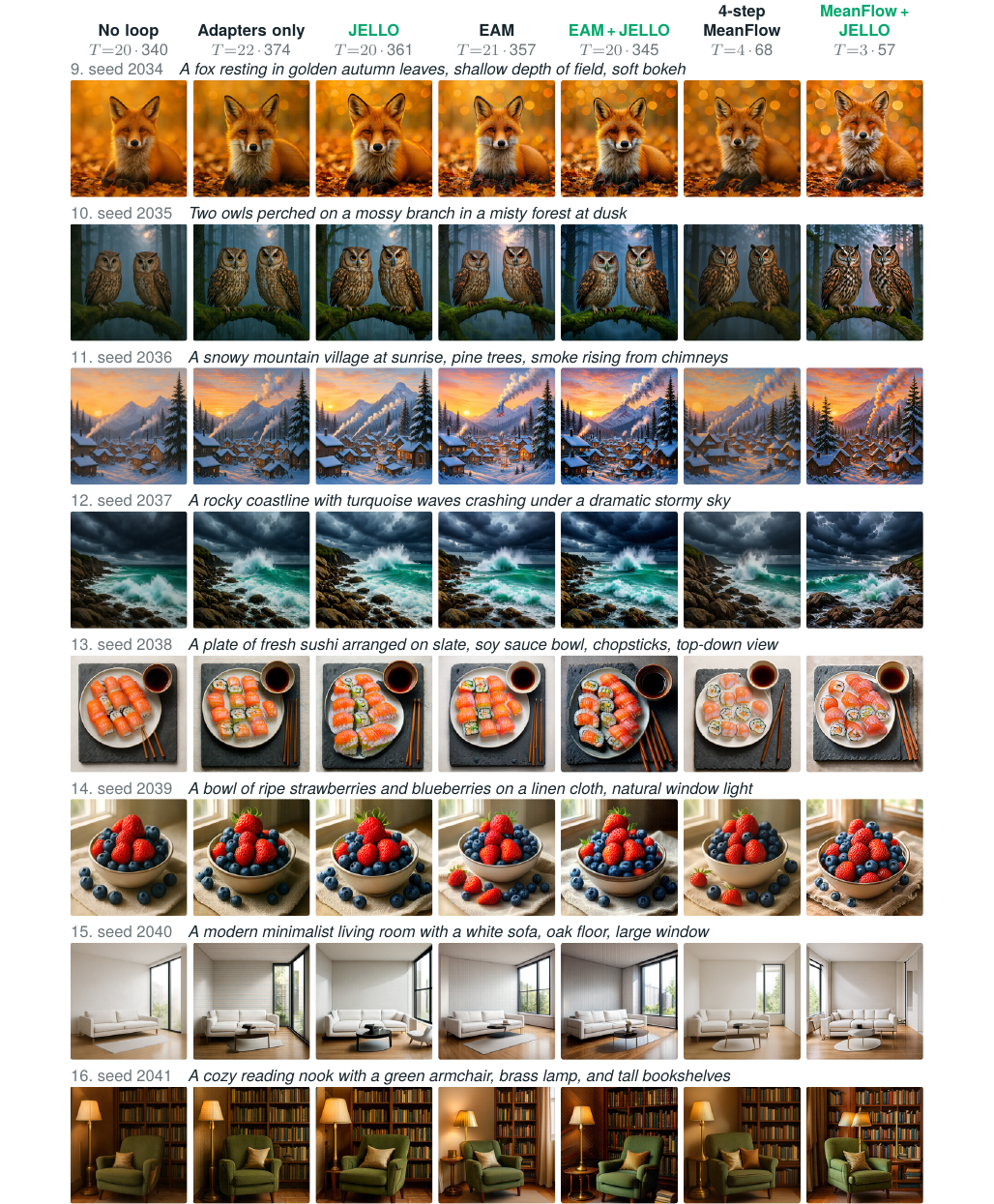}
  \caption{\textbf{Samples on MiniT2I B/16 (512\,px), prompts 9-16.} Every image in a row shares the prompt and noise seed printed above it; column headers give the step count $T$ and block calls per image (\cref{sec:supp:samples}).}
  \label{fig:gallery-minit2i-2}
\end{figure*}

\begin{figure*}[p]
  \centering
  \includegraphics{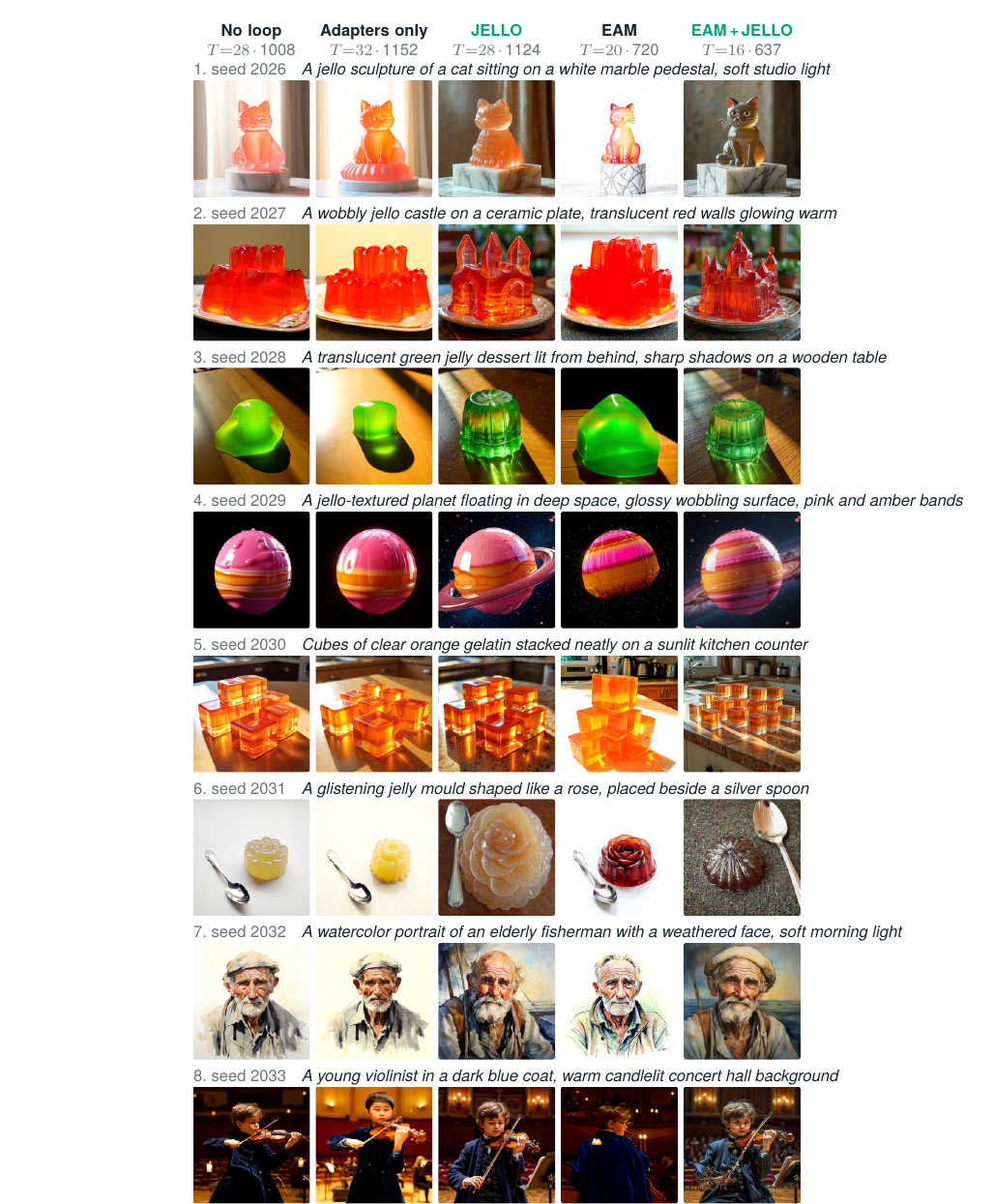}
  \caption{\textbf{Samples on PixelUMM (512\,px), prompts 1-8.} Every image in a row shares the prompt and noise seed printed above it; column headers give the step count $T$ and block calls per image (\cref{sec:supp:samples}).}
  \label{fig:gallery-pixelumm-1}
\end{figure*}

\begin{figure*}[p]
  \centering
  \includegraphics{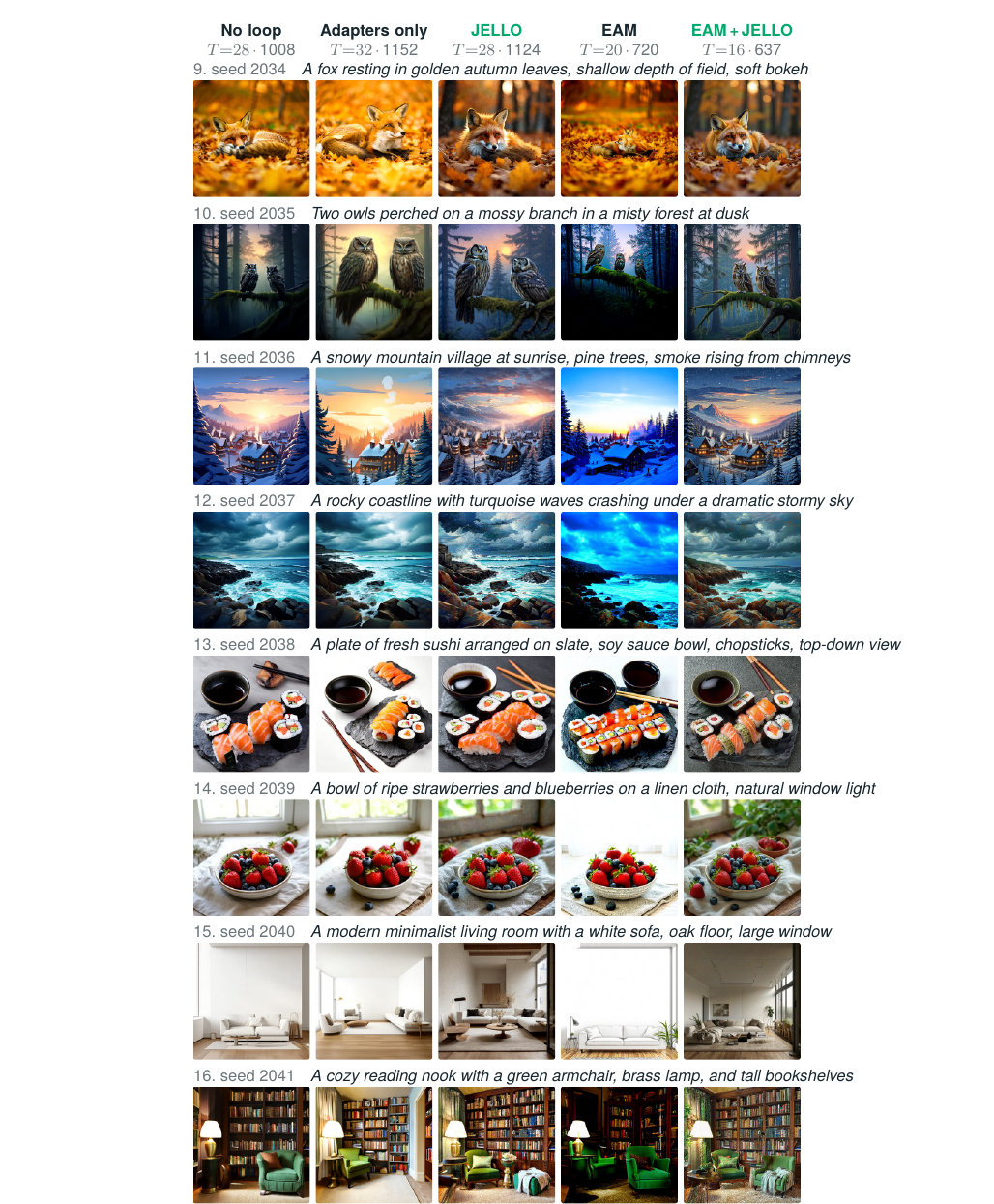}
  \caption{\textbf{Samples on PixelUMM (512\,px), prompts 9-16.} Every image in a row shares the prompt and noise seed printed above it; column headers give the step count $T$ and block calls per image (\cref{sec:supp:samples}).}
  \label{fig:gallery-pixelumm-2}
\end{figure*}

\begin{figure*}[p]
  \centering
  \includegraphics{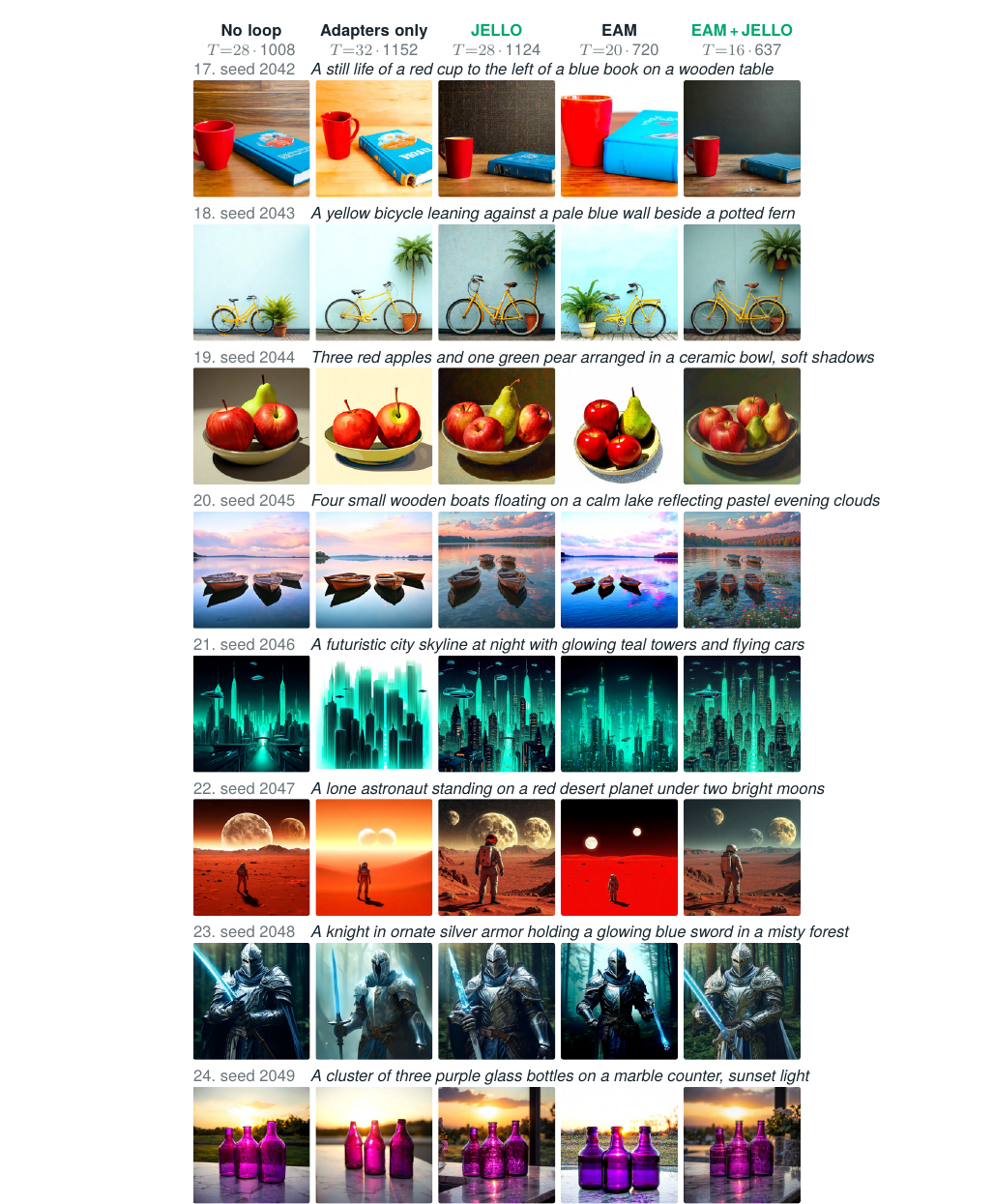}
  \caption{\textbf{Samples on PixelUMM (512\,px), prompts 17-24.} Every image in a row shares the prompt and noise seed printed above it; column headers give the step count $T$ and block calls per image (\cref{sec:supp:samples}).}
  \label{fig:gallery-pixelumm-3}
\end{figure*}

\Crefrange{fig:gallery-scale-rae-2-4b-1}{fig:gallery-pixelumm-3} show samples from every backbone on 24 prompts for this gallery, which are in neither the search nor the evaluation prompt sets.
We generated these prompts with Claude Haiku 5.5, using the instruction in \cref{fig:supp:gallery-prompt-instructions} (left), and used all 24 of its outputs without editing or selection.
We show one image per prompt and method, without selection.
Within a backbone, every image in a row uses the same prompt and noise seed, both printed above the row, so the columns differ only in the method.
Each column renders a configuration from \cref{tab:scale-rae-main,tab:pixel-main} with the same sampler and resolution (224\,px on Scale-RAE, 256\,px on RAEv2, 512\,px on MiniT2I and PixelUMM), and its header gives its step count $T$ and block calls per image.
The no-loop and EAM columns on Scale-RAE ($T{=}11$ and $T{=}24$) and MiniT2I ($T{=}20$) use step counts other than the block-matched rows of the tables.
The MiniT2I pages add the 4-step MeanFlow model and MeanFlow\,+\,\method{}.
To keep the file size down, every image is shown as a 202\,px PNG (250\,dpi at the printed size), downsampled from the native resolution where it is larger.

\newpage %
\subsection{Video samples}
\label{sec:supp:video-samples}
\begin{figure*}[p]
  \centering
  \includegraphics{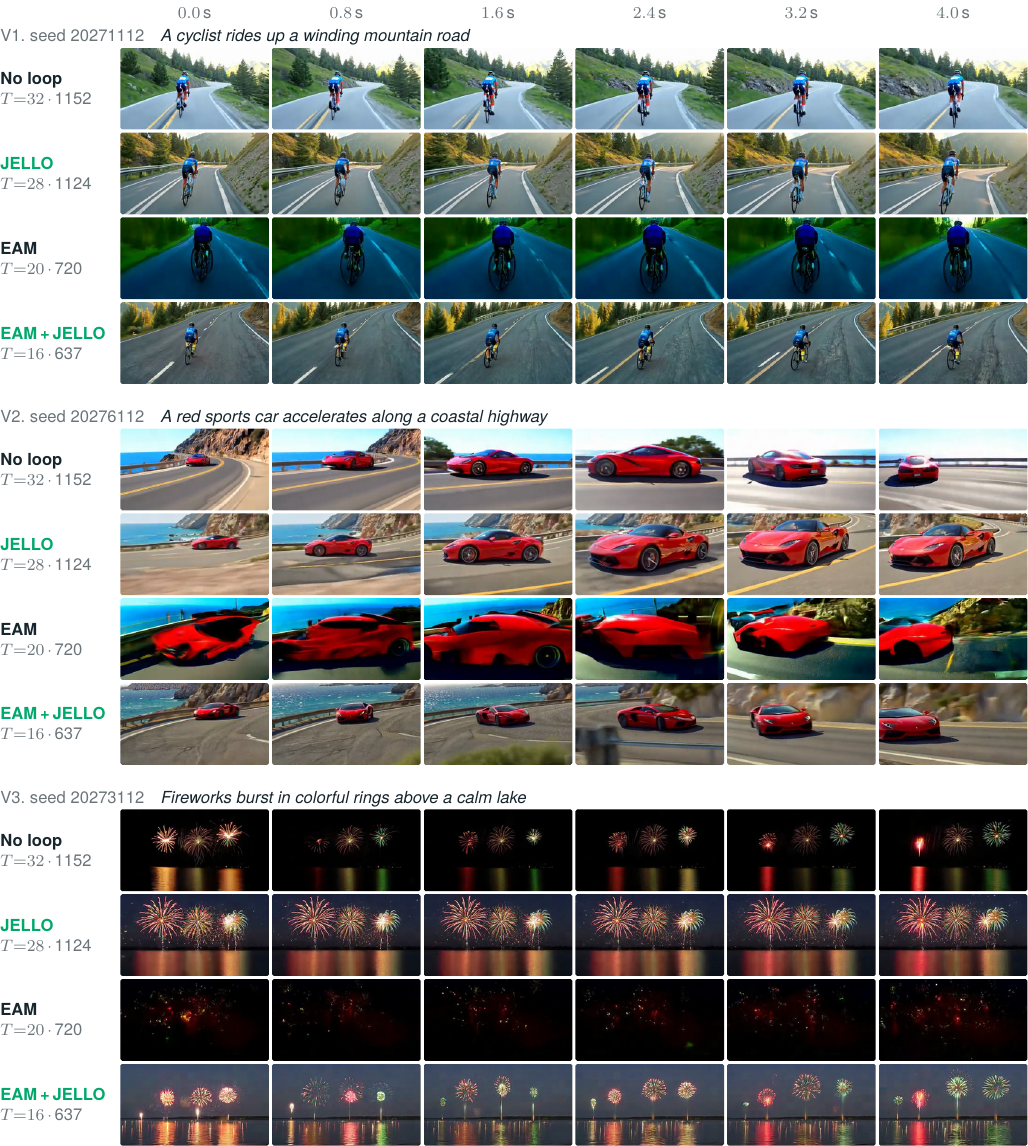}
  \caption{\textbf{PixelUMM text-to-video samples, prompts V1-V3} (96 frames at 320$\times$176, 24\,fps; six frames shown). All four rows of a prompt share its noise seed; row labels give the step count $T$ and block calls per video, and the model input is the full prompt in \cref{tab:supp:video-prompts} (\cref{sec:supp:video-samples}).}
  \label{fig:gallery-video-1}
\end{figure*}

\begin{figure*}[p]
  \centering
  \includegraphics{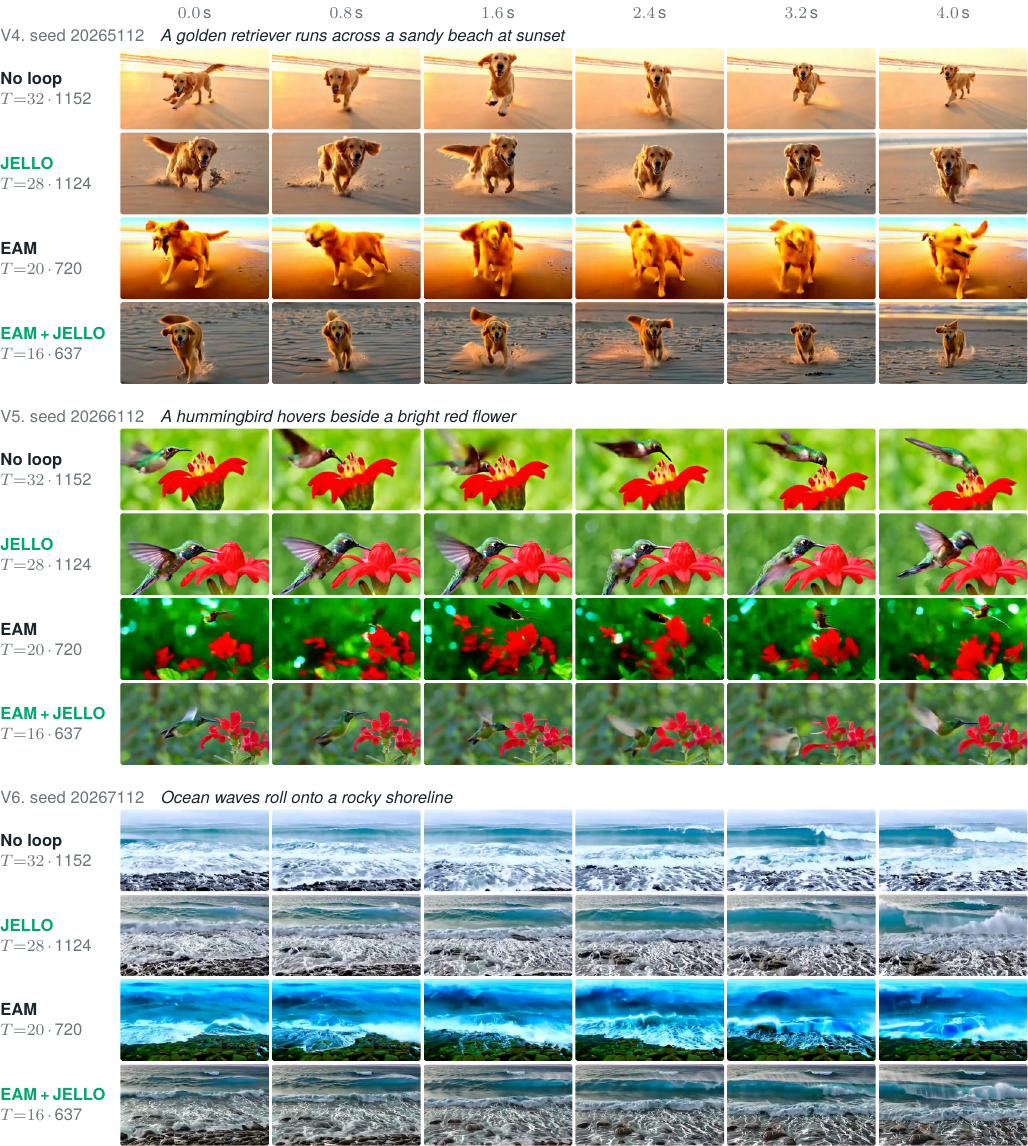}
  \caption{\textbf{PixelUMM text-to-video samples, prompts V4-V6} (96 frames at 320$\times$176, 24\,fps; six frames shown). All four rows of a prompt share its noise seed; row labels give the step count $T$ and block calls per video, and the model input is the full prompt in \cref{tab:supp:video-prompts} (\cref{sec:supp:video-samples}).}
  \label{fig:gallery-video-2}
\end{figure*}

\begin{figure*}[p]
  \centering
  \includegraphics{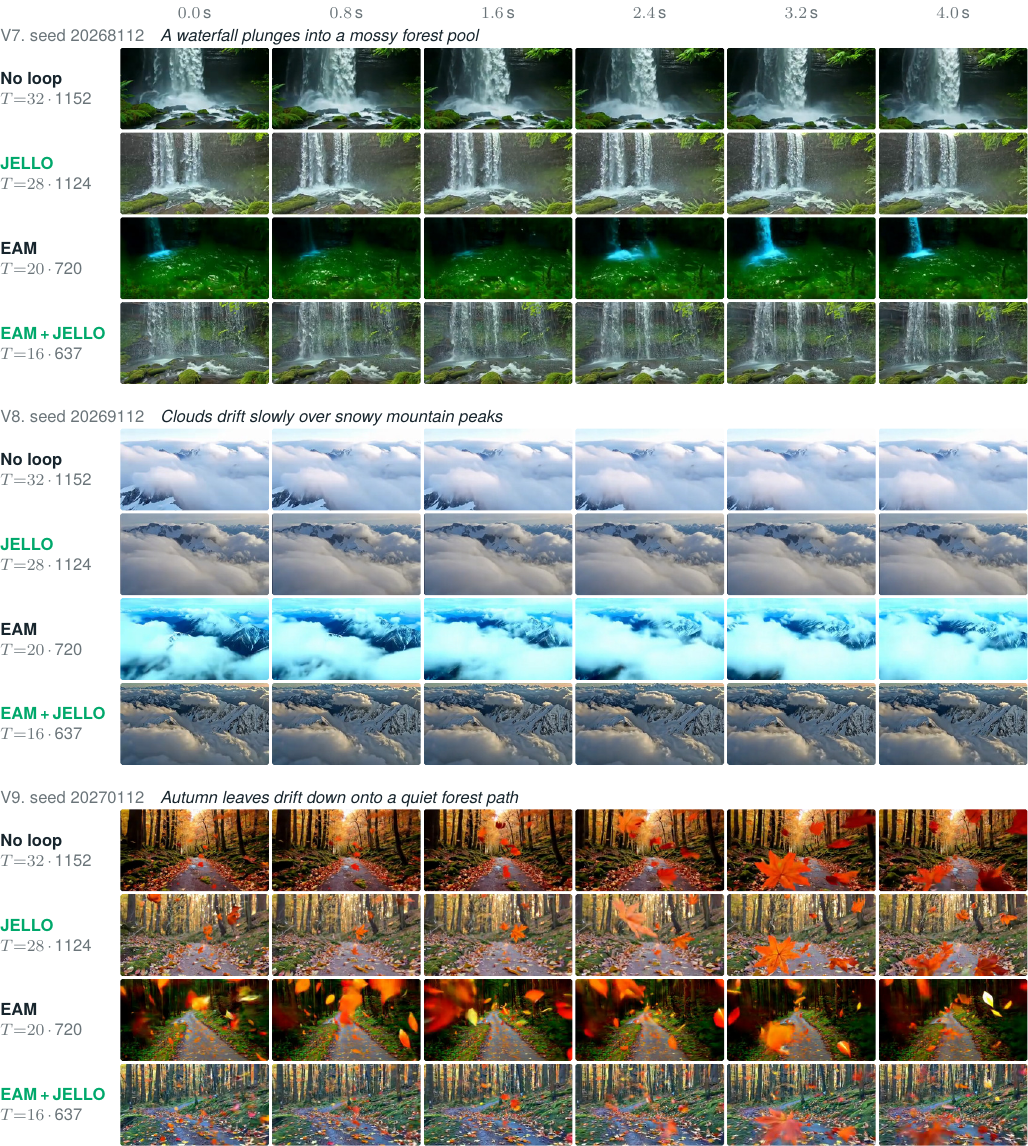}
  \caption{\textbf{PixelUMM text-to-video samples, prompts V7-V9} (96 frames at 320$\times$176, 24\,fps; six frames shown). All four rows of a prompt share its noise seed; row labels give the step count $T$ and block calls per video, and the model input is the full prompt in \cref{tab:supp:video-prompts} (\cref{sec:supp:video-samples}).}
  \label{fig:gallery-video-3}
\end{figure*}

\begin{figure*}[p]
  \centering
  \includegraphics{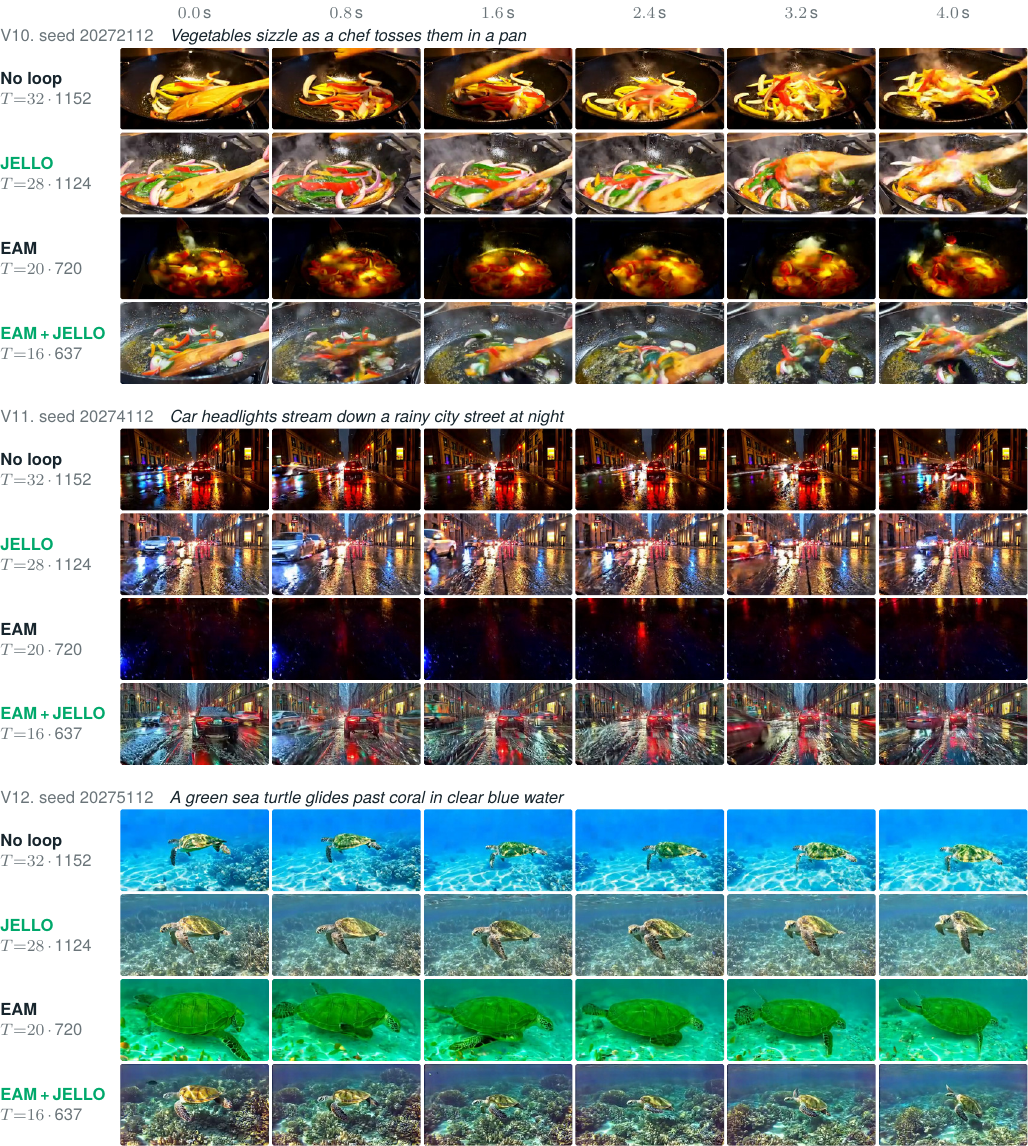}
  \caption{\textbf{PixelUMM text-to-video samples, prompts V10-V12} (96 frames at 320$\times$176, 24\,fps; six frames shown). All four rows of a prompt share its noise seed; row labels give the step count $T$ and block calls per video, and the model input is the full prompt in \cref{tab:supp:video-prompts} (\cref{sec:supp:video-samples}).}
  \label{fig:gallery-video-4}
\end{figure*}

\begin{figure*}[p]
  \centering
  \includegraphics{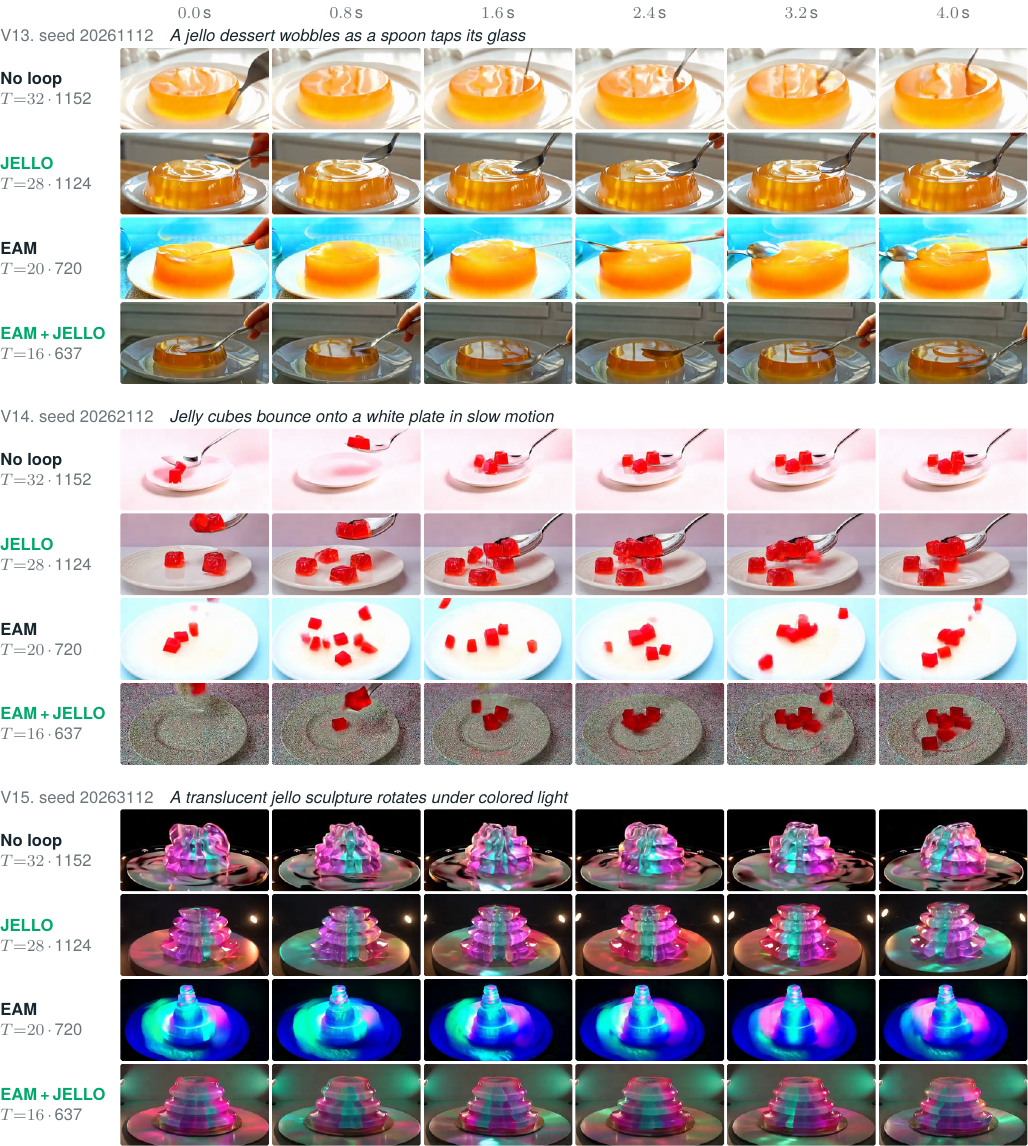}
  \caption{\textbf{PixelUMM text-to-video samples, prompts V13-V15} (96 frames at 320$\times$176, 24\,fps; six frames shown). All four rows of a prompt share its noise seed; row labels give the step count $T$ and block calls per video, and the model input is the full prompt in \cref{tab:supp:video-prompts} (\cref{sec:supp:video-samples}).}
  \label{fig:gallery-video-5}
\end{figure*}

\begin{figure*}[p]
  \centering
  \includegraphics{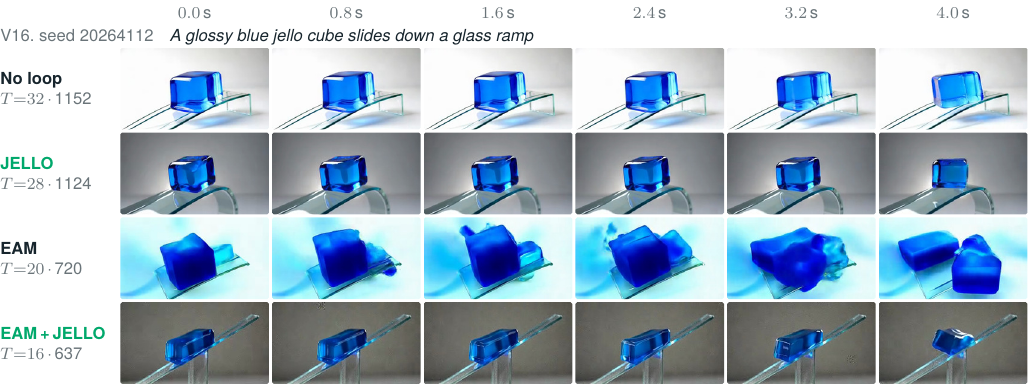}
  \caption{\textbf{PixelUMM text-to-video samples, prompt V16} (96 frames at 320$\times$176, 24\,fps; six frames shown). All four rows of a prompt share its noise seed; row labels give the step count $T$ and block calls per video, and the model input is the full prompt in \cref{tab:supp:video-prompts} (\cref{sec:supp:video-samples}).}
  \label{fig:gallery-video-6}
\end{figure*}

\Crefrange{fig:gallery-video-1}{fig:gallery-video-6} show PixelUMM text-to-video samples as film strips of six evenly spaced frames, for 16 prompts, without selection.
Each prompt has a short title, printed above its strips, and a long description that the model receives, listed in \cref{tab:supp:video-prompts}, as VBench conditions on GPT-enhanced prompts (\cref{sec:supp:eval}).
Claude Haiku 5.5 wrote both the titles and the descriptions from the instruction in \cref{fig:supp:gallery-prompt-instructions} (right), and we used all 16 of its prompts without editing.
The four rows of a prompt (no loop at $T{=}32$, \method{}, EAM and EAM\,+\,\method{}) use the same noise seed and the video protocol of \cref{tab:pixelumm_vbench_full}: 96 frames at 320$\times$176 and 24\,fps.
\method{} and the two EAM rows use the adapters and schedules of the PixelUMM image models in \cref{tab:pixel-main}, without any video training.
Frames are PNGs downsampled to 249\,px wide (250\,dpi at the printed size).
\begin{figure*}[t]
\centering
\footnotesize
\tcbset{promptbox/.style={colback=black!3, colframe=black!35, boxrule=0.4pt, arc=1pt, left=4pt, right=4pt, top=3pt, bottom=3pt,
  fonttitle=\footnotesize\bfseries, coltitle=black, colbacktitle=black!10, before upper={\setlength{\parskip}{3pt}\raggedright}}}
\begin{tcolorbox}[promptbox, title={Image gallery (\cref{sec:supp:samples})}, width=0.47\textwidth, nobeforeafter, equal height group=gp]
Write text-to-image prompts for a qualitative gallery in a CVPR paper's supplementary HTML page. The method is called JELLO. It makes diffusion transformers produce nicer, reward-aligned images by learning to loop some of their blocks. The gallery compares 5 backbones (small 224-512 px academic T2I models, not SOTA) under 5 settings.

Write exactly 24 prompts and save them to \textless{}file\textgreater{}, one per line, with no numbering, quotes or blank lines.

Requirements:\\
- About 6 prompts should playfully involve jello / gelatin, because the method is named JELLO. Examples: a jello sculpture of a cat, a wobbly jello castle on a plate, a translucent green jelly dessert lit from behind, or a jello-textured planet. Keep them visually appealing, not silly text gags.\\
- The other \textasciitilde{}18 should show off aesthetics and composition across varied subjects: portraits/characters (no real or famous people), animals, landscapes, food, architecture/interiors, still life, fantasy/sci-fi scenes, objects with specific colours, simple spatial relations (``a red cup to the left of a blue book''), and counts of 2-4 objects.\\
- Use 8-25 words each, written in natural descriptive English. Do not write a long tag list.\\
- Avoid any rendered text, logos, brands, copyrighted characters, real people, gore, or anything NSFW.\\
- Small models do badly on very complex scenes, so keep each prompt to 1-3 main subjects.

Reply with the 24 prompts.
\end{tcolorbox}\hfill
\begin{tcolorbox}[promptbox, title={Video gallery (\cref{sec:supp:video-samples})}, width=0.515\textwidth, nobeforeafter, equal height group=gp]
Write text-to-video prompts for a qualitative video gallery in a CVPR paper's supplementary HTML page. The method is called JELLO. It improves a text-to-video diffusion model (PixelUMM, about 4 s clips at 176x320) by learning to loop some of its transformer blocks. The gallery compares 4 settings side by side on each prompt.

Write exactly 16 prompts. Save them as JSON to \textless{}file\textgreater{}, using this exact shape:\\
\texttt{\{"prompts": [\{"short": "...", "enhanced": "..."\}, ...]\}}

- ``short'' is the caption shown on the page: 6-14 words, plain description.\\
- ``enhanced'' is the actual model input: 50-90 words, written in the style of VBench's GPT-enhanced prompts. That means a single flowing descriptive paragraph covering the subject, its action and motion, setting, lighting, and camera behaviour (e.g.\ ``the camera slowly pans left'', ``a steady tracking shot'').

Content:\\
- About 4 prompts should playfully involve jello / gelatin in motion, because the method is named JELLO. Examples: a jello dessert wobbling as a spoon taps it, jelly cubes bouncing onto a plate in slow motion, a translucent jello sculpture rotating on a turntable under coloured light. Make them visually appealing.\\
- The other \textasciitilde{}12 should show clear but simple motion across varied subjects: animals (e.g.\ a dog running on a beach, a hummingbird at a flower), nature (waves, waterfall, clouds over mountains, leaves falling), people doing an action (no real or famous people), vehicles, cooking (pouring, sizzling), fireworks, a city street at night with traffic, and an underwater scene.\\
- Use 1-2 main subjects per prompt; the model is small.\\
- Avoid any rendered text, logos, brands, copyrighted characters, real people, violence, or NSFW content.

These must be different from the image-gallery prompts, so don't reuse a static still-life framing.

Only write that one file. Reply with the 16 short captions.
\end{tcolorbox}
\caption{\textbf{Instructions used to generate the gallery prompts.} We gave these two messages to Claude Haiku 5.5 and used its 24 image prompts (\crefrange{fig:gallery-scale-rae-2-4b-1}{fig:gallery-pixelumm-3}) and 16 video prompts (\crefrange{fig:gallery-video-1}{fig:gallery-video-6}, \cref{tab:supp:video-prompts}) without editing. They are reproduced verbatim, except that the paths of the output files are replaced by \textless{}file\textgreater{}.}
\label{fig:supp:gallery-prompt-instructions}
\end{figure*}

\begin{figure*}[p]
  \centering
  \includegraphics{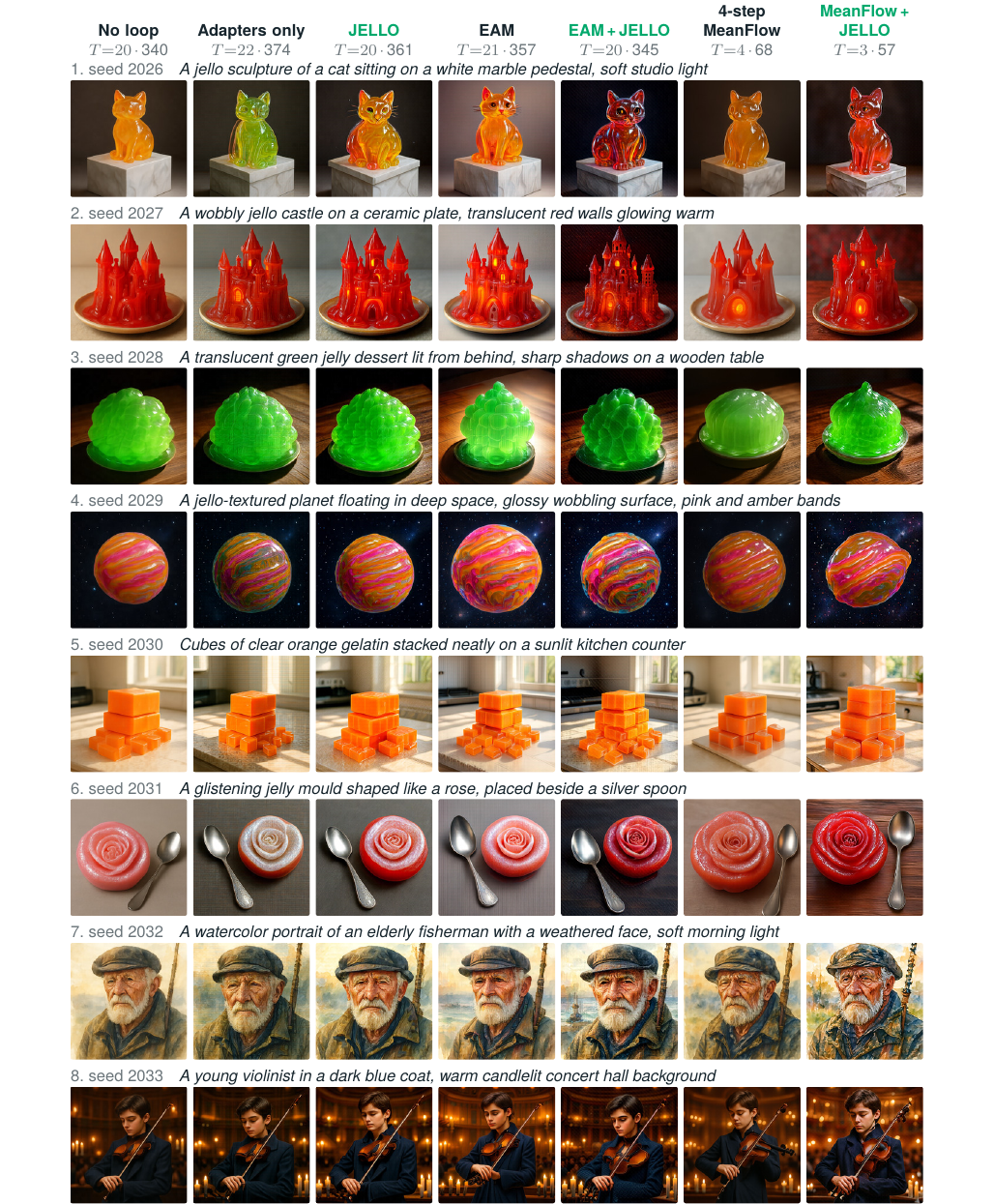}
  \caption{\textbf{Samples on MiniT2I B/16 (512\,px), prompts 1-8.} Every image in a row shares the prompt and noise seed printed above it; column headers give the step count $T$ and block calls per image (\cref{sec:supp:samples}).}
  \label{fig:gallery-minit2i-1}
\end{figure*}

\begin{figure*}[p]
  \centering
  \includegraphics{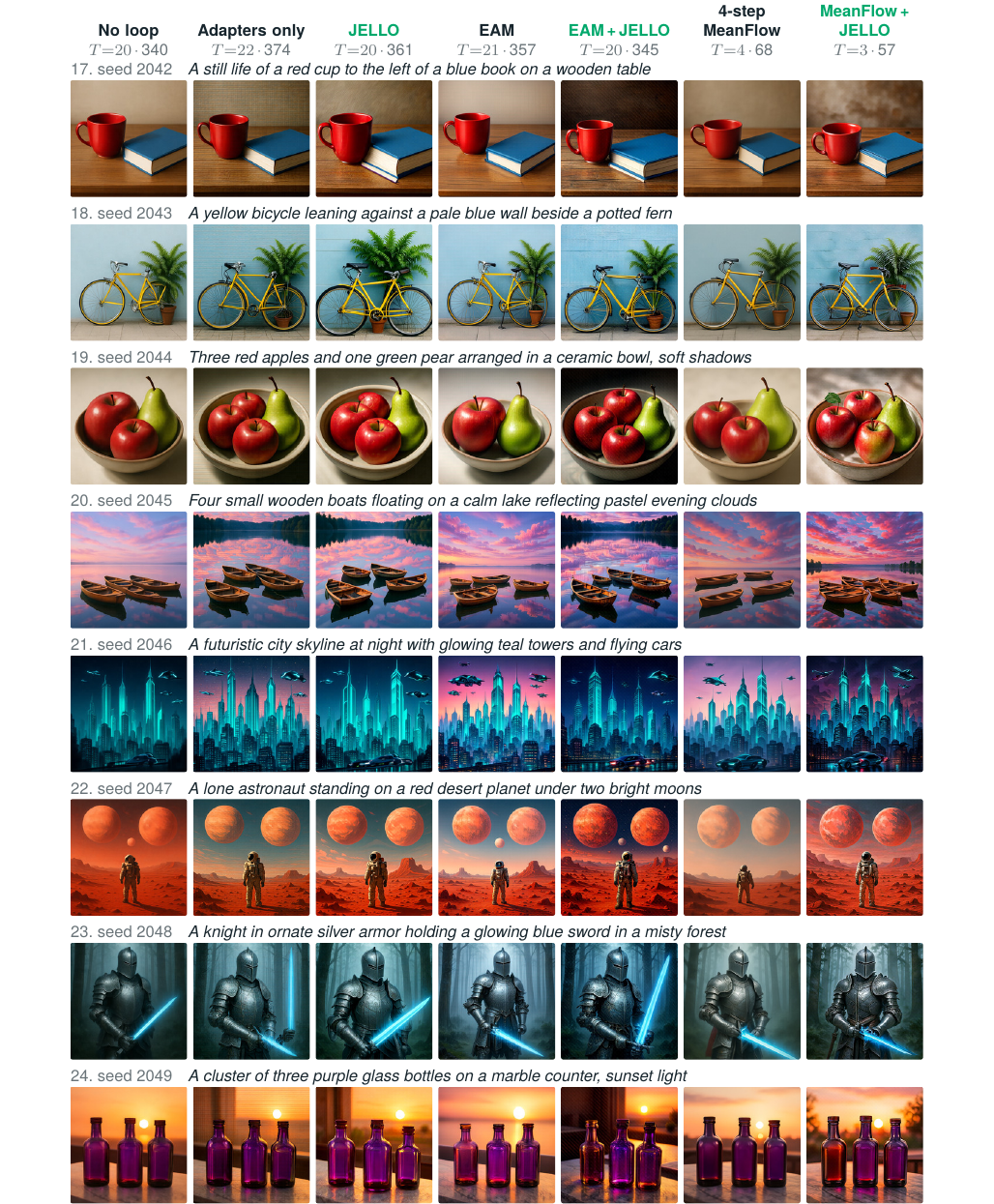}
  \caption{\textbf{Samples on MiniT2I B/16 (512\,px), prompts 17-24.} Every image in a row shares the prompt and noise seed printed above it; column headers give the step count $T$ and block calls per image (\cref{sec:supp:samples}).}
  \label{fig:gallery-minit2i-3}
\end{figure*}

\begin{table*}[p]
\centering
\footnotesize
\setlength{\tabcolsep}{4pt}
\renewcommand{\arraystretch}{1.25}
\caption{\textbf{Prompts and seeds} of Figs.~\ref{fig:teaser}, \ref{fig:teaser-results} and~\ref{fig:qualitative}, from left to right and top to bottom (\cref{sec:supp:fig-prompts}).
  Both images of a pair use the prompt and seed of its row; $T$ gives the step counts of the no-loop and \method{} images.}
\label{tab:supp:figure-prompts}
\begin{tabularx}{\textwidth}{@{}ll>{\raggedright\arraybackslash}Xcr@{}}
\toprule
Figure & Image & Prompt & $T$ & Seed \\
\midrule
\stripe Fig.~\ref*{fig:teaser} & Octopus & Jello octopus with translucent tentacles draped over a coral reef, underwater caustic light patterns dancing across glossy gelatin, 3D render. & 28 & 20291125 \\
\midrule
\stripe Fig.~\ref*{fig:teaser-results} & Ladybug & A macro photo of a ladybug on a green leaf with water droplets & 28 & 20307108 \\
 & Astronaut & An astronaut sitting on a bench in a flower garden on Mars, pink sky & 28 & 20265107 \\
\stripe & Car & cinematic movie scene, beautiful Product shot film still of a Syd Mead futuristic modern sleek automobile speeding down a wet street at night in cyperpunk city, motion, hard surface modeling, soft, style of Stanley Kubrick cinematography & 28 & 7654386 \\
 & Lady & art nouveau poster of an elegant woman in a Victorian dress, decorative halo of lilies, intricate linework, muted gold and teal palette, detailed painting & 28 & 8765484 \\
\stripe & Lion & A jello sculpture of a majestic lion glowing bright orange under warm studio backlighting, sharp focus, on a silver food platter on a dinner table. & 28 & 20281130 \\
 & Video & Origami dancers in white paper, 3D render, on white background, studio shot, dancing modern dance. (VBench; the model is conditioned on VBench's GPT-enhanced version of this prompt) & 28 & 20972003 \\
\midrule
\stripe Fig.~\ref*{fig:qualitative} & Scale-RAE DiT-9.8B, base & The image presents a view of a building facade framed by the blooming branches of a tree with pink blossoms. The building is painted a light, neutral color, possibly white or a pale beige, and has at least three visible windows. A vertical pipe runs along the building's surface, adding a subtle architectural detail. The windows are white-framed with multiple panes, suggesting an older architectural style. One window, closer to the ground, reveals a glimpse of green plants inside, hinting at a cozy interior. The tree's branches, laden with pink flowers, create a soft, dreamy foreground that partially obscures the building. The flowers add depth and a vibrant splash of color to the scene, evoking a sense of spring or early summer. The blurred flowers in the foreground and background creates a soft focus, drawing the eye to the interplay between the architecture and nature's bloom. The overall composition balances the man-made structure with the natural world, resulting in a visually appealing and serene image. & 15\,/\,11 & 21082120 \\
 & Scale-RAE DiT-9.8B, PSP & an old ship in a jungle, in the style of detailed atmospheric portraits, photorealistic landscapes, rococoinspired art, 8k resolution, patrick dougherty, detailed ship sails, dramatic light & 15\,/\,11 & 221282116 \\
\stripe & Scale-RAE DiT-9.8B, EAM & Paintings by Craig Mullins,Chinese style classical beauties, ethnic minority costumes, 3d octane, detailed face, sunny lighting, detailed portrait, beautiful volumetric lighting, portrait painting. & 15\,/\,11 & 221261117 \\
 & RAEv2, base & surreal artwok, escalator, woman in a red dress, backside, hiking backpack, blue sky, mountains, Sacha Goldberger, photorealistic & 10\,/\,8 & 21047118 \\
\stripe & RAEv2, PSP & cinematic shot of a foggy landscape with a big shard rising from a glowing river anamorphic scifi & 10\,/\,8 & 221277115 \\
 & RAEv2, EAM & mtg dark jungle alley, cinematic & 10\,/\,8 & 20945119 \\
\stripe & MiniT2I, base & a Fox druid wearing blue colorful robes casting thunder Wave, hyper realistic cinematic movie & 22\,/\,20 & 220283115 \\
 & MiniT2I, PSP & james jean, epic spartan knight champion, oil, artstation & 22\,/\,20 & 20470118 \\
\stripe & MiniT2I, EAM & ontrasting liquid transparent wings of a beautiful fantasy darkness butterfly resting on a branch, highly detailed, intricate design, intricate detail, hyper realistic, high definition, extremely detailed, ultra realistic, cinematic lighting. uhd 3d, vray render, cinematic, HDR, photorealistic, 8k & 22\,/\,20 & 220273120 \\
 & PixelUMM, base & Gorgeous and fashinanting 70 years old italian man with wrinkles and white hair and beard and big modern sunglasses, aggressive look, , like a Helmut Newton photo, fashion style & 32\,/\,28 & 220264122 \\
\stripe & PixelUMM, PSP & Rat samurai, oversized red mushroom hat, photorealistic, elegant armor, highly detailed, cinematic scene, ambient lighting, volumetric lighting, wisteria forest background, 3D effect, 4k render, depth of field, & 32\,/\,28 & 220279116 \\
 & PixelUMM, EAM & A cat wearing monks robes, with a Chinesestyle misty background. clear facial features, Cinematic, 35mm lens, f1.8, accent lighting, global illumination & 20\,/\,16 & 220276121 \\
\bottomrule
\end{tabularx}
\end{table*}

\begin{table*}[p]
\centering
\scriptsize
\setlength{\tabcolsep}{4pt}
\renewcommand{\arraystretch}{1.25}
\caption{\textbf{Video prompts} of Figs.~\ref{fig:gallery-video-1}--\ref{fig:gallery-video-6}: the full text PixelUMM receives (the strips show a short title) and the noise seed shared by all four rows (\cref{sec:supp:video-samples}).}
\label{tab:supp:video-prompts}
\begin{tabularx}{\textwidth}{@{}l>{\raggedright\arraybackslash}Xr@{}}
\toprule
& Prompt (model input) & Seed \\
\midrule
\stripe V1 & A cyclist in a blue jersey pedals steadily up a winding mountain road, leaning into each curve as the bike climbs through the morning light. The camera follows from directly behind in a smooth tracking shot, keeping the rider centered while the road unrolls ahead. Green pine trees line the edges of the asphalt, and soft sunlight glints off the bike frame. The cyclist maintains a steady rhythm, and the camera moves at the same pace throughout the climb. & 20271112 \\
V2 & A sleek red sports car accelerates smoothly along a winding coastal highway, its tires gripping the road as it picks up speed past rocky cliffs. The camera follows from the roadside in a steady side tracking shot, keeping the car in view as it passes through the frame. Bright afternoon sun reflects off the polished paint, while the blue ocean sparkles beyond the guardrail. The car speeds steadily through the curve, and the camera pans slightly to keep the vehicle centered. & 20276112 \\
\stripe V3 & Colorful fireworks burst in glowing rings high above a calm dark lake, scattering sparks in red, gold and green that fall slowly toward the water. The camera stays on a wide static shot at the shoreline, framing the night sky and its reflection on the still surface. Each burst expands outward, fades, and leaves trailing light across the darkness. The explosions follow one another in a steady rhythm, and the reflections ripple faintly across the water after each launch. & 20273112 \\
V4 & A golden retriever runs joyfully across a wide sandy beach at sunset, its ears flapping and paws kicking up small sprays of sand with every bounding stride. The camera follows in a steady tracking shot from the side, keeping the dog centered as it sprints toward the shoreline. Warm orange light spreads across the wet sand, and gentle waves shimmer in the background. The dog moves quickly and then slows to a playful trot as the camera keeps pace with it. & 20265112 \\
\stripe V5 & A small green hummingbird hovers in midair beside a bright red flower, its wings beating so fast they blur into soft shimmering arcs. The camera holds a close, steady macro shot, gently tilting upward as the bird dips its long beak toward the petals and then darts away. Soft natural daylight filters through a leafy green garden, creating a blurred background of gentle bokeh. The movement is quick and precise, with the bird briefly pausing before flying off. & 20266112 \\
V6 & Large blue ocean waves roll steadily toward a rocky shoreline, rising, curling, and crashing into white foam that spreads across dark wet stones. The camera sits low at the water's edge in a wide static shot, letting each wave build and break fully within the frame. Overcast daylight gives the sea a soft silver sheen, and spray drifts through the air after every impact. The waves keep arriving in a steady rhythm, and the camera remains perfectly still throughout the clip. & 20267112 \\
\stripe V7 & A tall waterfall pours over a dark cliff edge and plunges into a mossy forest pool, sending white mist and bubbling foam across the rocks below. The camera holds a steady medium shot from the pool's edge, slowly tilting downward to follow the falling water as it crashes down. Diffused green light filters through overhanging branches, and fine droplets glitter in the air. The water flows continuously and powerfully, while the surrounding ferns sway gently in the breeze. & 20268112 \\
V8 & Thick white clouds drift slowly across a range of snowy mountain peaks, their edges shifting and swelling as they pass over the rocky ridgelines. A wide aerial shot glides forward at a gentle pace, revealing more of the valley as the clouds move past the summits. Pale morning sunlight brightens the snow and casts soft shadows into the deep folds of the mountains. The clouds move steadily and the camera keeps a calm, smooth motion throughout. & 20269112 \\
\stripe V9 & Bright orange and red autumn leaves drift slowly down through the still air of a quiet forest, twirling and tumbling as they fall onto a winding dirt path. The camera moves forward in a slow, steady dolly shot along the trail, with the leaves floating past the lens at varying depths. Soft golden sunlight filters through the tall trees, creating warm highlights on the falling leaves and the mossy ground. & 20270112 \\
V10 & Sliced peppers and onions sizzle in a hot black skillet as a chef tosses them with a wooden spatula, sending small puffs of steam rising into the air. The camera holds a steady close-up shot from slightly above the pan, following the motion of the spatula as the vegetables flip and scatter. Warm kitchen light glows over the stove, and bright oil shimmers across the surface of the pan. The sizzling continues in quick, lively bursts as the vegetables turn golden at the edges. & 20272112 \\
\stripe V11 & Car headlights and red taillights stream steadily down a wet city street at night, reflecting in puddles on the glossy asphalt. The camera holds a low, steady shot from the curb, with the vehicles passing through the frame one after another as the lights smear into bright streaks. Warm window lights glow along the buildings on both sides, casting colored reflections across the road. The traffic flows continuously, and the rain creates a gentle shimmer throughout the scene. & 20274112 \\
V12 & A green sea turtle glides slowly through clear blue water past a bed of colorful coral, its flippers moving in long, graceful strokes. The camera follows alongside in a gentle tracking shot, keeping the turtle in the middle of the frame as it swims past the reef. Sunlight ripples in bright patterns across the seabed, and tiny fish dart in the background. The turtle moves with calm, steady motion, and the camera drifts smoothly forward to keep pace with it. & 20275112 \\
\stripe V13 & A wobbling jello dessert sits on a white ceramic plate in a bright kitchen, its amber surface trembling as a silver spoon gently taps the side of the glass. The camera holds a steady close-up shot, slowly pushing in as ripples spread across the glossy surface and the translucent layers jiggle with each small impact. Soft morning light from a nearby window highlights the gelatin's sheen, while the background stays softly blurred. The motion stays smooth and playful. & 20261112 \\
V14 & Bright red jelly cubes tumble off a spoon and bounce onto a round white plate, each one landing with a soft, slow-motion wobble that sends tiny ripples across its glossy surface. A static medium shot frames the plate against a pale pastel backdrop, with the camera holding steady as the cubes settle one after another. Gentle studio lighting from above casts soft shadows and makes the translucent color glow. The cubes bounce several times before coming to rest. & 20262112 \\
\stripe V15 & A translucent jello sculpture of a twisting tower sits on a slowly turning circular platform, its glowing layers catching colored light in shades of pink, teal and violet. The camera holds a low, steady orbit, circling gently around the sculpture as it rotates so that the wobbling edges and inner ripples come into view. Soft spotlights from both sides cast shifting colors through the gelatin, while the dark background keeps the focus on the shape. The rotation is smooth and unhurried. & 20263112 \\
V16 & A glossy blue jello cube sits at the top of a clear glass ramp, then slides slowly downward, wobbling as it gains speed. The camera tracks alongside in a smooth side-on shot, keeping the cube centered as it moves across the frame. Bright studio light from the left makes the gelatin glow with deep blue tones, while the plain white background stays softly out of focus. The cube settles at the bottom with a final small wobble. & 20264112 \\
\bottomrule
\end{tabularx}
\end{table*}

\clearpage
\onecolumn
\noindent\begin{minipage}[t]{0.42\textwidth}
\vspace{0pt}
\subsection{Reward hacking}
\label{sec:supp:reward-hacking}
Our first MiniT2I search scored candidates with HPSv3 on the uncropped image, and its pick at $T{=}20$ printed faint horizontal bands with a 16\,px period across flat backgrounds (\cref{fig:minit2i-bands}).
The bands follow MiniT2I's 16\,px patch grid, which maps exactly onto HPSv3's 14\,px patches after HPSv3 resizes the image to 448\,px, so an adapter can steer HPSv3 at the level of whole patches.
The adapters carry the bands: the adapters-only control, which has no loops, also prints bands, with a finer period (\cref{fig:minit2i-bands}).
We resolved this by randomly cropping each image by up to 16\,px before HPSv3 scoring, which breaks the alignment, and resuming the search from generation 29, before the banded lineage appeared, with the cropped score.
Held-out HPSv3 cannot detect the bands, since it rewards them, so we did not deploy the held-out best of this search directly.
Instead, we rendered candidates from its final front on the prompts of \cref{fig:minit2i-bands}, measured band strength, and re-picked a band-free candidate.
The MiniT2I pick reported throughout the paper is this re-pick; it uses the same $T{=}20$ and almost the same block calls (361 against 362), and it prints no bands, on the prompts of \cref{fig:minit2i-bands} (rows 4--5) or in its other samples (\cref{sec:supp:samples}).
The adapters-only control (\cref{sec:supp:adapters}) has the same problem without any loops: its MiniT2I adapters print finer bands with an 8\,px period, half a patch, on the same grid (\cref{fig:minit2i-bands}, rows 6--7).
It uses the same ImageReward updates as \method{} and selects its checkpoint by held-out HPSv3 on uncropped images, and we report it as trained, so its MiniT2I scores include this effect.

\end{minipage}\hfill
\begin{minipage}[t]{0.56\textwidth}
\vspace{0pt}
\newcommand{\mbCases}{%
  cat/{A jello sculpture of a cat on a marble pedestal}/16/16,
  castle/{A wobbly jello castle on a ceramic plate}/16/16,
  cup/{A red cup to the left of a blue book on a wooden table}/32/16,
  bicycle/{A yellow bicycle against a pale blue wall beside a fern}/16/16}
\newcommand{\mbNoHyph}{\hyphenpenalty10000\exhyphenpenalty10000}
\newcommand{\mbMinor}{\fontsize{8}{9.6}\selectfont}
\begingroup
  \centering
  \begingroup\tzFont
  \begin{tikzpicture}[x=1pt, y=-1pt]
    \def\tzUnit{1pt}
    \pgfmathsetmacro\lab{12}\pgfmathsetmacro\gap{3}%
    \pgfmathsetmacro\side{min(65,(\linewidth/1pt-\lab-3*\gap)/4)}
    \pgfmathsetmacro\head{22}%
    \pgfmathsetmacro\xo{(\linewidth/1pt-\lab-4*\side-3*\gap)/2}%
    \newcommand{\mbLabel}[3]{\pgfmathsetmacro\ly{\head+\side*(#1+0.5)+#1*\gap}%
      \node[rotate=90, inner sep=0pt, font=\mbMinor\bfseries, text=#2] at (\xo+\lab/2-1,\ly) {#3};}
    \mbLabel{0}{tzMuted}{No loop, $T{=}21$}
    \mbLabel{1}{tzInk}{First pick, $T{=}20$}
    \mbLabel{2}{tzInk}{$4{\times}$ crop}
    \mbLabel{3}{tzJello}{\method{}, $T{=}20$}
    \mbLabel{4}{tzJello}{$4{\times}$ crop}
    \mbLabel{5}{tzInk}{Adapters only, $T{=}22$}
    \mbLabel{6}{tzInk}{$4{\times}$ crop}
    \foreach \n/\p/\cx/\cy [count=\i from 0] in \mbCases {
      \pgfmathsetmacro\x{\xo+\lab+\i*(\side+\gap)}
      \node[anchor=south, inner sep=0pt, text width=\side pt, align=center, font=\mbMinor\itshape\mbNoHyph, text=tzInk]
        at (\x+\side/2,\head-3) {\p};
      \foreach \r/\f in {0/noloop, 1/banded, 2/zoom, 3/jello, 4/jello_zoom, 5/adapters, 6/adapters_zoom}
        {\pgfmathsetmacro\y{\head+\r*(\side+\gap)}\tzImage{\x}{\y}{\side}{figures/minit2i_bands/\n_\f}}
      \foreach \r in {1,3,5}
        {\pgfmathsetmacro\y{\head+\r*(\side+\gap)+\cy/512*\side}\draw[white, line width=0.8pt] (\x+\cx/512*\side,\y) rectangle ++(\side/4,\side/4);}
    }
  \end{tikzpicture}%
  \endgroup
  \captionsetup{hypcap=false}%
  
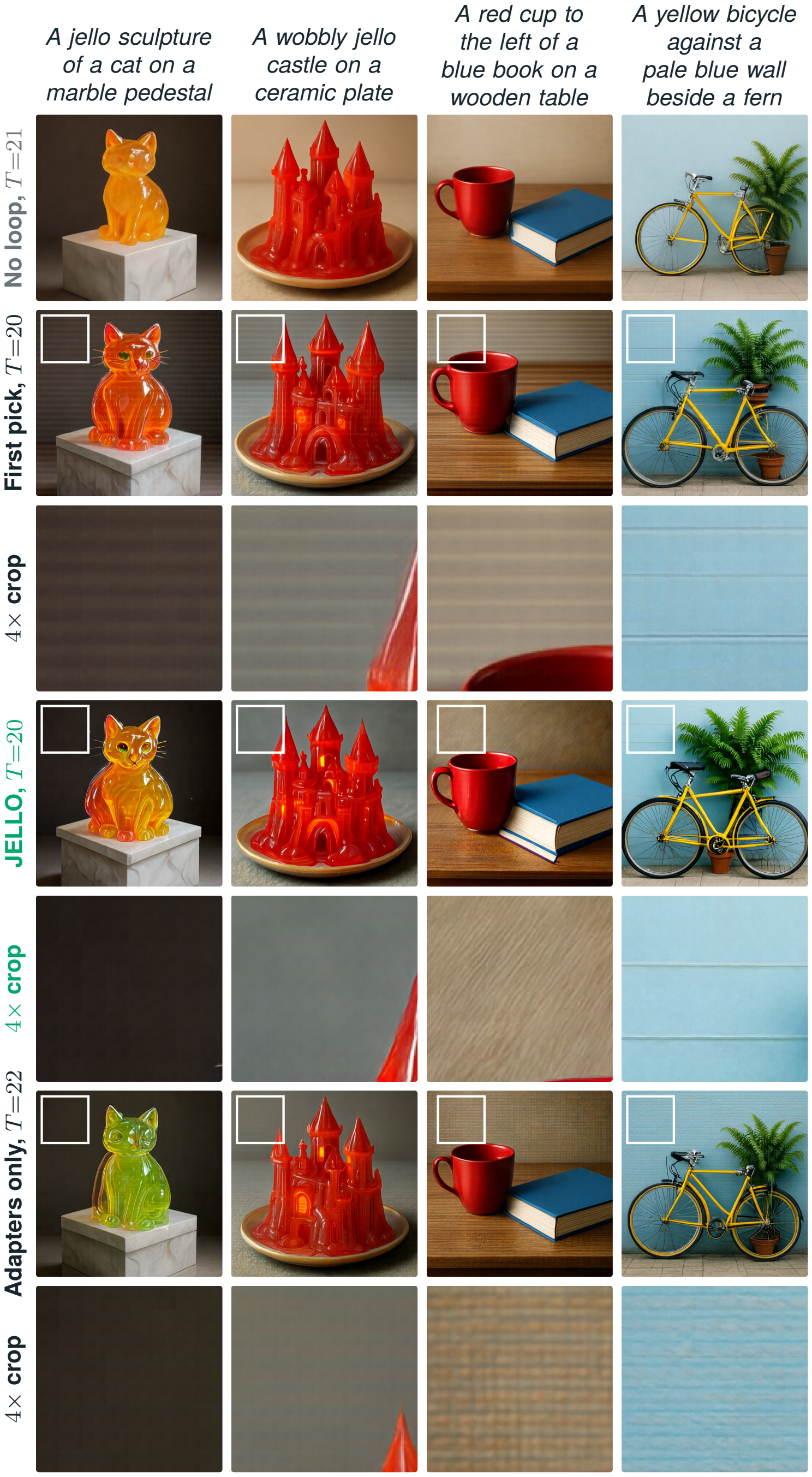
\captionof{figure}{\textbf{Banding on MiniT2I.}
    Same prompts and seeds without loops at $T{=}21$ (row 1); from the first pick, found at $T{=}20$ by a search with uncropped HPSv3 selection (row 2); from the reported \method{} pick, found at $T{=}20$ with cropped HPSv3 selection (row 4); and from the adapters-only control at $T{=}22$ (row 6).
    Rows 3, 5 and 7 enlarge the marked squares $4{\times}$.
    The first pick prints horizontal bands with a 16\,px period, aligned with MiniT2I's patch grid, and the adapters-only control prints finer bands with an 8\,px period on the same grid, clearest on the cup and bicycle.
    The reported \method{} pick has no bands; the lines on the bicycle wall are its panel joints (\cref{sec:supp:reward-hacking}).
    The columns are gallery prompts 1, 2, 17 and 18 (seeds 2026, 2027, 2042 and 2043), shortened here; Figs.~\ref{fig:gallery-minit2i-1} and~\ref{fig:gallery-minit2i-3} give them in full.}
  \label{fig:minit2i-bands}
\par
\endgroup

\end{minipage}

\end{document}